\documentclass[10pt,twocolumn,letterpaper]{article}
\usepackage{paperstyle}
\DeactivateWarningFilters
\usepackage[T1]{fontenc}
\usepackage{amsthm}
\usepackage{mathtools}
\usepackage{microtype}
\usepackage{tabularx}
\usepackage{array}
\usepackage{float}
\definecolor{linkblue}{rgb}{0.21,0.49,0.74}
\usepackage[pagebackref,breaklinks,colorlinks,allcolors=linkblue]{hyperref}
\newtheorem{theorem}{Theorem}[section]
\newtheorem{proposition}[theorem]{Proposition}
\newtheorem{corollary}[theorem]{Corollary}
\newtheorem{lemma}[theorem]{Lemma}
\theoremstyle{remark}

\DeclareMathOperator{\tr}{tr}
\DeclareMathOperator{\Cov}{Cov}
\DeclareMathOperator{\Var}{Var}
\DeclareMathOperator{\ran}{ran}
\DeclareMathOperator{\rank}{rank}
\DeclareMathOperator{\diag}{diag}

\newcommand{\E}{\mathbb{E}}
\newcommand{\R}{\mathbb{R}}
\newcommand{\op}{\mathrm{op}}
\newcommand{\HS}{\mathrm{HS}}

\newcommand{\norm}[1]{\lVert #1\rVert}
\newcommand{\ip}[2]{\langle #1,#2\rangle}
\newcommand{\Loss}{\mathcal{L}}

\usepackage{placeins}
\usepackage{pgfplots}
\usepgfplotslibrary{groupplots}
\usetikzlibrary{arrows.meta,positioning,calc,shapes.geometric}
\definecolor{armblue}{HTML}{0072B2}
\definecolor{armorange}{HTML}{D55E00}
\definecolor{armgreen}{HTML}{009E73}
\pgfplotsset{compat=1.18,
 frontier/.style={font=\footnotesize, tick label style={font=\scriptsize},
  label style={font=\footnotesize}, title style={font=\footnotesize},
  axis lines=left, axis line style={black!65,line width=.4pt},
  tick style={black!65,line width=.4pt}, tick align=outside,
  major grid style={black!10,line width=.3pt}, ymajorgrids=true,
  scaled ticks=false, enlargelimits=false,
  legend style={draw=none,fill=none,font=\footnotesize},
  every axis plot/.append style={line width=.9pt,mark size=1.8pt}},
 good/.style={armblue,mark=*},
 bad/.style={armorange,mark=square*},
 ntp/.style={armgreen,mark=triangle*}}

\usepackage{orcidlink}
\title{More Information Can Worsen Alignment in Spectral JEPAs}
\author{Bashar Elnashef\,\orcidlink{0000-0003-3084-4485} \qquad Yoav Shalev\,\orcidlink{0000-0001-5207-6646} \qquad Lior Wolf\,\orcidlink{0000-0001-5578-8892}\\
School of Computer Science, Tel Aviv University, Tel Aviv, Israel\\
{\tt\small basharnashef@campus.technion.ac.il, yoavshalev@mail.tau.ac.il, wolf@cs.tau.ac.il}}
\begin{document}
\maketitle
\begin{abstract}
Shared information need not yield aligned representations after independent training. In a finite spectral model of joint-embedding predictive architectures (JEPAs) with exact population whitening, we prove that revealing a hidden training residual forces positive alignment loss from exact agreement, with world law, objective, target and width fixed and both information floors zero. The information optimum and perturbation tools are classical; a bounded statement-level search found precedents for the ingredients but no statement combining them into this implication. We also give a sufficient channel condition for stable selection. In two synthetic worlds, five-seed neural experiments reproduce endpoint reversals under a corrected batch-whitened objective; the switching-family rank criterion fails, and soft-penalty or fixed-data variants do not reproduce all endpoints. Separate Flickr30k and COCO comparisons measure recipe reliability rather than this mechanism. In pre-registered Flickr development studies, stable image-identity codes of one to sixteen bits inserted into captions sharply reduce retrieval against a fixed image reference, while random, constant and heavily garbled codes do not; the registered dose and garbling orderings fail. Good views lead in the default Flickr cohort, but do not lead in the six-run-per-arm COCO development means. Averaging known same-image captions improves retrieval with frozen encoders and paired calibration. These population results give no general neural convergence guarantee.
\end{abstract}

\begin{figure*}[t]
\input{figures/c2-headline}
\end{figure*}
\section{Introduction}
Shared information makes alignment possible, but independent training can leave it unused. Two encoders can observe the same underlying world and still select different features of it. Captions make this distinction concrete: they describe a photograph without identifying everything it contains. We ask when independently trained encoders align if their observations contain shared information.

We study finite, exactly whitened spectral JEPAs with lossy observation channels. This extends the state-identifying setting of Balestriero and LeCun~\cite[Thm.~1]{v1}, whose alignment theorem also assumes a shared positive-pair law and minimizers in one rotation orbit. A Blackwell refinement is an observation from which the old one can be recovered by random degradation. Starting from exactly agreeing spectral optima, a refinement revealing a nonzero hidden training residual forces every refined optimum to incur positive paired loss, with world law, objective, target and width fixed and both information floors zero (Theorem~\ref{thm:reversal}). Perfectly shared features remain feasible, but the revealed residual makes them cease to be invariant under the training operator. To our knowledge, this residual-to-loss implication has not been stated in prior work.

We make three contributions:
\begin{enumerate}
\item A residual-revelation theorem and finite examples of refinement-induced alignment loss at fixed world law, objective and target.
\item A sufficient channel condition for stable selection, specialized from classical perturbation theory and accompanied by sharpness and non-equivalence examples (Theorem~\ref{thm:selection}).
\item A synthetic optimization test of the reversals, a pre-registered real-data intervention on the caption channel, and a separate recipe-reliability study.
\end{enumerate}
Spectral JEPA solutions~\cite{balestriero2022,v1}, maximal-correlation features~\cite{huang2019}, Blackwell data processing~\cite{calmon2017} and Davis--Kahan/Rayleigh--Ritz perturbation~\cite{davis1970,yu2015,knyazev2010} are established tools; our claim concerns what newly observable residuals force independently selected representations to lose. The information floor is the smallest paired error over all whitened encoders; selection loss is the excess incurred by the training optima. Our sufficient condition bounds displacement from a common world block's normalized observable image, up to rotation; it is neither necessary nor equivalent to attaining the floor.

Figure~\ref{fig:c1-headline}(a,c) pairs the exact zero-floor residual example with its trained counterpart under the corrected batch-whitened objective. A separate switching example reproduces its endpoint reversal at a $.38$ floor but fails its registered rank criterion (Section~\ref{sec:n1-trained}; Supplement P).
The real-data evidence has a separate role. Flickr30k~\cite{young2014flickr} and COCO~\cite{lin2014coco} comparisons measure recipe-dependent retrieval and reliability. A separately planned follow-up averages known same-image captions at fixed encoders under paired calibration, reusing previously evaluated images. These studies do not hold measured information fixed merely by using the same corpus, estimate the latent world operators, or explain collapse. Section~\ref{sec:setting} defines the population model, Section~\ref{sec:channels} develops the two results, and Section~\ref{sec:experiments} examines their synthetic counterparts and the bounded real-data findings.

\section{Information and independent selection}\label{sec:setting}
The observation channels determine what two encoders could share; the training operators determine what each selects. Let $Z$ be a finite world with distribution $p(z)>0$. A symmetric positive-pair law $\pi$ has both marginals equal to $p$. Its operator
\[
 (T_\pi h)(z)=\E[h(Z')\mid Z=z]
\]
is self-adjoint on $L^2(p)$. Write $T=T_\pi$ and let $L^2_0(p)$ denote the centered functions, of dimension $N=|Z|-1$. The centered eigenvalues satisfy $1\geq\mu_1\geq\cdots\geq\mu_N\geq-1$. All spaces below are finite and real.

An observation channel makes only some world functions recoverable. Modality $m$ observes $X_m$ through $\omega_m(x\mid z)$ with positive retained marginal $q_m$. Define
\[
 A_m h=\E[h(Z)\mid X_m],\qquad
 A_m^*g=\E[g(X_m)\mid Z].
\]
Here $A_m:L^2_0(p)\to L^2_0(q_m)$. Its observability operator $G_m=A_m^*A_m$ obeys $0\preceq G_m\preceq I$; $G_mh=h$ exactly when the observation recovers $h(Z)$ without error. Drawing $(Z,Z')\sim\pi$ and conditionally independent channel endpoints gives the training operator
\begin{equation}\label{eq:channel}
 B_m=A_mTA_m^*.
\end{equation}
For a width-$k_m$ encoder, exact whitening requires $\E f_m=0$ and $\E f_m f_m^\top=I_{k_m}$. Among all measurable encoders with these constraints, minimizing squared positive-pair loss selects a leading eigenframe $F_m$ of $B_m$. Its columns are the encoder's coordinate functions: $F_mc=c^\top f_m$. Widths satisfy $k_m\leq\dim L^2_0(q_m)$. A strict cutoff gap makes the selected subspace unique, with its basis free up to rotation~\cite[Prop.~1]{v1}.

Paired evaluation asks whether these independently selected features agree on one state. It uses observations independent given $Z\sim p$, a different coupling from the training pair. For widths $r=k_1\leq s=k_2$, set $K_{12}=A_1A_2^*$. The nuclear norm $\norm{\cdot}_*$ sums singular values, and the Hilbert--Schmidt norm $\norm{\cdot}_\HS$ is their Euclidean norm. All singular values exclude constants. Rectangular Procrustes gives
\begin{align}
 \Loss_{r,s}&=\min_{QQ^\top=I_r}\E\norm{f_1(X_1)-Qf_2(X_2)}^2\notag\\
 &=2r-2\norm{F_1^*K_{12}F_2}_*.\label{eq:alignment}
\end{align}
Optimizing over all whitened feature pairs gives the classical \emph{information floor}~\cite[Prop.~5]{huang2019}\cite[Thm.~1]{calmon2017},
\begin{equation}\label{eq:floor}
 \Loss_\star=2r-2\sum_{j\leq r}\sigma_j(K_{12})\leq\Loss_{r,s}.
\end{equation}
Leading singular functions attain it, with orthonormal completion on the wider side. The \emph{selection loss} is $\Loss_{r,s}-\Loss_\star$. We write $\Loss=\Loss_{k,k}$ at equal width. Supplements A--C give the channel and alignment identities; section 16.5 of the technical report accompanying the code release audits the assumptions separating this population model from neural training.

\section{When shared information survives selection}\label{sec:channels}
Revealing a hidden training residual can force aligned optima apart; sufficient observability relative to a world spectral gap controls their displacement. These results concern the selected population frames defined above.

\subsection{Revealing a hidden training residual}
A more informative observation need not improve the representation selected by training. A \emph{Blackwell refinement} means that random degradation of the new observation recovers the old channel. Such a refinement cannot raise the information floor~\cite[Thm.~3]{calmon2017}. The following theorem shows that it can nevertheless force positive selected loss from exact agreement. The old pair of optima is specified, including when its cutoff ties.

\begin{theorem}[Refinement from exact agreement]\label{thm:reversal}
Fix $\pi,T,A_2,F_2$ and width $k$. Suppose the old spectral optima agree exactly, with common world frame $U$. Let $A_1'$ be a Blackwell refinement of $A_1$ and set $G_1'=A_1'^*A_1'$, $E=TU-U(U^*TU)$ and $h^2=\tr[E^*(G_1'-G_1)E]$. If $h>0$, the refinement is strict, both information floors are zero, and every refined optimum satisfies
\[
 \Loss'\geq h^2/D^2>0,
 \qquad D=\lambda_{\max}(B_1')-\lambda_{\min}(B_1'),
\]
where $B_1'=A_1'T A_1'^*$ acts on the centered observation space. No refined cutoff gap is required.
\end{theorem}

The shared world frame $U$ consists of the orthonormal functions that both old encoders recover exactly after a basis rotation. The residual $E$ is the part of $TU$ outside this frame: predictive structure hidden by the old source observation. The quantity $h^2$ measures how much of that residual the refinement reveals. The diameter $D$ is the spread of the entire centered training spectrum, including zero and negative modes; it is not a cutoff gap.

The shared frame remains feasible because refinement removes no information. When $h>0$, however, the revealed residual makes this frame cease to be invariant under the refined training operator. Every refined optimum must move, and the theorem turns that displacement into a positive loss against the unchanged target. This is a sufficient mechanism; zero revealed residual can still permit reversal by spectral reordering. Supplement E gives the complete residual-revelation theorem and proof, including that alternative.

The exact witness in Figure~\ref{fig:c1-headline} makes the mechanism concrete. On independent uniform signs $(a,b)$, take $T(z,z')=(1+z^\top Mz')/4$ with
\[
 M=\begin{pmatrix}.3&.1\\.1&.1\end{pmatrix}.
\]
The old source and fixed target observe $a$; the refined source observes both bits. At width one, its optimum changes from $a$ to $\cos(\pi/8)a+\sin(\pi/8)b$. The loss changes from zero to $2-2\cos(\pi/8)$ while both floors remain zero. Supplement E contains the full construction; the other refinement and width examples are in Supplements E and H and section 26 of the technical report accompanying the code release.

\paragraph{Why the bound holds.}
Exact agreement gives $G_1U=U$ and $A_1E=0$: both old encoders recover the common world frame, while the source cannot see its training residual.
Refinement preserves that recovery. Thus $V=A_1'U$ is an isometry and $Q=VV^*$ projects onto the still-feasible shared frame.
The newly visible component satisfies
\[
 (I-Q)B_1'V=A_1'E,\qquad \norm{A_1'E}_\HS=h.
\]
Every refined optimal projector $P'=F_1'F_1'^*$ commutes with $B_1'$, even when its cutoff ties.
In a spectral basis, each entry of a commutator is scaled by an eigenvalue difference of magnitude at most $D$. Consequently,
\[
 \sqrt{2}h=\norm{[B_1',Q-P']}_\HS
 \leq D\norm{Q-P'}_\HS.
\]
Let $s=\norm{(I-Q)F_1'}_\HS$ measure displacement from the old shared space.
Equal-rank projector geometry gives $\norm{Q-P'}_\HS=\sqrt{2}s$, and principal-angle identities give $\Loss'\geq s^2$.
Combining them yields the theorem's positive lower bound.
The obstruction is therefore loss of invariance of a feasible shared frame, not loss of the information needed to represent it (full proof in Supplement E).

\subsection{A sufficient condition for stable selection}\label{sec:selection}
A common world block remains close to the selected features when its observability error is small relative to its spectral separation. Assume $1\leq k<N$, $\mu_k>0$ and $\delta=\mu_k-\mu_{k+1}>0$. Let $\Phi$ frame the leading world block, $P=\Phi\Phi^*$ its projector, and $t=\norm{T}_\op$ the operator norm. Define the channel error and normalized observable image by
\begin{equation}
 \epsilon_m=\norm{(I-G_m)P}_\op,\quad
 R_m=A_m\Phi(\Phi^*G_m\Phi)^{-1/2}.
\end{equation}
Small $\epsilon_m$ means that the channel nearly preserves every direction in this world block. The normalization makes $R_m$ an orthonormal frame; its inverse square root exists when $\epsilon_m<1$.

\begin{theorem}[Selection through a channel]\label{thm:selection}
Under the finite channel model above, suppose $\epsilon_m<1$ and
\begin{align}
 \gamma_m={}&\mu_k(1-\epsilon_m)-\max(\mu_{k+1},0)\notag\\
 &-\frac{\max(0,-\mu_N)\epsilon_m^2}{1-\epsilon_m}>0.
\end{align}
Every width-$k$ spectral optimum $F_m$ obeys
\begin{equation}
 \min_{O\in O(k)}\norm{F_m-R_mO}_\HS
 \leq\frac{2\sqrt{2k}\,t\epsilon_m}{\gamma_m\sqrt{1-\epsilon_m}}=: \tau_m.
\end{equation}
For positive semidefinite $T$, the gap condition is $\epsilon_m<\delta/\mu_k$.
\end{theorem}

The bound gives a concrete stability guarantee: each optimum lies near its own observable image of the same world block, up to rotation, when the displayed ratio is small. A positive denominator alone does not ensure a small displacement. For positive semidefinite $T$, the condition also guarantees a strict observed cutoff. Exact selection of $R_m$ additionally requires zero off-block residual. The bound specializes classical perturbation estimates~\cite{yu2015}; Supplement F gives the complete block theorem and its non-observability corollary, with alignment consequences in G.

\paragraph{Consequence for alignment.}
For two width-$k$ channels satisfying Theorem~\ref{thm:selection}, let $\Loss_{\rm ref}$ be the paired loss between the normalized reference frames $R_1,R_2$.
The alignment bounds in Supplement G give
\begin{align}
 |\sqrt{\Loss}-\sqrt{\Loss_{\rm ref}}|&\leq\tau_1+\tau_2,\notag\\
 0\leq\Loss-\Loss_\star
 &\leq4k(\epsilon_1+\epsilon_2)\notag\\
 &\quad+2\sqrt{k}(\tau_1+\tau_2).
\end{align}
The first bound compares selected features with a shared world reference; the second also accounts for observation error.
At fixed width, small observation errors and small frame displacements give small excess alignment loss.
Thus the condition supplies a positive population guarantee with both quantities visible, rather than assuming that successful subspace selection attains the information floor.

Stable frame selection and attaining the information floor are distinct. Exact selection of both reference frames can still leave positive excess loss; conversely, displaced frames can attain the floor. Supplement G preserves both counterexamples and the reference-loss term needed for alignment bounds. The observability condition is sufficient, not necessary. Neural feature covariance gaps and scene fractions do not certify its world quantities (technical report, section 16.5). The empirical investigation therefore measures recipe and observation effects without interpreting them as estimates of the population condition.

\section{Empirical facts and their limits}\label{sec:experiments}\label{sec:practical}
In the default full-data Flickr cohort, good-view training leads; averaging known same-image captions improves fixed-encoder retrieval.
The question is whether better access to observations suffices for independently trained encoders to align.
The population results separate available information from selected alignment; the real-data measurements establish recipe-dependent retrieval, without measuring the information floor or identifying that population mechanism.

\subsection{Trained encoders on the finite worlds}\label{sec:n1-trained}
We test the population mechanism under optimization and finite samples in two synthetic worlds.
Independent multilayer perceptrons (MLPs) use the corrected batch-whitened objective with numerical jitter (Supplement P), five seeds and fresh samples as source reliability increases.
Mean loss rises $.384\to1.982$ in $W_a$ (floor $.38$) and $.003\to.167$ in $W_b$ (floor $0$); width-two source repair gives $.378$.
Population-optimum agreement is $\geq.9965$ outside the registered near-tie exclusion.
The $W_a$ rank criterion fails ($.783<.8$), with largest jump $.70\to.75$; finite evaluation fluctuations reorder plateau losses even for population features ($.667$).
The transformer repeats the verdicts; variance/covariance penalties (VICReg-style~\cite{vicreg2021}) reproduce scalar reversals but not repair. Fixed data and a sliced Gaussianity penalty (SIGReg-style~\cite{lejepa2025}) give mean increases outside the registered endpoint and optimum-agreement tolerances (Supplement P).

\subsection{A bounded view and exposure comparison}
The default Flickr view effect survives a sequence-exposure control, with limits on causal attribution.
Good-view JEPAs predict between masked spans from captions of the same image; bad views draw spans from one caption.
Both train on Flickr30k's $29{,}000$ images with five captions each.
Next-token prediction (NTP) uses causal attention and mean non-pad pooling, whereas JEPA uses bidirectional attention and classification-token ([CLS]) features.
The shared corpus therefore does not establish fixed information across recipes.
The default Flickr comparison uses a fixed DINOv2~\cite{oquab2023dinov2} image reference and $1{,}014$ known validation pairs to fit the centered Procrustes map.
Its final gallery uses caption~0. Flickr development diagnostics use a separate fit/score split (Supplements I--J); COCO calibration and test splits are specified in K.2 and M, with a fixed FP32 evaluation pipeline.
We evaluated eighteen prespecified encoders once on the sealed COCO test set: nine COCO-trained encoders from fully surviving matched seeds and nine fixed Flickr-trained encoders. Independent reconstruction matches every raw and whitened retrieval rank.
All other COCO measurements are development-only.
Separately, Flickr replication scores use a common image reference introduced by an amendment after earlier test scoring; Supplement I records the original scores and additional accesses.
R@1 measures image-to-caption retrieval in a $1{,}000$-caption gallery; wR@1 adds validation-fitted whitening.

Good views lead in all ten nominal run indices, with mean R@1 $0.250$, versus $0.133$ for bad views and $0.118$ for next-token prediction.
The ordering also holds for wR@1 and mutual $10$-nearest-neighbor agreement.
Initialization preceded nominal seeding, and hardware varies across cohorts.
Matching the JEPA sequence count with eight-caption next-token training does not improve retrieval in the three-run comparison.
This narrows the sequence-count explanation; token exposure and compute remain unmatched.
Two-view good JEPA collapses in two of three runs.
The sole surviving good/bad pair with matching full initial parameters gives $0.238/0.106$, after a change in construction policy.
These controls do not isolate the objective.
Supplement K.1 gives all three exposure-control contrasts and their initialization and hardware limits; Supplements I and L retain calibration, the seeding cutover and all failures.

\subsection{More observations improve frozen-encoder retrieval}
\label{sec:c1-averaging}
Averaging known same-image observations improves retrieval with frozen encoders, while retaining good views $>$ bad views $>$ next-token in the reported arm means.
This prospectively specified Flickr analysis is a \emph{second planned access (extension)}, informed by historical and development evidence; it requires known same-image caption groups and paired validation calibration, and no encoder receives additional training.

\begin{figure}[t]
\centering
\begin{tikzpicture}
\begin{axis}[frontier,
 width=\columnwidth,height=4.7cm,
 xmin=.8,xmax=5.2,xtick={1,2,3,5},
 ymin=.08,ymax=.42,ytick={.1,.2,.3,.4},
 yticklabel style={/pgf/number format/fixed,/pgf/number format/precision=3,/pgf/number format/fixed zerofill},
 xlabel={Known same-image captions $n$},
 ylabel={Raw image-to-caption R@1},
 legend columns=3,
 legend style={at={(.5,1.05)},anchor=south,font=\footnotesize,column sep=3pt},
 legend cell align=left]
\addplot[good,error bars/.cd,y dir=both,y explicit]
 table[x=n,y=good,y error=good_sd]{figures/data/c1-averaging-raw.dat};
\addlegendentry{Good views}
\addplot[bad,error bars/.cd,y dir=both,y explicit]
 table[x=n,y=bad,y error=bad_sd]{figures/data/c1-averaging-raw.dat};
\addlegendentry{Bad views}
\addplot[ntp,error bars/.cd,y dir=both,y explicit]
 table[x=n,y=ntp,y error=ntp_sd]{figures/data/c1-averaging-raw.dat};
\addlegendentry{Next-token}
\end{axis}
\end{tikzpicture}
\caption{Known-group caption averaging raises raw image-to-caption retrieval for all three recipe means.
Each gallery item averages the first $n$ captions of one known image; $n=1$ uses caption~0.
Points show means $\pm$ one standard deviation over ten fixed encoders per arm, with paired validation calibration.
This planned follow-up reuses previously evaluated Flickr images.
The prespecified raw-retrieval comparator is the mean of five singleton galleries; Supplement K.3 gives the qualifications.}
\label{fig:c1-averaging}
\end{figure}
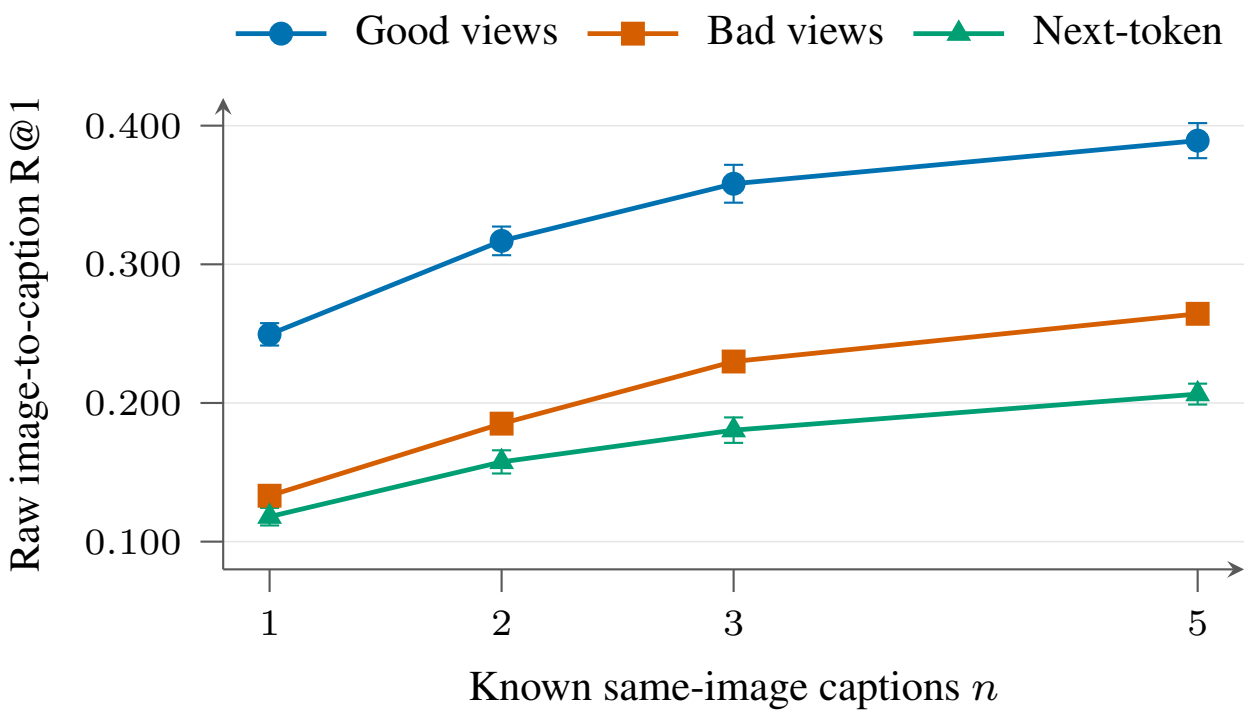

In raw geometry, we average caption embeddings into one prototype per image, retaining the caption-0 calibration means and orthogonal map.
Image-to-caption R@1 rises from $.250$ to $.389$ for good views, $.133$ to $.264$ for bad views, and $.118$ to $.206$ for next-token when moving from one to five captions (Fig.~\ref{fig:c1-averaging}).
These endpoints use caption~0 as the single-caption gallery and agree with the unified reference at $n=1$; against the prespecified comparator, the \emph{mean of five singleton galleries} (one per caption position), all $30/30$ encoders improve, with arm-mean gains $.145/ .131/ .107$.

A separate $k=32$ analysis averages caption queries and uses validation-fitted, $n$-specific whitening and paired maps.
Caption-to-image R@1 improves for $30/30$ encoders, with gains $.063/ .057/ .054$.
Its direction and geometry differ from the raw prototype-gallery task; the absolute recalls are not interchangeable.
The prespecified shuffle screen gives negative arm-mean gains in both geometries, without establishing conditionally independent and identically distributed captions.

The original development $k=128$ mean squared error (MSE) sequence failure remains part of the evidence.
The calibration-expansion criterion still fails: only $14/30$ MSE sequences are nonincreasing, below the required $15$.
The image-width sequence criterion also fails ($18/30$, requiring $25$), despite endpoint improvement.
These finite-sample gains establish neither a measured information floor nor unassisted deployment; inference requires additional observations and their embeddings.
Supplement K.3 gives the full averaging protocol, comparisons and reference reconciliation.

\subsection{Identity codes in the caption channel}\label{sec:n2-codes}
A pre-registered intervention asks whether a stable image-identity code inserted into every caption view changes what independently trained text encoders select (Supplement Q).
Codes of $4$, $8$ or $16$ bits from a hash of the image identity are inserted after the classification token in the default good-view recipe; fresh-random and constant $16$-bit codes control for the insertion; six arms per seed share initialization; scoring uses development rows, the fixed DINOv2 reference and known pairs.
Every identity-coded arm has near-chance retrieval with the code present or removed (arm means $.001$--$.007$; Table~\ref{tab:n2-main}), while random and constant codes retain R@1 of $.293$ and $.297$ versus $.301$ for the base; the registered strict dose ordering fails, as do the probe, residual and loss orderings.
All four-bit runs and one eight-bit run meet the near-collapse screen; the other eight- and sixteen-bit runs have low loss and predict the identity bits ($.925$ and $.926$; $.607$--$.638$) despite near-chance retrieval.
The pre-registered follow-up (Supplement Q.1) places the first sampled R@1 $\leq.01$ crossing in $(0,1]$ bits: every one- and two-bit run has near-chance retrieval and near-collapse, but these one-token arms lack matched insertion controls.
Sixteen-bit garbling at flip probability $.40$ retains random-code-like retrieval ($.292$); at $.25$, two runs retain high retrieval and one near-collapses, so the registered garbling ordering fails.
One recipe and three seeds do not instantiate Theorem~\ref{thm:reversal}: the hash code is not shown independent of caption content, the insertion is not a strict refinement of the caption channel, and no information floor is estimated.
\begin{table}[t]
\centering
\caption{Caption-code intervention and its pre-registered follow-up on Flickr development rows ($507$ calibration pairs, $507$ scoring captions; three seeds per arm; the follow-up reuses the original rows; equal-weight means including near-collapsed runs). R@1: image-to-caption recall against the fixed DINOv2 reference with the code present (random ranking $1/507\approx.002$); no-code: code removed at evaluation; 10-NN: shared $10$-nearest-neighbor fraction; probe: held-out linear accuracy on the true identity bits (unflipped bits for the garbled arms; chance $.5$); loss: mean of the last $100$ steps; collapsed: centered/total feature RMS below $10^{-5}$; flip $q$: sixteen identity bits, each flipped with probability $q$, fresh per view. Supplement Q lists every run and criterion.}
\label{tab:n2-main}
\setlength{\tabcolsep}{4pt}
\footnotesize
\begin{tabular}{@{}lcccccc@{}}
\toprule
Code & R@1 & No-code & 10-NN & Probe & Loss & Collapsed \\
\midrule
None & $.301$ & $.301$ & $.272$ & $.499$ & $.79$ & $0/3$ \\
1 bit & $.001$ & $.002$ & $.021$ & $.506$ & $1.24$ & $3/3$ \\
2 bits & $.007$ & $.003$ & $.020$ & $.493$ & $1.24$ & $3/3$ \\
4 bits & $.001$ & $.004$ & $.023$ & $.498$ & $1.24$ & $3/3$ \\
8 bits & $.001$ & $.002$ & $.022$ & $.782$ & $.51$ & $1/3$ \\
16 bits & $.003$ & $.006$ & $.020$ & $.624$ & $.17$ & $0/3$ \\
Flip $.25$ & $.197$ & $.171$ & $.188$ & $.500$ & $.94$ & $1/3$ \\
Flip $.40$ & $.292$ & $.276$ & $.270$ & $.500$ & $.79$ & $0/3$ \\
Random 16 & $.293$ & $.268$ & $.273$ & $.499$ & $.79$ & $0/3$ \\
Constant 16 & $.297$ & $.267$ & $.273$ & $.503$ & $.79$ & $0/3$ \\
\bottomrule
\end{tabular}
\end{table}

\subsection{Reliability and scope limits}\label{sec:c1-collapse}
\begin{figure*}[t]
\begingroup
\centering
\definecolor{c2imagebase}{HTML}{555555}
\definecolor{c2imagemone}{HTML}{0072B2}
\definecolor{c2imagemtwo}{HTML}{D55E00}
\pgfplotsset{c2imageaxis/.style={
  font=\small, tick label style={font=\small},
  label style={font=\small}, title style={font=\small\bfseries},
  axis lines=left, axis line style={black!65,line width=.5pt},
  tick align=outside, tick style={black!65},
  ymajorgrids=true, major grid style={black!12,line width=.3pt},
  scaled ticks=false, enlargelimits=false,
  /pgf/number format/fixed, /pgf/number format/fixed zerofill,
  /pgf/number format/precision=3}}
\begin{minipage}[t]{.56\linewidth}
\centering
\begin{tikzpicture}
\begin{axis}[c2imageaxis,
  width=\dimexpr\linewidth-16pt\relax,height=6.2cm,
  title={(a) Development: nine final encoders},
  xmin=.108,xmax=.140,ymin=.035,ymax=.051,
  xtick={.110,.120,.130,.140},ytick={.036,.040,.044,.048},
  xlabel={Image-only proxy $Q$},
  ylabel={Paired-calibrated recall $A$},
  legend style={at={(.03,.98)},anchor=north west,draw=none,
    fill=white,font=\small,cells={anchor=west},inner sep=2pt},
  clip=false]
\addplot[only marks,c2imagebase,mark=*,mark size=2.5pt]
  table[x expr=\thisrow{q_count}/5070,y expr=\thisrow{a_hits}/15210]
  {figures/data/c2-image-baseline.dat};
\addlegendentry{Baseline}
\addplot[only marks,c2imagemone,mark=square*,mark size=2.5pt]
  table[x expr=\thisrow{q_count}/5070,y expr=\thisrow{a_hits}/15210]
  {figures/data/c2-image-m1.dat};
\addlegendentry{400 epochs}
\addplot[only marks,c2imagemtwo,mark=triangle*,mark size=3pt]
  table[x expr=\thisrow{q_count}/5070,y expr=\thisrow{a_hits}/15210]
  {figures/data/c2-image-m2.dat};
\addlegendentry{Sixteen views}
\node[above left,inner sep=2pt] at (axis cs:{616/5070},{633/15210}) {3};
\node[below,inner sep=3pt] at (axis cs:{625/5070},{625/15210}) {4};
\node[below right,inner sep=2pt] at (axis cs:{653/5070},{628/15210}) {5};
\node[right,inner sep=3pt] at (axis cs:{683/5070},{662/15210}) {3};
\node[left,inner sep=3pt] at (axis cs:{673/5070},{683/15210}) {4};
\node[above right,inner sep=2pt] at (axis cs:{687/5070},{734/15210}) {5};
\node[below right,inner sep=2pt] at (axis cs:{570/5070},{559/15210}) {3};
\node[above left,inner sep=2pt] at (axis cs:{564/5070},{568/15210}) {4};
\node[above right,inner sep=2pt] at (axis cs:{582/5070},{594/15210}) {5};
\end{axis}
\end{tikzpicture}

{\small Sixteen-view seed 5: good $=$ bad $=225/5{,}070$.\par
\textbf{Strict ordering and joint criterion not met.}\par}
\end{minipage}\hfill
\begin{minipage}[t]{.42\linewidth}
\centering
\begin{tikzpicture}
\begin{axis}[c2imageaxis,
  width=\dimexpr\linewidth-4pt\relax,height=6.2cm,
  title={(b) Test: selected 400-epoch training},
  xmin=2.5,xmax=5.5,ymin=0,ymax=.004,
  xtick={3,4,5},xticklabels={3,4,5},
  ytick={0,.001,.002,.003,.004},
  xlabel={Construction seed},
  ylabel={$\Delta$ mean R@1 (400 epochs $-$ baseline)},
  clip=false]
\addplot[ycomb,c2imagemone,line width=1pt,mark=square*,mark size=2.8pt,
  point meta=explicit symbolic,nodes near coords,
  every node near coord/.append style={font=\small,text=black,above,yshift=3pt}]
  table[x=seed,y=mean_gain,meta=hit_gain] {figures/data/c2-image-test.dat};
\end{axis}
\end{tikzpicture}

{\small Mean over nine fixed text encoders.\par
Labels: extra hits per $9{,}000$ queries.\par}
\end{minipage}
\caption{Longer image training raises both development measures and gives small mean test gains; using sixteen views lowers both development measures and strict ordering fails.
\textbf{(a)} Nine finals from three construction seeds on one Flickr dataset; point labels identify seeds.
$Q$ is centered DINOv2 $10$-neighbour agreement; $A$ is paired-calibrated image-to-caption R@1 against thirty fixed text encoders.
Axes divide exact counts by $5{,}070$ ($Q$) and $15{,}210$ ($A$).
The exact good/bad tie defeats strict good $>$ bad $>$ next-token ordering and the joint development criterion.
\textbf{(b)} The 400-epoch condition was selected using mean development $Q$ alone; test gains are differences in mean recall over nine fixed text encoders, not gains for every individual pair.
Shared images/text references and reused baselines make the cohort dependent.
Exposure, learning-rate horizon and loss scale confound interpretation; the scatter is descriptive, and spectral cause and information floor remain unidentified.
Supplement K.4 gives the protocol, criteria and access history.}
\label{fig:c2-image-results}
\endgroup
\end{figure*}
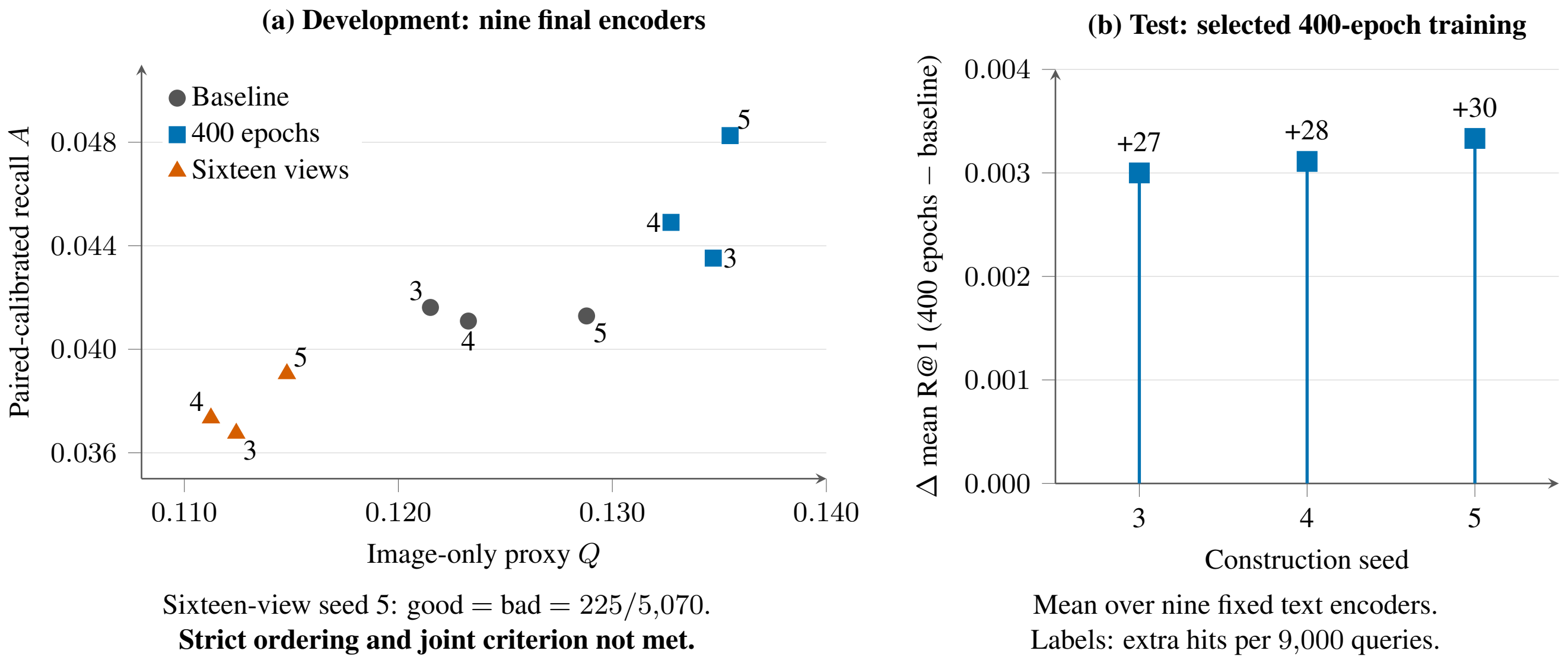
On full COCO at the Flickr-length schedule, the good-view survivor lead does not carry over to all-run performance (Table~\ref{tab:cfinal-coco-main}).
On Flickr development images, the three good-view survivors average R@1 $=.233$, versus $.130/.117$ for the six survivors in each competing arm.
These unequal survivor populations do not form matched-seed mean contrasts.
For COCO development R@1, the three fully surviving matched seeds put good views above both competitors and above $0.130$, but strict good $>$ bad $>$ next-token ordering holds in only $2/3$: seed $13$ has next-token above bad views.
The prespecified universal surviving-seed ordering is therefore not established.

On the sealed COCO test set, good views lead both comparators in $3/3$ fully surviving matched seeds ($13,16,17$) on all four metrics in Table~\ref{tab:cfinal-coco-test}.
Mean test R@1 is $.106/ .050/ .050$ for good views, bad views and next-token prediction, respectively.
Bad views and next-token prediction are within $16$ R@1 hits out of $5{,}000$ in every seed.
Strict good $>$ bad $>$ next-token ordering holds in $2/3$ seeds on test R@1 (seed $16$ fails), $3/3$ on mutual $10$-NN and wR@1, and $1/3$ on R@5 (seed $16$ only).
The development comparison had a different failing seed ($13$), so the bad-versus-next-token ordering on COCO-trained encoders is not resolved by these data.

These are recipe-reliability measurements with known paired development calibration.
Nearby bad/next-token means establish neither equivalence nor significance, and six seeds do not establish a population collapse probability.
Eligible seeds $13$ and $16$ compare H100 JEPAs with Max-Q next-token runs; parameters, pooling, view/token exposure and compute also differ.
Development rows are reused for training validation and development scoring; the sealed COCO test was then accessed once under the prespecified protocol.
Independent reconstruction reproduces the sealed-test retrieval ranks. A separate development reconstruction found four changed secondary Flickr-projector recall cells (Supplement M).
Supplement K.2 gives the matched development and sealed-test rows and L.5 the collapse counts and all-run versus survivor denominators; further historical endpoints and controls are archived in the separate technical report.
No theorem here explains collapse.

\begin{table}[t]
\centering
\caption{COCO development image-to-caption R@1 with known paired calibration. All-run means include all six runs per arm; survivor means condition on noncollapse and have the stated unequal denominators. The good-view survivor lead does not persist in all-run means. Supplement L.5 defines collapse; M discusses numerical refits.}
\label{tab:cfinal-coco-main}
\setlength{\tabcolsep}{5pt}
\begin{tabular}{@{}lcrrr@{}}
\toprule
Arm & \shortstack{Backbone\\collapse} & \shortstack{All-run R@1\\$n=6$} & \shortstack{Survivor\\R@1} & \shortstack{Surv.\\$n$} \\
\midrule
Good & $3/6$ & $0.079$ & $0.157$ & $3$ \\
Bad & $0/6$ & $0.086$ & $0.086$ & $6$ \\
Next-token & $0/6$ & $0.083$ & $0.083$ & $6$ \\
\bottomrule
\end{tabular}
\par\smallskip
\begin{minipage}{\columnwidth}
Good/bad projector collapse counts agree; next-token has no projector. Survivor means are not matched-seed contrasts.
\end{minipage}
\end{table}

\begin{table*}[t]
\centering
\caption{Sealed $5{,}000$-image COCO test, accessed once under the prespecified protocol. Backbone features use caption~0, maps fitted on $2{,}500$ known calibration pairs, and pessimistic retrieval ties. Known image--caption identities define calibration, retrieval correctness and neighborhood correspondence. The test gallery has $5{,}000$ images versus $2{,}500$ development scoring images, with different queries: score levels are not comparable to the development rows. R@$k$ denotes recall at rank $k$, wR@1 recall after validation-fitted whitening, and mutual $10$-NN the shared $10$-nearest-neighbor fraction. The saved valid neighbor choices are used; tied-neighbor choices can affect its last digits. Panel (a) conditions on survival in all three arms; seeds $14,15,18$ have no test score in any arm, so no all-six-seed test mean exists. Strict-order rows test good $>$ bad $>$ next-token using unrounded scores.}
\label{tab:cfinal-coco-test}
\small
\begin{minipage}[t]{0.49\textwidth}
\centering
\begin{tabular}{@{}clrrrr@{}}
\toprule
\multicolumn{6}{c}{(a) COCO-trained, fully surviving matched seeds} \\
Seed & Arm & R@1 & R@5 & $10$-NN & wR@1 \\
\midrule
$13$ & Good & $.107$ & $.286$ & $.185$ & $.078$ \\
$13$ & Bad & $.050$ & $.165$ & $.107$ & $.041$ \\
$13$ & Next-token & $.048$ & $.169$ & $.105$ & $.037$ \\
$16$ & Good & $.107$ & $.297$ & $.184$ & $.076$ \\
$16$ & Bad & $.051$ & $.165$ & $.106$ & $.040$ \\
$16$ & Next-token & $.054$ & $.163$ & $.104$ & $.039$ \\
$17$ & Good & $.103$ & $.289$ & $.184$ & $.080$ \\
$17$ & Bad & $.049$ & $.161$ & $.108$ & $.044$ \\
$17$ & Next-token & $.047$ & $.170$ & $.105$ & $.035$ \\
\midrule
$13$ & Strict order & Yes & No & Yes & Yes \\
$16$ & Strict order & No & Yes & Yes & Yes \\
$17$ & Strict order & Yes & No & Yes & Yes \\
\bottomrule
\end{tabular}
\end{minipage}\hfill%
\begin{minipage}[t]{0.49\textwidth}
\centering
\begin{tabular}{@{}clrrrr@{}}
\toprule
\multicolumn{6}{c}{(b) Fixed Flickr-trained encoders} \\
Seed & Arm & R@1 & R@5 & $10$-NN & wR@1 \\
\midrule
$0$ & Good & $.059$ & $.187$ & $.138$ & $.043$ \\
$0$ & Bad & $.038$ & $.131$ & $.101$ & $.032$ \\
$0$ & Next-token & $.033$ & $.119$ & $.089$ & $.024$ \\
$1$ & Good & $.062$ & $.180$ & $.138$ & $.047$ \\
$1$ & Bad & $.037$ & $.129$ & $.100$ & $.036$ \\
$1$ & Next-token & $.034$ & $.122$ & $.090$ & $.022$ \\
$2$ & Good & $.057$ & $.178$ & $.138$ & $.044$ \\
$2$ & Bad & $.037$ & $.133$ & $.101$ & $.035$ \\
$2$ & Next-token & $.034$ & $.118$ & $.091$ & $.024$ \\
\midrule
Mean & Good & $.059$ & $.182$ & $.138$ & $.045$ \\
Mean & Bad & $.037$ & $.131$ & $.101$ & $.034$ \\
Mean & Next-token & $.034$ & $.119$ & $.090$ & $.024$ \\
\bottomrule
\end{tabular}
\end{minipage}
\end{table*}

Separately, all $10/10$ stretched-schedule runs collapse across three pools, including original Flickr.
Reused and selected controls establish persistence in tested executions, not population failure rates or hardware invariance (Supplement L).

The remaining comparisons test whether the default recipe advantage extends across target choice, training-data coverage and image-side training.
Neither tested cross-state target program meets its respective registered replicated-gain rule; all eight tested width-$1{,}024$ models collapse.
Supplement L retains the diagnostic thresholds, width outcomes and DINOv2-derived target contrasts, including collapsed controls, with full records in the technical report accompanying the code release. See its sections 31--32.

In the five-fraction scaling series, the seed-mean good-minus-bad gap grows, but strict ordering fails its registered rule.
With fixed DINOv2 image features and paired validation calibration, the three-seed mean good-minus-bad backbone R@1 gaps are $0.011/0.019/0.055/0.092/0.116$ at $10/25/50/75/100\%$ training images.
The $25/50\%$ points reuse earlier baseline runs; the $10/75/100\%$ points are new matched runs with first planned final accesses on the previously evaluated Flickr gallery.
Strict good $>$ bad $>$ next-token ordering holds in $6/9$ new matched triples, including all three added $75\%$ triples, so the prespecified all-seed ordering criterion fails.
At $10\%$ coverage, seed $1$ puts good views below both alternatives.
These prior-informed, dependent finite-sample results establish neither population scaling nor every-seed growth (Supplement K).

\label{sec:c1-image-side}
Image-side interventions extend this recipe dependence, but do not establish strict text-arm ordering (Fig.~\ref{fig:c2-image-results}).
Across nine final image encoders, the image-only probe $Q$ measures the fraction of shared cosine $10$-nearest neighbours between image-JEPA and DINOv2 features, centered using development-fit rows.
It covaries with $A$, paired-calibrated image-to-caption R@1 against thirty fixed text encoders (Spearman $0.917$; $23/23$ prespecified separated pairs concordant).
Training the image JEPA twice as long raises $Q$ in all three construction seeds; selected by development $Q$ before final access, this condition improves mean test recall over the nine original fixed Flickr text encoders by about $0.003$ in every seed.
Sixteen-view training lowers both $Q$ and $A$ in all three seeds.
One exact good/bad tie defeats strict good $>$ bad $>$ next-token ordering, so the joint development criterion is not met.
These dependent comparisons on one dataset neither measure an information floor nor identify a spectral cause; the interventions also change training exposure.
Supplement K.4 gives the prespecified criteria, aggregate rows and access history.

\section{Related work}
The unrestricted whitened alignment optimum is classical: Huang et al.~\cite[Prop.~5]{huang2019} express it through maximal-correlation features, and Calmon et al.~\cite[Thms.~1,3]{calmon2017} identify the corresponding principal inertia components and their data processing. Stochastic augmentation spectra are established by HaoChen et al.~\cite{haochen2021} and Johnson et al.~\cite{johnson2023}, while Cabannes et al.~\cite{cabannes2023} analyze direction selection by augmentations and inductive bias. Projected dynamics and Rayleigh--Ritz results relate observability to spectral preservation~\cite{nueske2021,knyazev2010}; our displacement estimate uses the aligned-frame bounds of Yu et al.~\cite{yu2015}.

Platonic representation studies motivate asking when independent encoders align~\cite{huh2024,v1}, and alignment-measurement studies set the limits our neural comparisons retain~\cite{groger2026,koepke2026}. Recent work separates shared information from empirical alignment~\cite{tjandrasuwita2025} and common relations from objective-dependent geometry~\cite{shi2026}. Sergazinov et al.~\cite[Sec.~3.2]{sergazinov2025} show that rank truncation can discard shared directions; Yang and Ma~\cite[Sec.~2.3]{yangma2025} show that strong individual structure can defeat stacked SVD. Koepke et al.~\cite[Secs.~4.1--4.3]{koepke2026} examine how many-to-many observations and gallery size affect coarse and exact-item agreement. These studies already establish limits of alignment and low-rank selection; our question fixes the world law, training objective and comparison target while refining one observation channel.

The residual-to-loss consequence of Theorem~\ref{thm:reversal} starts from exactly agreeing optima and needs no refined cutoff-gap assumption. The bounded comparison of $47$ works in Supplement O found prior fixed-rule risk increases under Blackwell refinement~\cite[Prop.~2]{iqbal2026designing}, lower representation similarity as training data grow~\cite[Sec.~4.3]{chung2021similarity}, and the residual/subspace inequality~\cite[Thm.~3.1]{massey2021spread}, but no inspected statement combining the refinement, exact-agreement, fixed-target and every-optimum conclusions; priority remains open. The sufficient channel condition is a specialization with a matched two-bit boundary, and same-state inertness under state-identifying observations is a consequence of Balestriero and LeCun's state/nuisance decomposition~\cite[App.~A.4]{v1}.

\section{Limitations}
The population results separate information and selection under exact centering, whitening and conditional independence; they do not model neural optimization or explain collapse.
Feature covariance gaps and scene traces do not establish the world gaps or observability required by the theorem.
The synthetic study replaced its registered fixed-ridge objective through a recorded amendment before corrected runs (Supplement P).
On fixed Flickr development features, the observability/gap proxy $Q_{\rm obs}$ fails its displacement-correlation and arm-order criteria; its joint residual/retrieval and $90\%$-pair criteria are undefined. All $93$ defined inequalities among $135$ pairs ($42$ undefined) hold but are loose by over four orders of magnitude. The primary below-$.2$ falsifier is not established. These ground-truth-assisted proxies do not estimate the theorem's operators or world-block displacement (Supplement R).

The replicated default-recipe advantage is established at Flickr scale; universal three-arm ordering is not established for COCO-trained encoders.
Secondary Flickr-projector refits show numerical sensitivity despite reproducible primary backbone results.
Shared data do not fix the information available across recipes.
Nominal construction seeds, attention and pooling differences, unequal token exposure and compute, hardware variation, and survivor selection limit attribution.
Known groups and paired calibration assist observation averaging; its failed secondary endpoints are reported alongside its gains.
Finite calibration, nonunique fitted maps, shared encoders and evaluation images, and unassessed pretraining overlap limit generalization; the supplement preserves historical file-read deviations and pre-fit filtering.
The image-side result concerns three construction seeds on one dataset; its small mean test gain does not establish improvement for every image/text pair, and strict text-arm ordering fails.
COCO findings are development-only except for one prespecified test access of eighteen encoders; historical pooled and survivor statistics remain development results.
Neither five-point scaling nor diagnostics estimate an information floor, establish a population scaling law, or support web-scale, language-model or video claims.
The caption-code studies did not meet their registered dose and garbling orderings (Supplement Q); the attribution rests on bounded audits (Supplement O), not a priority certificate.

{\small\bibliographystyle{ieeenat_fullname}\bibliography{main}}

\clearpage
\onecolumn
\suppressfloats[t]
\raggedbottom
\tolerance=200
\emergencystretch=0pt
\setlength{\leftmargini}{2.5em}
\begin{center}
    {\Large\bfseries\thetitle\par}
    \vspace{0.5em}
    {\large Supplementary Material\par}
    \vspace{1em}
\end{center}
\appendix
\setcounter{table}{0}
\setcounter{figure}{0}
\setcounter{equation}{0}
\makeatletter
\@namedef{theHtable}{supp.\arabic{table}}
\@namedef{theHfigure}{supp.\arabic{figure}}
\@namedef{theHequation}{supp.\arabic{equation}}
\makeatother
\noindent This supplement gives the channel model, the refinement and selection proofs, the experimental protocol and headline cohorts, and the failed predictions that limit their interpretation. Population results assume exact whitening and spectral optima; neural measurements do not identify those population operators. Complete historical tables, auxiliary theory and detailed verification records are retained in a separate technical report.

\section{Finite observation channels}\label{app:channel}
All spaces are real and finite. Let $p(z)>0$, $\Omega_{zx}=\Pr(X=x\mid Z=z)$, and $q(x)=\sum_zp(z)\Omega_{zx}>0$; zero-mass observations are removed. Let $\Pi$ be symmetric, nonnegative, with row sums $p$, and let $T=D_p^{-1}\Pi$ on $H=L^2(p)$. The training endpoints are independent conditional on $(Z,Z')\sim\Pi$, so their joint law is $W=\Omega^\top\Pi\Omega$ with marginal $q$. Use the probability-weighted inner products on $H$ and $K=L^2(q)$; subscripts zero denote centered subspaces.
\begin{proposition}[Channel operator and observability]
Define $Aa=\E[a(Z)\mid X]$ and $A^*b=\E[b(X)\mid Z]$. These are adjoint contractions preserving constants and centered functions. The observation operator is $B=ATA^*$. Moreover $G=A^*A$ is a self-adjoint positive semidefinite Markov contraction, and
\begin{equation}
 \ker(I-G)=\{a:\Var(a(Z)\mid X)=0\text{ a.s.}\}.
\end{equation}
For a deterministic channel $X=s(Z)$, $J=A^*$ is an isometry, $P=JJ^*$ projects onto the $s$-measurable world functions, and $B$ is unitarily equivalent to $PTP$ restricted to $\ran P$.
\end{proposition}
\begin{proof}
Bayes' rule gives $A=D_q^{-1}\Omega^\top D_p$ and $A^*=\Omega$. Thus
\begin{equation}
 \ip{Aa}{b}_q=\sum_{z,x}p(z)\Omega_{zx}a(z)b(x)=\ip{a}{A^*b}_p.
\end{equation}
Conditional Jensen proves contraction. Constant preservation and adjointness give preservation of mean zero. Direct multiplication yields $ATA^*=D_q^{-1}W=B$. Adjointness gives $0\preceq G\preceq I$; its entries are nonnegative and it fixes constants. Total variance yields
\begin{equation}
 \ip{a}{(I-G)a}_p=\norm a_p^2-\norm{Aa}_q^2
 =\E\Var(a(Z)\mid X).
\end{equation}
A positive semidefinite quadratic form vanishes exactly on its kernel. For deterministic $s$, $(Jb)(z)=b(s(z))$ preserves the norm, so $J^*J=I$ and $JJ^*$ is the asserted projection. Finally $B=J^*TJ$ and $JBJ^*=PTP$ on $\ran P$.
\end{proof}
Membership in $\ran A^*$ is weaker than perfect observability. A stochastic $G$ generally is not a projection. The formal view theorem of v1~\cite[App.~A.4]{v1} instead assumes $Z=s_m(X)$, so $A^*A=I$ and $AA^*$ is the observation-space state projection. In that state-revealing case, $B$ contains a copy of $T$ and a zero complementary block; retained world eigenvalues must outrank those zeros. Ambiguous channels lack this isometric inclusion. Exposing $(Z,X)$ would change the feasible functions and would not justify a conclusion for $f(X)$ alone.

Sampling fresh world labels independently from each endpoint's posterior produces $A^*BA=GTG$, generally different from $T$. This is a different probabilistic construction. Conditional-expectation singular values and their information interpretation are established objects~\cite{calmon2017}.

\section{Exact alignment and the channel floor}\label{app:alignment}
Use two channels with common $p$, possibly distinct training operators $T_1,T_2$. Evaluation draws $Z\sim p$, then $X_1,X_2$ independently conditional on $Z$. All operators below are restricted to centered spaces. Whitened features of widths $r=k_1\leq s=k_2$ have synthesis isometries $F_m:\R^{k_m}\to L^2_0(q_m)$, defined by $F_mc=c^\top f_m$. Both widths must be feasible. Orthogonal maps include reflections.
\begin{theorem}[Rectangular alignment]
Let $K=A_1A_2^*$ and $C=F_1^*KF_2=\E[f_1f_2^\top]$. Then
\begin{align}
 L_{r,s}&:=\min_{QQ^\top=I_r}\E\norm{f_1-Qf_2}^2
 =2r-2\norm C_*,\label{eq:supp-exact}\\
 L_{r,s}&\geq2r-2\sum_{j\leq r}\sigma_j(K).\label{eq:supp-floor}
\end{align}
The lower bound is attainable by some whitened encoders. It need not be attained when $F_m$ are chosen separately as leading eigenframes of $B_m=A_mT_mA_m^*$. At cutoff ties the formula holds for each chosen minimizing pair, but its value can depend on that choice.
\end{theorem}
\begin{proof}
Conditional independence gives $C_{ij}=\ip{A_1^*f_{1i}}{A_2^*f_{2j}}_p$. Whitening and row orthonormality give $\E\norm{f_1-Qf_2}^2=2r-2\tr(CQ^\top)$. In a full SVD $C=U[D\ 0]V^\top$, the rows of $M=U^\top QV$ are orthonormal, hence $M_{ii}\leq1$. Therefore $\tr(CQ^\top)=\sum_i\sigma_iM_{ii}\leq\sum_i\sigma_i$, attained by $M=[I_r\ 0]$.

Truncating the singular expansion of $K$ before term $j$ gives a rank-at-most-$(j-1)$ operator $K_{<j}$. Compression by isometries cannot increase operator error, so $\norm{C-F_1^*K_{<j}F_2}_\op\leq\sigma_j(K)$. Any rank-at-most-$(j-1)$ approximation has a kernel vector in the first $j$ right singular directions; its error is at least the $j$th singular value. Truncation attains that bound. Thus $\sigma_j(C)\leq\sigma_j(K)$, proving the floor. Choose the first $r$ left and right singular functions and complete the wider side orthonormally to attain it.
\end{proof}
$K$ is the conditional-expectation operator $b\mapsto\E[b(X_2)\mid X_1]$. Rewhitening the conditional means $\E[f_m\mid Z]$ would remove attenuation and change this estimand. Two noisy versions of one bit have collinear conditional means but realized correlation $\alpha_1\alpha_2<1$.

\begin{proposition}[World-space form]
Set $G_m=A_m^*A_m$ and $S_m=G_m^{1/2}T_mG_m^{1/2}$. Suppose the selected eigenvalues of $B_m$ are positive, and let $V_m$ be orthonormal corresponding eigenframes of $S_m$. A gap is needed only for uniqueness. Then, up to basis rotations,
\begin{equation}
 C=V_1^*G_1^{1/2}G_2^{1/2}V_2.
\end{equation}
For equal widths, put $d_V=\min_O\norm{V_1-V_2O}_\HS$ and
\begin{equation}
 b_m^2=2\tr\bigl(V_m^*(I-G_m^{1/2})V_m\bigr).
\end{equation}
Then $|\sqrt{L_{k,k}}-d_V|\leq b_1+b_2$.
\end{proposition}
\begin{proof}
In the polar decomposition $A_m=U_mG_m^{1/2}$, $U_m$ is an isometry from $\ran G_m$ onto $\ran A_m$ and zero on the complement. Since $B_m=U_mS_mU_m^*$, the nonzero eigenspaces correspond. Positivity prevents zero modes from displacing selected directions. Set $F_m=U_mV_m$; then $A_m^*F_m=G_m^{1/2}V_m$, proving the formula. On the joint law of $(Z,X_m)$, the squared distance between $f_m(X_m)$ and $v_m(Z)$ is exactly $b_m^2$. Triangle and reverse triangle inequalities for every cross-modal rotation, followed by minimization, prove the claim.
\end{proof}
\begin{proposition}[Equal-width mismatch]
On an $N$-dimensional centered world space, let $k<N$ and $\delta=\lambda_k(S_2)-\lambda_{k+1}(S_2)>0$. Under the preceding positivity assumptions,
\begin{align}
 \sqrt{L_{k,k}}\leq b_1+b_2+\frac{2\sqrt2}{\delta}
 \min\{\sqrt{k}\norm{S_1-S_2}_\op,\norm{S_1-S_2}_\HS\}.
\end{align}
\end{proposition}
\begin{proof}
Let $E=S_1-S_2$, $P_m=V_mV_m^*$, and $t=\norm{(I-P_2)V_1}_\HS$. Expanding in an eigenbasis of $S_2$ gives $\tr(S_2(P_2-P_1))\geq\delta t^2$. Optimality for $S_1$ implies $\delta t^2\leq\tr(E(P_1-P_2))$. Projector identities give $\norm{P_1-P_2}_\HS=\sqrt2t$ and $\norm{P_1-P_2}_*\leq2\sqrt{k}t$. For $t>0$,
\begin{equation}
 t\leq\delta^{-1}\min\{\sqrt2\norm E_\HS,2\sqrt{k}\norm E_\op\}.
\end{equation}
If the principal cosines are $c_i$, then $d_V^2=2\sum_i(1-c_i)\leq2\sum_i(1-c_i^2)=2t^2$. This proves a slightly stronger Hilbert--Schmidt constant and hence the displayed bound. The case $t=0$ is immediate; combine with the preceding proposition.
\end{proof}
If $k=N$, world subspace distance is zero without a gap. Bijective deterministic observations have $G_m=I$ and no extra zero modes, so their corollary holds even for nonpositive retained eigenvalues. A shared unique top space gives exact agreement; mismatched kernels recover v1's perturbation form~\cite{v1,yu2015}. State-revealing stochastic observations require positive retained eigenvalues to outrank observation-only zeros. The alignment floor is the classical whitened dependence optimum~\cite{huang2019}; no new Procrustes principle is asserted.

\section{Coarse-graining and spectral location}
Let $T$ act self-adjointly on $H_0$, of dimension $N$. A deterministic observation $X=s(Z)$ gives an observable subspace $\mathcal S=\ran P$ of dimension $d$. Let $\lambda_1\geq\cdots\geq\lambda_N$ be the world eigenvalues and $\mu_1\geq\cdots\geq\mu_d$ those of $PTP|_{\mathcal S}$.
\begin{theorem}[Survival of a leading block]
For $1\leq i\leq d$, $\lambda_i\geq\mu_i\geq\lambda_{i+N-d}$. Suppose $1\leq k\leq d$, $k<N$, and $\lambda_k>\lambda_{k+1}$. For the world top space $E_k$, the following are equivalent: $E_k\subseteq\mathcal S$; equality of the top-$k$ eigenvalue sums; $\mu_i=\lambda_i$ for all $i\leq k$; and every pulled-back optimum spans $E_k$.
\end{theorem}
\begin{proof}
Restricting admissible subspaces in the max--min principle gives the upper interlacing inequality. Applying the min--max principle with subspaces of dimension $d-i+1$ gives the lower one. If $E_k\subseteq\mathcal S$, its first $i$ vectors are admissible and give $\mu_i\geq\lambda_i$ for $i\leq k$, hence equality.

Conversely, let $V$ be a top-$k$ eigenframe of the compression and expand in a world eigenbasis $e_j$. Set $w_j=\norm{V^*e_j}^2$; then $0\leq w_j\leq1$ and $\sum_jw_j=k$. Consequently
\begin{equation}
 \sum_{i\leq k}\lambda_i-\tr(V^*TV)
 \geq(\lambda_k-\lambda_{k+1})\sum_{j>k}w_j.
\end{equation}
Equal traces force $\ran V=E_k\subseteq\mathcal S$ and prove uniqueness. Termwise interlacing makes equality of sums equivalent to equality of all leading values.
\end{proof}
For $k=N$ feasibility forces $d=N$. Without a cutoff gap, equality only says that some maximizing world space is observable. Equality of a single interior Ritz eigenvalue is not an eigenfunction test. For two deterministic channels, the selected pullback frames $V_m$ are isometries and $L_{r,s}=2\sum_{i\leq r}(1-\cos\theta_i)$, where $\theta_i$ are their principal angles. The relevant spaces are the selected spaces, which need not lie in the world leading block.

\begin{proposition}[Qualified commutator bound]
Let $V$ be an orthonormal leading compression frame and $E$ the world top-$k$ projector. If $\gamma=\mu_k-\lambda_{k+1}>0$, then
\begin{align}
 \min_O\norm{V-\Phi_kO}_\HS
 &\leq\frac{\sqrt2}{\gamma}\norm{(I-P)TPV}_\HS\notag\\
 &\leq\frac{\sqrt2}{\gamma}\min\bigl\{\sqrt{k}\norm{[P,T]}_\op,\notag\\
 &\hspace{53pt}\norm{(I-P)TP}_\HS\bigr\}.
\end{align}
\end{proposition}
\begin{proof}
Choose a basis with $PTPV=VM$, $M=\diag(\mu_1,\ldots,\mu_k)$. The full residual is $R=TV-VM=(I-P)TPV$. For $i>k$, $(\lambda_i-\mu_j)\ip{e_i}{v_j}=\ip{e_i}{R_j}$. Every denominator has magnitude at least $\gamma$, so $\norm{(I-E)V}_\HS\leq\norm R_\HS/\gamma$. Principal-angle Procrustes bounds the frame distance by $\sqrt2$ times this quantity. The residual is bounded by both $\sqrt{k}\norm{(I-P)TP}_\op$ and $\norm{(I-P)TP}_\HS$. In the observable/complement decomposition, the commutator's off-diagonal blocks are $B^*$ and $-B$, where $B=(I-P)TP$, so $\norm{[P,T]}_\op=\norm B_\op$.
\end{proof}
The two bounds add for two coarse-grainings of the same block. The spectral-location condition is essential: zero commutators allow different invariant eigenfunctions to be selected. Interlacing and residual estimates are classical~\cite{yu2015}.

\section{Unequal widths and fitted maps}
Use the paired channel model in Sec.~B, with centered whitened $f_1\in\R^r$, $f_2\in\R^s$, $r\leq s$, and $C=\E[f_1f_2^\top]$. Column-vector compression uses $Q:\R^s\to\R^r$ with $QQ^\top=I_r$; the equivalent map for row features is $Q^\top$.
\begin{proposition}[Polar map and expansion]
If $\rank C=r$, the unique minimum-error compression is $Q_*=(CC^\top)^{-1/2}C$. It identifies $\ran C^\top$ in the source. At rank $t<r$, only the $t$ positively correlated directions are fixed; a full source subspace is generally unidentified. Isometric expansion instead has optimum
\begin{equation}
 \min_{QQ^\top=I_r}\E\norm{Q^\top f_1-f_2}^2
 =r+s-2\norm C_*=L_{r,s}+s-r.
\end{equation}
\end{proposition}
\begin{proof}
In Sec.~B's SVD proof, trace equality forces $M_{ii}=1$ whenever $\sigma_i>0$. Unit row norms force every other entry of that row to vanish. At full row rank this determines $M=[I_r\ 0]$ and the polar map. Otherwise the remaining rows admit isometric completions in $s-t$ coordinates. Expansion has squared norms $r$ and $s$ and the same maximized cross term.
\end{proof}
For independent and identically distributed paired samples with finite second moments, sample cross-covariance with fitted means converges almost surely to $C$. At full row rank, inversion and positive-definite square root are continuous near $CC^\top$, so the fitted polar map converges. Estimated whitening preserves this claim if marginal covariances are positive definite and the whitening rule converges. At deficient rank the optimum value is continuous but the full map need not converge; near-zero singular values give no useful finite-sample guarantee.

For injective deterministic observations of a common world operator, unique leading spaces at widths $r,s$ are nested. Compression has $r$ unit cross singular values and zero error; it identifies none of the other $s-r$ directions. Cutoff ties can destroy nesting. For different operators $T_1,T_2$, a gap $\delta_r=\lambda_r(T_2)-\lambda_{r+1}(T_2)>0$ gives
\begin{equation}
 \sqrt{L_{r,s}}\leq\frac{2\sqrt2}{\delta_r}
 \min\{\sqrt r\norm{T_1-T_2}_\op,\norm{T_1-T_2}_\HS\}.
\end{equation}
Indeed, the top-$r$ space of $T_2$ lies in every top-$s$ space; selecting it and applying Sec.~B gives a feasible rectangular map.

A smaller-cutoff gap is \emph{sufficient, not necessary}. If instead $\delta_s=\lambda_s(T_2)-\lambda_{s+1}(T_2)>0$, extend any selected top-$r$ space of $T_1$ to a top-$s$ eigenframe. The equal-width perturbation bound at $s$, followed by retaining its first $r$ coordinates, gives
\begin{equation}
 \sqrt{L_{r,s}}\leq\frac{2\sqrt2}{\delta_s}
 \min\{\sqrt s\norm{T_1-T_2}_\op,\norm{T_1-T_2}_\HS\}.
\end{equation}
A smaller space can rotate inside the larger space at zero compression cost. For general channels with positive retained spectra, apply the smaller-cutoff bound to $S_m=G_m^{1/2}T_mG_m^{1/2}$ and add $b_1+b_{2,r}$ from Sec.~B for the chosen source coordinates.

Extra conditionally mean-zero source coordinates have zero cross-covariance with an independent target given $Z$; so do extra orthogonal world functions. Cross-covariance alone cannot distinguish them. Retaining the old source coordinates cannot worsen compression because extending the old map by zero columns is feasible. Retraining can replace those coordinates.

Rank alone does not settle usefulness. For independent unit-variance signs $Y_1,Y_2,U$, let $X=.5Y_1+.5Y_2+\sqrt{.5}U$. The covariance with $Y_1$ is $[.5]$ and with $(Y_1,Y_2)$ is $[.5,.5]$. Both have rank one, but their nuclear norms are $.5$ and $\sqrt{.5}$; errors are $1$ and $2-\sqrt2$.

For non-isotropic raw source $Y$, compression error is $\tr\Cov(X)+\tr(Q\Cov(Y)Q^\top)-2\tr(CQ^\top)$, whose quadratic term depends on $Q$. With $X=U$, $Y=(10U,V)$ for independent signs, the trace-maximizing map $(1,0)$ has mean squared error (MSE) $81$ while $(0,1)$ has MSE $2$. Thus the released Procrustes trace objective is not raw rectangular least squares without its documented isotropy condition. Cosine retrieval and shrinkage whitening are further distinct estimands.

\section{A solvable family and selection failures}
\begin{theorem}[Independent-bit channels]
Let $Z\in\{-1,1\}^d$ be uniform, $\lambda_i>0$, $\sum_i\lambda_i<1$, and
\begin{equation}
 T(z,z')=2^{-d}\bigl(1+\sum_i\lambda_i z_iz_i'\bigr),
 \qquad\Pi(z,z')=2^{-d}T(z,z').
\end{equation}
In modality $m$, bits pass independently through channels $\Pr(X_{mi}=x\mid Z_i=z)=(1+\alpha_{mi}xz)/2$, $0<\alpha_{mi}\leq1$. Let $S_m$ select the largest $k_m\leq d$ values of $\lambda_i\alpha_{mi}^2$, with strict cutoff gaps, including separation from zero when $k_m=d$. Every optimum is a rotation of $(X_{mi}:i\in S_m)$. For $r=k_1\leq s=k_2$ and conditionally independent evaluation observations,
\begin{align}
 L_{r,s}&=2r-2\sum_{i\in S_1\cap S_2}\alpha_{1i}\alpha_{2i}\notag\\
 &=2(r-|S_1\cap S_2|)
 +2\sum_{i\in S_1\cap S_2}(1-\alpha_{1i}\alpha_{2i}).
\end{align}
\end{theorem}
\begin{proof}
Walsh functions $w_I(z)=\prod_{i\in I}z_i$ form an orthonormal basis. Direct summation gives $T1=1$, $Tz_i=\lambda_i z_i$, and $Tw_I=0$ for $|I|\geq2$. The observation law is uniform; $A_mw_I=(\prod_{i\in I}\alpha_{mi})w_I$, and similarly for $A_m^*$. Thus $B_m$ has singleton eigenvalues $\lambda_i\alpha_{mi}^2$ and zero higher-product eigenvalues. The variational principle and strict cutoffs identify the optima. Conditional independence gives $\E[X_{1i}X_{2j}]=\mathbf1_{i=j}\alpha_{1i}\alpha_{2i}$. The selected cross-covariance has exactly these nonzero singular values on the intersection. Sec.~B gives the error.
\end{proof}
\paragraph{Different coarse-grainings.}
With three bits $(a,b,c)$ and $\lambda=(.45,.30,.15)$, observe $(a,c)$ and $(b,c)$. Removing unavailable Walsh coordinates gives centered spectra $(.45,.15,0)$ and $(.30,.15,0)$. Width one selects independent $a,b$, with error $2$; width two gives principal cosines $(1,0)$ and again error $2$. Both observable projections commute with $T$. The common bit $c$ lies outside the world's leading width-two space. At width one, paired and unrelated candidate embeddings have the same conditional law given the query. With a uniformly randomized true index among $N$ candidates, optimum one-choice success is $1/N$; a pessimistic tie convention can score lower.

\paragraph{Full-rank noisy channels.}
For $\lambda=(.55,.35)$, $\alpha_1=(.9,.4)$, and $\alpha_2=(.4,.9)$, the observed singleton spectra are $(.4455,.056)$ and $(.088,.2835)$. Width one selects disjoint bits with error $2$. Both channels are strictly positive and full rank, and $G_m$ commute with $T$. The centered cross-channel singular values are $(.36,.36,.1296)$, so the scalar floor is $1.28$. Giving the second modality width two attains this floor.

\paragraph{Refinement reversal.}
Keep that world and target $\alpha_2=(.1,.9)$. Change source reliability from $(.1,.9)$ to $(.9,.9)$. Additional independent noise of reliability $1/9$ on the first coordinate degrades the new channel into the old. The old scalar optimum is $b$, with spectrum $(.0055,.2835)$; the new is $a$, with spectrum $(.4455,.2835)$. Loss against the target rises from $.38$ to $2$. By contrast, degradation left-multiplies the cross-channel operator by a contraction, which cannot increase any singular value by the rank-approximation proof in Sec.~B. The unrestricted information floor is therefore monotone.

\subsection{A refinement exposes a hidden training residual}
All spaces and spectra in this subsection are finite, real and centered. Fix the symmetric world law $\pi$, its self-adjoint Markov operator $T$, the target channel $A_2$, a specified target optimum $F_2$, and width $k$. Training endpoints are conditionally independent given their world endpoints; evaluation observations are independent given one world state. Write $A=A_1$, $G=A^*A$ and $B=ATA^*$. A full width-$k$ observation space needs no cutoff to an empty complement. A Blackwell refinement has channel tables $\Omega=\Omega'M$ for a row-stochastic garbling $M$. Its conditional-expectation factorization is $A=JA'$, where $Jf=\E[f(X')\mid X]$ in $Z\to X'\to X$. Thus $G\preceq G'\preceq I$; the reversed operator product would have the wrong domains.

\begin{theorem}[Residual revelation]\label{thm:residual-full}
Suppose a specified pair of old spectral optima $F,F_2$ has $L=0$. After a basis rotation they have a shared world isometry $U:\R^k\to L^2_0(p)$ satisfying
\begin{align}
 A^*F=A_2^*F_2&=U,& AU&=F,\notag\\
 A_2U&=F_2,& GU&=U.
\end{align}
Put $\Lambda=U^*TU=F^*BF$ and $E=TU-U\Lambda$. For a Blackwell refinement $A'$ define
\begin{align}
 B'&=A'TA'^*,& V&=A'U,& Q&=VV^*,\notag\\
 h^2&=\tr[E^*(G'-G)E],&&&\notag\\
 D&=\lambda_{\max}(B')-\lambda_{\min}(B').&&&
\end{align}
The diameter uses the entire centered observation spectrum, including zero and negative modes. If $h>0$, then $D>0$, the refinement is strict, and every refined width-$k$ optimum satisfies
\begin{equation}\label{eq:residual-lower}
 L'\geq h^2/D^2>0=L,\qquad L_*'=L_*=0.
\end{equation}
No refined eigengap is required for this bound, even at a cutoff tie. A strict cutoff is needed only for uniqueness of the selected subspace.

If $h=0$, $\ran V$ is invariant under $B'$. If it fills the observation space, $L'=0$ automatically. Otherwise, under a strict cutoff of $B'$, $L'=0$ precisely when
\begin{equation}\label{eq:zero-residual-order}
 \lambda_{\min}(\Lambda)>\lambda_{\max}(B'|_{\ran(V)^\perp}).
\end{equation}
Failure of this ordering gives positive loss by spectral reordering.
\end{theorem}
\begin{proof}
Zero Procrustes loss permits a rotation with $f(X)=f_2(X_2)$ almost surely. Conditional independence gives, coordinatewise,
\begin{align}
 0&=\Var(f(X)-f_2(X_2)\mid Z)\notag\\
  &=\Var(f(X)\mid Z)+\Var(f_2(X_2)\mid Z).
\end{align}
Both vectors therefore equal a centered world vector $u(Z)$. Whitening makes its synthesis map $U$ an isometry; conditional expectation gives the displayed identities. Old optimality makes the selected space invariant, even for a specified choice at an old tie. Thus $BF=F\Lambda$, $ATU=F\Lambda$, $AE=0$ and $U^*E=0$.

Since $GU=U$ and $G\preceq G'\preceq I$, positivity forces $G'U=U$. Hence $V$ is an isometry and its feature vector equals $u(Z)$ almost surely. Its cross-covariance with the fixed target is identity. Both old and new information floors are zero. Moreover,
\begin{align}
 B'V&=V\Lambda+A'E,& V^*A'E&=U^*G'E=0,\notag\\
 N:=(I-Q)B'V&=A'E,&\norm N_\HS^2&=h^2.
\end{align}
The last equality uses $AE=0$ to subtract $\tr(E^*GE)$. Reverse simulation would imply $G'\preceq G$, contradicting $h>0$.

For any optimum put $P'=F'F'^*$ and $s^2=\norm{(I-Q)F'}_\HS^2$. The projector $P'$ commutes with $B'$, including a subspace chosen inside a tied eigenspace. In a $B'$ eigenbasis every entry of $[B',X]$ is multiplied by an eigenvalue difference of magnitude at most $D$. Equal-rank projector geometry gives
\begin{align}
 \sqrt2h&=\norm{[B',Q]}_\HS=\norm{[B',Q-P']}_\HS\notag\\
 &\leq D\norm{Q-P'}_\HS=\sqrt2Ds.
\end{align}
The cross-covariance with the unchanged target is $F'^*V$. Its singular values are the principal cosines $c_i$ between the two spaces, whence
\begin{equation}
 L'=2\sum_i(1-c_i)\geq\sum_i(1-c_i^2)=s^2\geq h^2/D^2.
\end{equation}
The commutator step is the spectral-spread inequality of Massey, Stojanoff and Z\'arate~\cite[Thm.~3.1]{massey2021spread} (see also~\cite[Cor.~5.2]{habibzadeh2021discrepancy}); it needs no eigengap. If $D=0$, every commutator vanishes, contrary to $h>0$. When $h=0$, the decomposition by $Q$ reduces $B'$ with first block $\Lambda$. The leading space equals $\ran V$ exactly under the strict ordering in Eq.~\eqref{eq:zero-residual-order}; a strict cutoff excludes boundary equality when this space is selected. Equality of these rank-$k$ spaces is equivalent to zero loss. With an empty complement it is automatic.
\end{proof}
Without a strict cutoff, the zero-residual image is a possible optimum precisely under the non-strict version of Eq.~\eqref{eq:zero-residual-order}, and is uniquely leading precisely under its strict version. Also $D\leq2\norm T_\op$, giving the weaker lower bound $h^2/(4\norm T_\op^2)$; if $T\succeq0$, $D\leq\norm T_\op$.

\begin{corollary}[Nested deterministic observations]
If $X=s(Z)$, $X'=s'(Z)$ and $s$ is a function of $s'$, identify observable spaces with $S\subseteq S'\subseteq L^2_0(p)$. Suppose the fixed target selects the same old world frame $U$. Then
\begin{equation}
 h=\norm{(P_{S'}-P_S)TU}_\HS.
\end{equation}
If this is positive, Theorem~\ref{thm:residual-full} applies.
\end{corollary}
\begin{proof}
Here $G=P_S$, $G'=P_{S'}$ and old optimality gives $P_STU=U\Lambda$. Thus the hidden residual lies in $S^\perp$ and its newly observable component is $(P_{S'}-P_S)TU$. Deterministic pullback is isometric.
\end{proof}
For $P_U=UU^*$ the increment annihilates $U$ on both sides, so $[G'-G,P_U]=0$ even in strict reversals. The useful coupling is $(G'-G)TU=[G'-G,T]U$. An observation-space projector cannot be commuted with $G'-G$ without a world-space lift. Noncommutation is not necessary either: an invariant block can be overtaken in a commuting family.

\paragraph{An exact two-bit example.}
On uniform signs $(a,b)$ use $T(z,z')=(1+z^\top Mz')/4$ with
\begin{equation}
 M=\begin{pmatrix}.3&.1\\.1&.1\end{pmatrix}.
\end{equation}
The absolute-entry sum is $.6<1$, so the transition is strictly positive. Its centered action is $M$ on $(a,b)$ and zero on $ab$. Old source and target observe $a$; the refined source observes both bits. The refined leading function is $\cos(\pi/8)a+\sin(\pi/8)b$, unique with eigenvalues $.2+\sqrt{.02}$, $.2-\sqrt{.02}$ and zero. Therefore
\begin{align}
 L&=0,&L'&=2-2\cos(\pi/8),&h&=.1,\notag\\
 L_*&=L_*'=0,&h^2/D^2&=\frac{.01}{(.2+\sqrt{.02})^2}.&&
\end{align}
The loss rounds to $.152240934977$ and the bound to $.085786437627$. The information-increment/old-projector commutator is zero. In the diagonal $(.55,.35)$ world, old source and target observing $b$ instead give $h=0$ but loss $0\to2$ after full observation. If both initially observe $a$, $h=0$ and loss remains zero. These are the two ordering alternatives.

\paragraph{Why the target condition matters.}
Add an independent sign $c$ to the preceding mixing example, with singleton training value $.2$ and all other modes zero. The absolute-entry sum is $.8<1$. Keep source refinement $a\to(a,b)$, but fix the target to observe $c$. All scalar selections are unique and both losses and floors are $2$. The same nonzero revealed source coupling does not worsen alignment against this target.

\paragraph{Asymptotic sharpness, without equality at positive residual.}
When $h>0$, some $c_i<1$ and $2(1-c_i)-(1-c_i^2)=(1-c_i)^2>0$. Thus equality in Eq.~\eqref{eq:residual-lower} is never attained at positive $h$. Its coefficient one is nevertheless best possible uniformly. On two uniform signs let $v_\theta=(\cos\theta,\sin\theta)$, $\mu=1/4$, and
\begin{equation}
 T(z,z')=[1+z^\top(\mu v_\theta v_\theta^\top)z']/4,
 \quad 0<\theta<\pi/4.
\end{equation}
The singleton absolute-entry sum is $\mu(\cos\theta+\sin\theta)^2\leq1/2$, so all transitions are positive; the centered spectrum is $(\mu,0,0)$. Old source and target observe $a$; the new source observes $(a,b)$. Then $E=\mu\sin\theta\cos\theta\,b$, $D=\mu$, and
\begin{align}
 L'&=2(1-\cos\theta),&h^2/D^2&=\sin^2\theta\cos^2\theta,\notag\\
 \frac{L'}{h^2/D^2}&=\frac{2}{(1+\cos\theta)\cos^2\theta}\longrightarrow1.&&
\end{align}
The limit is as $\theta\downarrow0$ and uses realizable finite channels.

\subsection{Independent bit-noise channels: switching conditions}
In the independent-bit theorem above, let source reliabilities change coordinatewise from $\alpha_i$ to $\alpha_i'\geq\alpha_i$, with fixed target reliabilities $\beta_i$. Let $S,S',R$ be the strict old-source, new-source and target singleton selections at width $k\leq d$. The existing Walsh calculation gives exactly
\begin{align}\label{eq:bit-loss-difference}
 L'-L=2\Bigl[&\sum_{i\in S\cap R}\alpha_i\beta_i\notag\\
             &-\sum_{i\in S'\cap R}\alpha_i'\beta_i\Bigr].
\end{align}
A sufficient condition for reversal is that removed shared weight exceeds gained shared weight plus the increase on retained shared coordinates. If $S'=S\setminus\{j\}\cup\{\ell\}$, $j\in R$, $\ell\notin R$ and retained shared reliabilities do not change, then $L'-L=2\alpha_j\beta_j>0$.

For $k=1$, a switch from $j$ to $\ell$ occurs when
\begin{equation}\label{eq:repaired-switch}
 \mu_j\alpha_j^2>\mu_\ell\alpha_\ell^2,
 \qquad \mu_\ell(\alpha_\ell')^2>\mu_j(\alpha_j')^2,
\end{equation}
provided the indicated winner exceeds every other source score at its own endpoint and the target strictly selects $j$. Here $\mu_i$ denotes the world singleton values called $\lambda_i$ above. If $\alpha_j'=\alpha_j$, these conditions reduce to
\begin{equation}
 \mu_\ell\alpha_\ell^2<\mu_j\alpha_j^2<\mu_\ell(\alpha_\ell')^2.
\end{equation}
The unchanged-old-winner hypothesis cannot be dropped. For $\mu=(.55,.35)$, $\alpha=(.2,.1)$, $\alpha'=(.9,.3)$ and $\beta=(.9,.1)$, the latter chain reads $.0035<.022<.0315$, but the refined first score is $.4455$. Both source endpoints and target select the first bit; loss improves $1.64\to.38$. All tables are strictly positive and full rank, with garbling reliabilities $(2/9,1/3)$.

For completeness, noise of reliability $\alpha_i/\alpha_i'$ explicitly recovers the old channel. If any coordinate improves strictly, two world states differing only there have output total variation $\alpha_i$ before and $\alpha_i'$ after. A Markov kernel cannot increase total variation, by summing absolute signed masses and the triangle inequality. Reverse simulation is impossible. Every channel entry is strictly positive and the channel has full rank when all reliabilities lie in $(0,1)$; the admitted endpoint $1$ permits zero entries. For $\mu=(.55,.35)$, $\beta=\alpha=(.1,.9)$, $\alpha'=(.9,.9)$, both floors are $.38$ and loss rises $.38\to2$. All Gram operators commute with $T$.

\subsection{A supplementary robustness certificate}
\begin{corollary}[Reversal under a perturbation margin]\label{cor:reversal-margin}
Specify a reference finite-channel model with self-adjoint training operators $B_0,B_1,B_2$, width-$k$ leading frames $U_0,U_1,U_2$, gaps $g_j>0$, and cross contractions $K_0,K_1$. Indices $0,1$ are source endpoints and $2$ is the fixed target. Suppose
\begin{equation}
 m=\norm{U_0^*K_0U_2}_*-\norm{U_1^*K_1U_2}_*>0.
\end{equation}
In common isometric Euclidean realizations of the centered probability spaces, let a second model satisfy
\begin{align}
 \norm{\widetilde B_j-B_j}_\op&\leq\eta_j\quad(j=0,1,2),\notag\\
 \norm{\widetilde K_j-K_j}_\op&\leq\zeta_j\quad(j=0,1).
\end{align}
Set
\begin{align}
 \tau_j&=\min(\sqrt{2k},2\sqrt{2k}\eta_j/g_j),\notag\\
 E_{\rm margin}&=k(\zeta_0+\zeta_1)+\sqrt{k}(\tau_0+\tau_1+2\tau_2).
\end{align}
Then $\widetilde L_1-\widetilde L_0\geq2(m-E_{\rm margin})$. Thus $m>E_{\rm margin}$ certifies reversal. If $2\eta_j<g_j$, the corresponding new cutoff is strict. If the new endpoints also obey Blackwell refinement, their floor cannot increase. This order is a separate requirement, not a consequence of operator proximity.
\end{corollary}
\begin{proof}
For a reference top projector $P$ of $B$, gap $g$, and a perturbed top frame $\widetilde F$, put $\widetilde P=\widetilde F\widetilde F^*$ and $s=\norm{(I-P)\widetilde F}_\HS$. Eigenbasis expansion gives $\tr B(P-\widetilde P)\geq gs^2$. Trace optimality of $B+\Delta$, $\norm{P-\widetilde P}_\HS=\sqrt2s$ and rank at most $2k$ give
\begin{equation}
 gs^2\leq\tr\Delta(\widetilde P-P)\leq2\sqrt{k}\norm\Delta_\op s.
\end{equation}
Principal cosines bound the optimally rotated frame distance by $\sqrt2s$ and by $\sqrt{2k}$, proving $\tau_j$. The variational eigenvalue inequality gives cutoff at least $g_j-2\eta_j$.

Rotate perturbed frames toward their reference frames. Replacing either frame in the cross matrix costs at most its frame distance in Hilbert--Schmidt norm, since all other operators are contractions. Conversion to nuclear norm costs at most $\sqrt{k}$. Replacing the cross operator costs at most $k\zeta_j$. Consequently the cross nuclear norm changes by at most $\sqrt{k}(\tau_j+\tau_2)+k\zeta_j$. The reverse triangle inequality and subtraction between endpoints prove the claim.
\end{proof}
This uses standard aligned-frame perturbation~\cite[Thm.~2]{yu2015}; it is a conservative sufficient certificate, not a new perturbation principle. The reference model and coordinate identifications are additional inputs. Probability changes must be included in the weighted realizations before taking norms. Using the candidate as its own reference merely computes its loss difference. Neither a source commutator nor a source gap alone determines the sign of paired loss.

\paragraph{Attained stochastic floor.}
For a single bit with world eigenvalue $.6$ and reliabilities $.8,.8$, the only centered whitened features are the observed bits up to sign. Loss is $2-2(.64)=.72$, attaining the floor while excluding perfect agreement. Full centered channel range does not imply observability. These are counterexamples to dropping the assumptions of v1, not counterexamples to its stated theorems. Walsh noise diagonalization is established~\cite{calmon2017}; the computations above are finite-sum proofs.

\section{Quantitative selection through a channel}\label{app:selection}
\begin{proposition}[Non-observability and conditional variance]
For a world-block isometry $\Phi:\R^k\to H$, set $D=I-G$ and
\begin{align}
 M&=\Phi^*G\Phi,& a&=\norm{I-M}_\op,&v&=\tr(I-M),\notag\\
 \epsilon&=\norm{D\Phi}_\op,& h&=\norm{D\Phi}_\HS.
\end{align}
Then $I-M=\E\Cov(\Phi(Z)\mid X)$ in coordinate-vector notation, and
\begin{equation}
 \epsilon^2\leq a\leq\epsilon,\qquad
 h^2\leq v\leq\sqrt{k}h,\qquad a\leq v.
\end{equation}
\end{proposition}
\begin{proof}
Total covariance gives the matrix identity. Since $0\preceq D^2\preceq D$, compression proves $\epsilon^2\leq a$ and $h^2\leq v$. Compression cannot increase operator norm, proving $a\leq\epsilon$. Cauchy--Schwarz gives $v\leq\sqrt{k}\norm{\Phi^*D\Phi}_\HS\leq\sqrt{k}h$. Positivity gives $a\leq v$.
\end{proof}
Thus small $v$ implies $\epsilon\leq\sqrt v$, not $\epsilon=v$. For deterministic coarse-graining, $D$ is a projection and $\epsilon^2=a$, $h^2=v$. In a common eigenbasis, instead $\epsilon=a$ on the block. These are conditional-expectation facts~\cite{calmon2017}.

Write the centered world spectrum as $\mu_1\geq\cdots\geq\mu_N$. Assume $1\leq k<N$, $\mu_k>0$, and $\delta=\mu_k-\mu_{k+1}>0$. Let $\Phi$ be a top-$k$ eigenframe, $P=\Phi\Phi^*$, and $\Lambda=\Phi^*T\Phi$. All results concern population global optima with exact whitening in Section~\ref{app:channel}'s channel model.
\begin{theorem}[Block form of the selection bound]\label{thm:supp-selection}
For one channel define
\begin{align}
 M&=\Phi^*G\Phi,& a&=\norm{I-M}_\op<1,\notag\\
 J&=(I-P)G\Phi,& b&=\norm J_\op,\quad b_H=\norm J_\HS,\notag\\
 t_\perp&=\norm{T|_{P^\perp}}_\op,&
 t_-&=\max(0,-\mu_N),\notag\\
 \beta&=\max(\mu_{k+1},0).&&
\end{align}
Let $R=A\Phi M^{-1/2}$, $Q=RR^*$, and
\begin{align}
 C&=R^*BR,\qquad D_B=(I-Q)B(I-Q)|_{\ran(I-Q)},\notag\\
 N_B&=(I-Q)BR,\qquad \nu_o=\norm{N_B}_\op,\quad\nu_H=\norm{N_B}_\HS.
\end{align}
If the complement is nonempty, its reference gap satisfies
\begin{align}
 \gamma_{\rm exact}&:=\lambda_{\min}(C)-\lambda_{\max}(D_B)\notag\\
 &\geq\gamma_0:=\mu_k(1-a)-\frac{t_-b^2}{1-a}-\beta,\label{eq:gamma0}\\
 \nu_o&\leq\frac{t_\perp b}{\sqrt{1-a}},\qquad
 \nu_H\leq\frac{t_\perp b_H}{\sqrt{1-a}}.\label{eq:residual}
\end{align}
Take $\gamma=\gamma_0>0$, or any directly established positive lower bound $\gamma$ for $\gamma_{\rm exact}$. Then every top-$k$ orthonormal eigenframe $F$ of $B$ satisfies $d(F,R):=\min_O\norm{F-RO}_\HS\leq\tau$, with
\begin{equation}\label{eq:tau}
 \tau=\min\left\{\sqrt{2k},\frac{2\sqrt2}{\gamma}
 \min(\sqrt{k}\nu_o,\sqrt2\nu_H)\right\}.
\end{equation}
Actual residuals or the upper bounds in Eq.~\eqref{eq:residual} may be used. If $\dim K=k$, then $d=0$ directly without any complementary gap.
\end{theorem}
\begin{proof}
$M$ is positive definite because its eigenvalues are at least $1-a$. Therefore $R^*R=I$ and $\ran R=A\ran P$. Decompose $G\Phi=\Phi M+J$, where $\Phi^*J=0$. Since $T$ reduces $P$,
\begin{align}\label{eq:reference-compression}
 C={}&M^{1/2}\Lambda M^{1/2}\notag\\
 &+M^{-1/2}J^*T|_{P^\perp}JM^{-1/2}.
\end{align}
For unit coordinates, the first term is at least $\mu_k(1-a)$ and the second at least $-t_-b^2/(1-a)$. If $y\perp\ran R$, then $\Phi^*A^*y=0$, so $\ip y{By}\leq\beta\norm y^2$. For $\mu_{k+1}\geq0$ this uses contraction; otherwise the quadratic form is nonpositive. These bounds prove Eq.~\eqref{eq:gamma0} without assuming commutation.

Also
\begin{align}
 BR&=AT(\Phi M+J)M^{-1/2}\notag\\
 &=A\Phi\Lambda M^{1/2}+AT|_{P^\perp}JM^{-1/2}.
\end{align}
The first term lies in $\ran Q$, giving
\begin{equation}
 N_B=(I-Q)AT|_{P^\perp}JM^{-1/2}.
\end{equation}
Contraction and the minimum eigenvalue of $M$ prove Eq.~\eqref{eq:residual}.

For completeness, set $B_0=QBQ+(I-Q)B(I-Q)$ and $E=B-B_0$. The leading space of $B_0$ is $\ran R$ with gap at least $\gamma$. The perturbation has off-diagonal blocks $N_B,N_B^*$, so $\norm E_\op=\nu_o$ and $\norm E_\HS=\sqrt2\nu_H$. For $P_F=FF^*$ let $s=\norm{(I-Q)F}_\HS$. Expanding in an eigenbasis of $B_0$ gives $\tr[B_0(Q-P_F)]\geq\gamma s^2$: the total weight moved across the boundary is $s^2$. Top-$k$ trace optimality for $B$ then implies $\gamma s^2\leq\tr[E(P_F-Q)]$.

Using $\norm{P_F-Q}_\HS=\sqrt2s$ and $\rank(P_F-Q)\leq2k$ gives
\begin{equation}
 s\leq\frac{\min(\sqrt2\norm E_\HS,2\sqrt{k}\norm E_\op)}{\gamma}
\end{equation}
when $s>0$; $s=0$ is immediate. If $c_i$ are the singular values of $R^*F$, Procrustes gives
\begin{equation}
 d^2=2\sum_i(1-c_i)\leq2\sum_i(1-c_i^2)=2s^2,
\end{equation}
and also $d\leq\sqrt{2k}$. Combining these proves Eq.~\eqref{eq:tau}, with a slightly stronger available Hilbert--Schmidt constant. This is the same form as the Yu--Wang--Samworth bound~\cite[Thm.~2]{yu2015}, now established directly. If the complement is empty, both frames span all of $K$ and differ by a rotation.
\end{proof}
\subsection{Exact selection, cutoffs and scalar screens}
\begin{proposition}[Invariance and spectral location]\label{prop:exact-image}
With $M>0$ and a nonempty complement, $\ran R$ is a leading width-$k$ space of $B$ precisely when
\begin{equation}
 N_B=0,\qquad \lambda_{\min}(C)\geq\lambda_{\max}(D_B).
\end{equation}
It is uniquely leading precisely when the inequality is strict. If $\dim K=k$, selection of the reference image is automatic.
\end{proposition}
\begin{proof}
Every spectral trace-maximizing space is invariant: in an eigenbasis, trace maximization assigns weight one above the cutoff, zero below it, and permits a subspace within a tied cutoff eigenspace. Therefore selection implies $N_B=0$. Conversely, $N_B=0$ makes $B$ the orthogonal direct sum of $C$ and $D_B$. Its leading $k$ eigenvalues come from the first block precisely under the non-strict ordering. Strict ordering gives uniqueness; boundary equality allows distinct leading spaces. The empty-complement case is immediate.
\end{proof}

\begin{proposition}[The PSD cutoff screen]\label{prop:psd-cutoff}
If $T\succeq0$, put $u=\mu_k$, $v=\mu_{k+1}$ and $\delta=u-v>0$. Then
\begin{align}
 \lambda_k(B)&\geq u(1-a),&\lambda_{k+1}(B)&\leq v,\notag\\
 \lambda_k(B)-\lambda_{k+1}(B)&\geq\delta-ua\geq\delta-u\epsilon.&&
\end{align}
For observation dimension $k$, only the first inequality is needed. With a nonempty complement, $a<\delta/u$ ensures a strict cutoff and positive reference gap. It guarantees exact image selection if additionally $N_B=0$; a nonzero residual permits displacement.
\end{proposition}
\begin{proof}
In Eq.~\eqref{eq:reference-compression} the second term is positive semidefinite and the first is at least $u(1-a)I$. For $y\perp A\ran P$, $A^*y\perp\ran P$ and
\begin{equation}
 \ip y{By}\leq v\norm{A^*y}^2\leq v\norm y^2.
\end{equation}
Max--min evaluated on $\ran R$ gives the first eigenvalue bound, and min--max on its complement gives the second. Compression gives $a\leq\epsilon$. Proposition~\ref{prop:exact-image} proves the exact-selection qualification.
\end{proof}
The general positive reference gap already implies a strict observed cutoff by the same min--max argument. The alternative perturbative sufficient condition $2\nu_o<\gamma$ would give only $\gamma-2\nu_o$ from the block-diagonal comparison. That valid condition is unnecessary for uniqueness here; a small residual-to-gap ratio is still needed to bound displacement tightly.

\begin{proposition}[No positive threshold for exact image selection]\label{prop:tagged-channel}
A fixed strictly positive PSD four-state world with fixed $\delta/u>0$ admits channels with arbitrarily small positive $\epsilon$ whose normalized leading world image is not selected, despite a unique optimum.
\end{proposition}
\begin{proof}
Let $(a,b)$ be uniform signs, with centered spectrum $(u,v,0)$ on $(a,b,ab)$, where $0<v<u$ and $u+v<1$. The normalized centered indicator of $(a,b)=(1,1)$ is $w=(a+b+ab)/\sqrt3$. For $0<r<1$, a channel reveals the branch tag and then the full state with probability $1-r$, or only that indicator with probability $r$. Conditional expectation on tagged branches gives
\begin{align}
 G&=(1-r)I+rP_w,&\epsilon&=r\sqrt{2/3},\notag\\
 M&=1-2r/3,&J&=(r/3)(b+ab)
\end{align}
for the top vector $\Phi=a$. The full-state branch makes $A$ injective. Since $T|_{P^\perp}J=(rv/3)b$,
\begin{equation}
 N_B=\frac{rv}{3\sqrt M}(I-Q)Ab\ne0.
\end{equation}
Otherwise injectivity would force $b$ to be a multiple of $a$. Proposition~\ref{prop:exact-image} excludes exact selection. For $r<\delta/(2u)$, $a_{\rm block}=2r/3<\delta/u$, so Proposition~\ref{prop:psd-cutoff} gives a strict cutoff. Taking $r\downarrow0$ proves the claim at fixed world gap.
\end{proof}
At the same sufficiently small $e=r\sqrt{2/3}$, squared bit reliabilities $(1-e,1-e)$ have $\epsilon=e$ and select the first-bit reference exactly, since $u(1-e)>v(1-e)$. Thus even for one fixed $T$, $\epsilon$ and the gap do not determine exact selection. The tagged channel has zero table entries; only retained marginal positivity is asserted.

\begin{theorem}[Worst-case invariant-family boundary]\label{thm:invariant-boundary}
For every relative gap $q\in(0,1)$ choose $0<u<1/(2-q)$ and $v=u(1-q)$. In the positive two-bit world with singleton values $(u,v)$, squared source reliabilities $(1-e,1)$, $0<e<1$, give $\epsilon=e$ and $N_B=0$. The normalized top-world image is uniquely selected for $e<q$, a possible optimum for $e=q$, and orthogonal to the unique selected scalar space for $e>q$.

For each $q<e<1$ this realizes complete displacement at exactly $\epsilon=e$. Against a fixed identity target, post-switch loss is $2$ and floor is zero. In the class of PSD channels with $N_B=0$, the universal strict interval $\epsilon<\delta/u$ for exact image selection cannot be enlarged. Above-threshold failure is not necessary for any individual channel: equal squared attenuation $(1-e,1-e)$ preserves the image for every $e<1$.
\end{theorem}
\begin{proof}
World positivity follows from $u+v=u(2-q)<1$. Source singleton values are $u(1-e)$ and $v$, with product value zero, proving the three cases. Attenuation of the top world mode gives $\epsilon=e$, and diagonalization gives $N_B=0$. After the switch, source $b$ and target $a$ are uncorrelated, while perfectly shared $b$ makes the unrestricted floor zero. Propositions~\ref{prop:exact-image}--\ref{prop:psd-cutoff} give the universal sufficient interval; this family rules out a larger one. Equal attenuation preserves ordering.
\end{proof}
At equality, source frame $\cos\theta\,a+\sin\theta\,b$ gives $L=2-2\sqrt{1-q}|\cos\theta|$ against the identity target. There is no uniquely determined tied loss. For strictly positive full-rank channels choose $0<\zeta<(e-q)/(1-q)$, source squared reliabilities $(1-e,1-\zeta)$ and target $(1-\zeta,1-\zeta)$. The switch holds because $e>q+\zeta(1-q)$. Since $\zeta<e$, $\epsilon=e$; the largest cross singular value is $1-\zeta$, giving $L=2$, $L_*=2\zeta$ and excess $2(1-\zeta)$. This is existence for each $(q,e)$, not for every prescribed $T$. If $v=0$, the relative gap is one and, for $M>0$, $B=A\Phi\Lambda\Phi^*A^*$ has rank $k$ and range $A\ran P$. Exact image selection then holds for every such channel; no above-threshold $e<1$ exists.

\begin{corollary}[Non-observability screen]
Let $\epsilon=\norm{(I-G)\Phi}_\op<1$, $h=\norm{(I-G)\Phi}_\HS$, and $t=\norm T_\op\leq1$. If
\begin{equation}
 \gamma_\epsilon=\mu_k(1-\epsilon)
 -\frac{t_-\epsilon^2}{1-\epsilon}-\beta>0,
\end{equation}
then
\begin{align}\label{eq:epsilon-bound}
 d(F,R)\leq\min\Bigl\{\sqrt{2k},
 \frac{2\sqrt2t\min(\sqrt{k}\epsilon,\sqrt2h)}
 {\gamma_\epsilon\sqrt{1-\epsilon}}\Bigr\}.
\end{align}
For positive semidefinite $T$, this screen is $\epsilon<\delta/\mu_k$.
\end{corollary}
\begin{proof}
The preceding conditional-variance proposition gives $a\leq\epsilon$. Projection gives $b\leq\epsilon$, $b_H\leq h$, and $t_\perp\leq t$. Substitution in Eqs.~\eqref{eq:gamma0}--\eqref{eq:tau} proves the bounds. If $T\succeq0$, $t_-=0$ and $\beta=\mu_{k+1}$, giving the stated screen.
\end{proof}
If $\mu_{k+1}<0$, the relevant uniform separation is from zero, since observation-only zero modes can compete. Positive denominator alone does not make the error small; the residual-to-gap ratio must also be small. Min--max gives $\lambda_k(B)\geq\lambda_{\min}(C)$ and $\lambda_{k+1}(B)\leq\lambda_{\max}(D_B)$. Thus the positive reference gap already implies a strict observed cutoff of at least $\gamma_{\rm exact}\geq\gamma$; no small-residual condition is needed for uniqueness. A small residual-to-gap ratio is still needed for a small displacement bound.

The reference is only the normalized image of the chosen world block; arbitrary bad-view laws need an additional modeling-error term. Exact observability gives pass-through even if information outside the block is destroyed. Zero channel leakage $J=0$ implies $N_B=0$, but an attenuated image can still be overtaken. Exact image selection is determined by $N_B$ and block ordering; neither $\epsilon$ alone nor information-floor attainment is equivalent to it. This scope differs from v1's state-revealing inclusion~\cite[App.~A.4]{v1}, and from projected-generator theory~\cite{nueske2021}; no new perturbation principle is claimed.

\section{Alignment bounds and the reference loss}\label{app:floor-bounds}
Use two channels of the same world operator under Sections~\ref{app:channel} and~\ref{app:selection}. Initially both widths are $k$. Evaluation observations are independent given $Z\sim p$, separately from training-endpoint independence. Write $K=A_1A_2^*$ and suppose $d(F_m,R_m)\leq\tau_m$. Let $M_m=\Phi^*G_m\Phi$, $a_m=\norm{I-M_m}_\op$, and $v_m=\tr(I-M_m)$.
\begin{theorem}[Selected, reference, and floor losses]
Define
\begin{align}
 L&=2k-2\norm{F_1^*KF_2}_*,\notag\\
 L_{\rm ref}&=2k-2\norm{M_1^{-1/2}\Phi^*G_1G_2\Phi M_2^{-1/2}}_*,\notag\\
 L_*&=2k-2\sum_{j\leq k}\sigma_j(K).
\end{align}
Then
\begin{align}
 |\sqrt L-\sqrt{L_{\rm ref}}|&\leq\tau_1+\tau_2,\label{eq:rms-bound}\\
 |L-L_{\rm ref}|&\leq2\sqrt{k}(\tau_1+\tau_2),\label{eq:linear-bound}\\
 L_*\leq L\leq\min\{2k,&\ L_{\rm ref}+2\sqrt{k}(\tau_1+\tau_2),\notag\\
 &\ (\sqrt{L_{\rm ref}}+\tau_1+\tau_2)^2\}.
\end{align}
Put $c_m^2=2\tr(I-M_m^{1/2})$. Then
\begin{align}
 c_m^2&\leq\frac{2v_m}{1+\sqrt{1-a_m}}\leq2k\epsilon_m,\notag\\
 L_{\rm ref}&\leq(c_1+c_2)^2\leq4k(\epsilon_1+\epsilon_2),\notag\\
 0\leq L-L_*&\leq4k(\epsilon_1+\epsilon_2)+2\sqrt{k}(\tau_1+\tau_2).
\end{align}
\end{theorem}
\begin{proof}
Sec.~B gives the selected and reference losses; multiplying the definitions of $R_m$ gives the reference cross-covariance. The rank-approximation argument in Sec.~B proves the floor and its attainability by unrestricted singular-function encoders.

Rotate bases so that $\norm{F_m-R_m}_\HS\leq\tau_m$. Each is a feature-vector root-mean-square difference. Minkowski and reverse Minkowski on the evaluation space, for every cross-modal rotation and then minimized, prove Eq.~\eqref{eq:rms-bound}. For Eq.~\eqref{eq:linear-bound}, expand
\begin{align}
 F_1^*KF_2-R_1^*KR_2
 ={}&(F_1-R_1)^*KF_2\notag\\
 &+R_1^*K(F_2-R_2).
\end{align}
Contraction bounds their Hilbert--Schmidt norms by $\tau_1,\tau_2$. For a $k\times k$ matrix the nuclear norm is at most $\sqrt{k}$ times that norm, so the nuclear-norm reverse triangle inequality proves the result. Nonnegative singular values give the cap $2k$.

On the joint space $(Z,X_m)$, both the reference and the world vector have expected squared norm $k$, and their cross trace is $\tr M_m^{1/2}$. Their squared distance is $c_m^2$. Triangle inequality through the common world vector gives $\sqrt{L_{\rm ref}}\leq c_1+c_2$. For every eigenvalue $\lambda$ of $M_m$,
\begin{equation}
 2(1-\sqrt\lambda)=\frac{2(1-\lambda)}{1+\sqrt\lambda}.
\end{equation}
Summation and $\lambda\geq1-a_m$ give the bounds on $c_m$. Then $(c_1+c_2)^2\leq2(c_1^2+c_2^2)\leq4k\sum_m\epsilon_m$. Subtract the nonnegative floor from Eq.~\eqref{eq:linear-bound}'s upper bound.
\end{proof}
Inserting the operator version of Eq.~\eqref{eq:epsilon-bound} yields
\begin{align}
 L-L_*\leq4k\sum_m\epsilon_m
 +4\sqrt2kt\sum_m\frac{\epsilon_m}{\gamma_{\epsilon,m}\sqrt{1-\epsilon_m}}.
\end{align}
If $\epsilon_m\leq\bar\epsilon<1$ and $\gamma_{\epsilon,m}\geq\gamma_{\min}>0$, then $\gamma_{\min}\leq t$ and
\begin{equation}
 L-L_*\leq\frac{4(1+\sqrt2)kt(\epsilon_1+\epsilon_2)}
 {\gamma_{\min}\sqrt{1-\bar\epsilon}}.
\end{equation}
The reference term is necessary. In Sec.~E's two-bit world with eigenvalues $(.55,.35)$, let both reliabilities be $(\sqrt{1-e},1)$, $0<e<.2/.55$. Both optima equal the first-bit reference frames and have zero residual with positive reference gap. Their paired loss is $2e$, but the second bit is perfectly shared, so $L_*=0$. A bound $L\leq L_*+C(\tau_1+\tau_2)$ is therefore false. The linear non-observability order cannot generally be removed.

\begin{corollary}[Unequal widths]
Let $r\leq s$ have unique nested world spaces $P_r\subseteq P_s$. Assume the positive cutoffs and reference gaps of Section~\ref{app:selection} at the respective widths, controlling target $F_1$ against $R_{1,r}$ by $\tau_{1,r}$ and source $F_2$ against $R_{2,s}$ by $\tau_{2,s}$. Then
\begin{align}
 \sqrt{L_{r,s}}&\leq\sqrt{L_{{\rm ref},r}}+\tau_{1,r}+\tau_{2,s},\notag\\
 L_{r,s}&\leq L_{{\rm ref},r}+2\sqrt r(\tau_{1,r}+\tau_{2,s}).
\end{align}
The width-$r$ information floor still applies, with the corresponding attenuation terms in the floor-relative bound.
\end{corollary}
\begin{proof}
Since $A_2\ran P_r\subseteq A_2\ran P_s$, there is an isometry $W:\R^r\to\R^s$ with $R_{2,r}=R_{2,s}W$. After rotating the source basis, $\norm{F_2W-R_{2,r}}_\HS\leq\tau_{2,s}$. Selecting these coordinates is feasible, so the equal-width triangle and nuclear-norm arguments give the upper bounds. Minimizing over all rectangular maps can only improve them. The floor's singular-value proof is unchanged, with orthonormal completion of extra source coordinates.
\end{proof}
This is sufficient, not a necessity claim about the smaller-cutoff gap. The floor itself is the known dependence optimum~\cite[Prop.~5]{huang2019}.

\subsection{Image selection and floor attainment are different events}
\begin{proposition}[Fixed world, fixed target, same error, different excess]\label{prop:same-e-floor}
Fix the two-bit world $(u,v,0)$ of Theorem~\ref{thm:invariant-boundary} and a width-one identity target. For every $e\in(0,1)$ there are two strictly positive full-rank source channels with $\epsilon=e$, both selecting their normalized top-world image exactly, such that one attains its floor and the other has positive excess.
\end{proposition}
\begin{proof}
Set $r=1-e$. Squared reliabilities $(r,r)$ select $a$; the largest cross singular value against the identity target is $\sqrt r$ (the product mode has value $r$). Hence $L=L_*=2-2\sqrt r$.

For the second channel put $s=(r+\min(1,ur/v))/2$. Then $r<s<1$ and $vs<ur$, so squared reliabilities $(r,s)$ also select $a$ uniquely and give $\epsilon=e$. Their largest cross singular value is $\sqrt s$, while selected correlation is $\sqrt r$. Consequently
\begin{align}
 L&=2-2\sqrt r,& L_*&=2-2\sqrt s,\notag\\
 L-L_*&=2(\sqrt s-\sqrt r)>0.&&
\end{align}
Both reliabilities lie strictly between zero and one, so both channels are strictly positive and full rank. Both selected frames equal the first-bit reference.
\end{proof}
The converse implication fails too. In the $(.55,.35)$ world, give both modalities reliabilities $(.5,.9)$. Both select $b$ rather than the normalized first-bit image since $.35(.9)^2>.55(.5)^2$. Nevertheless $L=L_*=.38$, because $.81$ is the leading cross singular value. Thus displacement can have zero floor excess, while the preceding proposition has positive excess without displacement for every positive $e$ at one fixed world and target. These events cannot be classified by $\epsilon$ and the gap alone. At the universal endpoint $\epsilon_1=\epsilon_2=0$, both modalities do recover and select the same isolated positive block, giving $L=L_*=0$. Exact image selection, exact preservation of world eigenvalue sums, and floor attainment are three distinct statements.

\section{Threshold monotonicity and sharpness}
\begin{theorem}[Coordinatewise refinement in a Walsh basis]
Let the world be $d$ independent uniform signs, and let its self-adjoint Markov operator be diagonal in Walsh functions $w_I$, with centered eigenvalues $\mu_I$. The source has independent bit-flip reliabilities $\alpha_i>0$, so $Aw_I=\alpha_Iw_I$, $\alpha_I=\prod_{i\in I}\alpha_i$, and training values $\mu_I\alpha_I^2$. Retain \emph{every} eigenvalue strictly above $\theta\geq0$. Compare $0<\alpha_i\leq\alpha_i'\leq1$, holding the target feature map, law, and whitened width $r$ fixed. Both source widths must be at least $r$, and evaluation observations must be conditionally independent given $Z$. Then optimum row-orthonormal compression loss is nonincreasing under refinement. The target need not be a Walsh coordinate frame. No upper-width cap or fixed-width reranking is allowed.
\end{theorem}
\begin{proof}
Only positive $\mu_I$ exceed the threshold, and their products cannot decrease, so the old selected set $S$ lies in $S'$. Put $v_I=\E[f_{\rm target}(X)w_I(Z)]\in\R^r$. A source cross-covariance column is $\alpha_Iv_I$. Hence
\begin{align}
 C_{\rm new}C_{\rm new}^*-C_{\rm old}C_{\rm old}^*
 ={}&\sum_{I\in S}((\alpha_I')^2-\alpha_I^2)v_Iv_I^*\notag\\
 &+\sum_{I\in S'\setminus S}(\alpha_I')^2v_Iv_I^*\succeq0.
\end{align}
The max--min principle makes every Gram eigenvalue and its square root nondecreasing. Their sum is the nuclear norm used in Sec.~B, so loss cannot increase. Rotations within complete retained eigenspaces do not change it.
\end{proof}
For arbitrary degradation $Z\to X_{\rm new}\to X_{\rm old}$, conditional expectation $J$ gives $A_{\rm old}=JA_{\rm new}$ and $B_{\rm old}=JB_{\rm new}J^*$. Lifted old features can have components in discarded new eigenspaces. This destroys the positive-semidefinite increment argument even if width grows. A world nullspace can carry discarded evaluation-relevant components at threshold zero. Individual commutation claims do not replace common diagonalization and coordinatewise attenuation order.

\subsection{Refinement paths, cutoff switches and rotating eigenspaces}
Fix $T$, the target channel $A_2$, its selected frame $F_2$, and width $k$. A refinement path is ordered as statistical experiments: for every $s<t$, the observation at $s$ is a Markov garbling of the one at $t$. An increase of a scalar information measure alone is insufficient.

\begin{lemma}[Classical singular-value data processing]\label{lem:floor-path}
For every $s<t$ and centered singular-value index $j$, appending zeros if necessary,
\begin{equation}
 \sigma_j(A_1(s)A_2^*)\leq\sigma_j(A_1(t)A_2^*).
\end{equation}
Consequently $L_*(t)\leq L_*(s)$ at every fixed feasible width.
\end{lemma}
\begin{proof}
The garbling gives a conditional-expectation contraction $J_{s,t}$ with $A_1(s)=J_{s,t}A_1(t)$ and $K(s)=J_{s,t}K(t)$. For any rank-at-most-$j-1$ approximation $R$ of $K(t)$, $J_{s,t}R$ has no larger rank and
\begin{equation}
 \norm{K(s)-J_{s,t}R}_\op\leq\norm{K(t)-R}_\op.
\end{equation}
The least such approximation error is $\sigma_j$. SVD truncation attains it; conversely any rank-$j-1$ approximation has a kernel vector in the first $j$ right singular directions, giving the lower bound. Taking infima proves the claim; summing the first $k$ values proves floor monotonicity.
\end{proof}
This is classical principal-inertia data processing~\cite[Thm.~3]{calmon2017}; principal inertia components are squared nonconstant singular values. It needs neither differentiability, common channel alphabets, PSD $T$, nor spectral gaps. Strict refinement need not strictly lower the floor. The unrestricted optimum retains its maximal-correlation attribution~\cite[Prop.~5]{huang2019}.

\begin{proposition}[Fixed-Walsh intervals and one-sided jumps]\label{prop:walsh-jumps}
Let $T$ be diagonal in the Walsh basis of $d$ uniform signs. Let $A_1(t)$ be independent bit noise with continuous nondecreasing positive coordinate reliabilities, and put $\alpha_I(t)=\prod_{i\in I}\alpha_i(t)$. Select $k$ modes by scores $\mu_I\alpha_I(t)^2$, with strict cutoffs except at finitely many isolated times $t_1,\ldots,t_J$ and constant selected index sets immediately to each side of a crossing. Keep any fixed target frame $F_2$ of width $k$; it need not be a Walsh frame.

Selected loss is nonincreasing on each open interval between crossings. If $r_j$ modes are removed at crossing $t_j$, then
\begin{equation}
 \max(0,L(t_j+)-L(t_j-))\leq2r_j\leq2k.
\end{equation}
There are at most $J$ upward jumps, with total upward size at most $2\sum_jr_j\leq2kJ$. This concerns one-sided total-loss jumps, not arbitrary frame choices at the tied instant or monotonicity of floor excess.
\end{proposition}
\begin{proof}
Set $v_I=F_2^*A_2w_I$, so $\norm{v_I}\leq1$. Up to transpose, the cross matrix has column $\alpha_I(t)v_I$ for each selected mode. For a fixed selected set $S$,
\begin{equation}
 C(t)C(t)^*=\sum_{I\in S}\alpha_I(t)^2v_Iv_I^*.
\end{equation}
This increases in PSD order, so each ordered eigenvalue, its square root and their sum are nondecreasing. Thus the cross nuclear norm increases and loss cannot rise between crossings.

At a crossing the reliability limits agree. Pad both cross matrices with zero columns indexed by the union of their selected sets. Common columns are unchanged. Adding incoming columns increases $CC^*$ and cannot reduce its nuclear-norm square-root sum. Removing one old column changes nuclear norm by at most its Euclidean norm $\alpha_I\norm{v_I}\leq1$, by the triangle inequality for the rank-one column matrix. Removing $r_j$ columns therefore lowers correlation by at most $r_j$, proving the jump bound.
\end{proof}
The existing two-bit path $\alpha(t)=(t,.9)$, $\beta=(.1,.9)$ and $\mu=(.55,.35)$, for $t\in[.1,.9]$, crosses once at $t_c=.9\sqrt{.35/.55}$. Loss is $.38$ below and $2$ above this time, with upward jump $1.62\leq2$. The floor remains $.38$: the second-bit singular value is $.81$, the first is $.1t\leq.09$, and the product is $.081t\leq.0729$. No unique selected loss exists at the tie. Threshold retention above a nonnegative level makes selected sets nested, so no columns are removed and no upward jump occurs, subject to the fixed-target and feasible-source-width hypotheses above.

\begin{theorem}[Arbitrary extrema without eigenvalue crossings]\label{thm:no-crossings}
For every integer $n\geq1$, a fixed PSD four-state world, fixed target and width $k=1$ admit a smooth strictly Blackwell-refining path such that all three centered source eigenvalues stay distinct, the cutoff gap is at least $.009$, the information floor is nonincreasing, and both selected loss $L$ and excess $L-L_*$ have exactly $2n-1$ strict interior local extrema. Minima and maxima alternate. Thus eigenvalue crossings do not bound the number of loss-direction changes for general channels.
\end{theorem}
\begin{proof}
Take uniform signs $z=(a,b)$ and
\begin{equation}
 T(z,z')=(1+z^\top Mz')/4,\qquad
 M=\begin{pmatrix}a_0&c_0\\c_0&a_0\end{pmatrix},
\end{equation}
where $a_0=1/5$ and $c_0=1/20$. The absolute-entry sum is $2a_0+2c_0=1/2<1$, proving strict positivity. The centered spectrum is $(1/4,3/20,0)$, so $T\succeq0$. The target observes the first bit and an independent fair noise bit, with reliability vector $(1,0)$. Its unique scalar feature is $a$, with spectrum $(a_0,0,0)$ and cutoff gap $a_0$.

The source uses independent bit noise with $\alpha,\beta\in[.3,.6]$. Its singleton block and remaining eigenvalue are
\begin{equation}
 B_{\rm single}=\begin{pmatrix}a_0\alpha^2&c_0\alpha\beta\\c_0\alpha\beta&a_0\beta^2\end{pmatrix},
 \qquad\lambda_{ab}=0.
\end{equation}
The determinant $(a_0^2-c_0^2)\alpha^2\beta^2$ is positive, so both singleton eigenvalues are positive. Their gap is
\begin{align}\label{eq:path-gap}
 g(\alpha,\beta)&=\sqrt{a_0^2(\alpha^2-\beta^2)^2+4c_0^2\alpha^2\beta^2}\notag\\
 &\geq2c_0\alpha\beta\geq2c_0(.3)^2=.009.
\end{align}
All three centered eigenvalues remain distinct.

The positive leading eigenvector has coordinates $(\cos\theta,\sin\theta)$ with $0<\theta<\pi/2$. Put $r=\beta/\alpha$. Choose the continuous angle
\begin{align}
 2\theta&=\operatorname{atan2}(2c_0r,a_0(1-r^2)),\notag\\
 \theta'(r)&=\frac{a_0c_0(1+r^2)}{a_0^2(1-r^2)^2+4c_0^2r^2}>0.
\end{align}
The cross operator against the target has just one nonzero singular value, $\alpha$, and selected correlation is $\alpha\cos\theta(\beta/\alpha)$. Thus
\begin{equation}\label{eq:path-loss}
 L=2-2\alpha\cos\theta(\beta/\alpha),\qquad L_*=2-2\alpha.
\end{equation}
The derivative of selected correlation with respect to $\beta$ at fixed $\alpha$ is $-\sin\theta\,\theta'(r)<0$; with respect to $\alpha$ at fixed $\beta$ it is $\cos\theta+r\sin\theta\,\theta'(r)>0$. Increasing only $\beta$ raises loss; increasing only $\alpha$ lowers it. The leading eigenspace rotates without changing eigenvalue rank.

Let $h=.3/n$. On $[0,2n]$, for $j=0,\ldots,n-1$, move linearly from $(.3+jh,.3+jh)$ to $(.3+(j+1)h,.3+jh)$ on $[2j,2j+1]$, then to $(.3+(j+1)h,.3+(j+1)h)$ on $[2j+1,2j+2]$. Both reliabilities are nondecreasing, and between any two distinct times at least one strictly increases. Reliability-ratio garbling and the total-variation argument in Section E prove strict Blackwell refinement. The floor decreases on every first leg and is constant on every second leg. The derivative signs make loss decrease strictly on each first leg and increase strictly on each second. There are exactly $2n-1$ strict interior extrema at the joins, with none within a leg. Equation~\eqref{eq:path-gap} supplies the uniform gap.

The excess alternates too. On this path $r\leq1$ and $\theta\leq\pi/4$. Put $s=[a_0^2(1-r^2)^2+4c_0^2r^2]^{1/2}$. Since $s\leq a_0(1+r^2)$ and $\sin\theta\cos\theta=c_0r/s$, the derivative formula gives $r\theta'(r)\geq\sin\theta\cos\theta$. On a first leg,
\begin{align}
 \tfrac12\partial_\alpha(L-L_*)&=1-\cos\theta-r\sin\theta\,\theta'(r)\notag\\
 &\leq(\cos\theta-1)(\cos^2\theta+\cos\theta-1)<0,
\end{align}
since $\cos\theta\geq1/\sqrt2$ and $\theta>0$. On a second leg the floor is constant and loss increases, so excess increases.

To make the path $C^\infty$, replace the linear parameter $s\in[0,1]$ on each leg by
\begin{equation}
 \psi(s)=\frac{\exp(-1/s)}{\exp(-1/s)+\exp(-1/(1-s))},\quad 0<s<1,
\end{equation}
with $\psi(0)=0$ and $\psi(1)=1$. This strictly increasing smooth step has every derivative zero at its endpoints. It preserves each traversed leg and strict monotonicity, while making all joins smooth. The extrema, strict refinement and spectral gaps are unchanged.
\end{proof}
For $n=1$, the endpoint losses are $L(.3,.3)=2-.3\sqrt2$, $L(.6,.3)$ from Eq.~\eqref{eq:path-loss}, and $L(.6,.6)=2-.6\sqrt2$. The middle value is strictly smaller than both neighboring values. Every source channel is strictly positive and full rank; the target and its strict cutoff stay fixed. The construction controls the number of extrema, not a fixed minimum oscillation amplitude as $n$ grows. It does not contradict Proposition~\ref{prop:walsh-jumps}, whose fixed eigenbasis excludes this rotation. Counting only changes in eigenvalue rank would say nothing about loss monotonicity.

\paragraph{Exact relative-gap boundary.}
Use the two-bit world $(u,u-\delta)$ with zero product mode, $0<\delta<u$, $2u-\delta<1$. The first modality is exact; the second has squared reliabilities $(1-e,1)$, $0<e<1$. For the leading bit $\epsilon=a=e$, off-block residual is zero, and the reference eigenvalue is $u(1-e)$. It remains selected precisely when $e<\delta/u$. Equality gives a cutoff tie; above it the selected bit flips, with loss $2$ and floor zero. Sending $\delta\to0$ makes non-observability arbitrarily small without reducing the post-flip loss.

For strictly positive full-rank channels on both sides, use squared reliabilities $(1-\zeta,1-\zeta)$ and $(1-e,1-\zeta)$, with $0<\zeta<e<1$. The second flips exactly when $e>\delta/u+\zeta(1-\delta/u)$. Letting $\zeta/\delta\to0$ approaches the same boundary. These diagonal calculations prove sharpness of the relative-gap scale, not optimality of all general constants.

\paragraph{The named diagonal examples.}
For eigenvalues $(.55,.35,0)$, the screen is $\epsilon<4/11$. Sec.~E's two full-rank channels have non-observability $.19,.84$ and reference gaps $.3895,-.1955$. Zero residual does not save the second block. In the refinement example the target and old source have $\epsilon=.99$, the new source $.19$, and old/new reference gaps $-.278,.162$. The target never meets the common leading-block condition. Threshold selection preserves the shared bit and removes this particular reversal.

\paragraph{Deterministic threshold reversal.}
On three independent signs $(a,b,c)$, take the world singleton block
\begin{equation}
 T_{\rm single}=\begin{pmatrix}.3&.1&0\\.1&.1&0\\0&0&.25\end{pmatrix}
\end{equation}
and zero other centered eigenvalues. The transition construction $2^{-3}(1+z^\top T_{\rm single}z')$ is strictly positive: the sum of absolute entries is less than one. Its leading function is $u=\cos(\pi/8)a+\sin(\pi/8)b$ with eigenvalues $.2+\sqrt{.02},.25,.2-\sqrt{.02}$. The width-one screen is $\epsilon<1-.25/(.2+\sqrt{.02})$.

An old observation of $a$ has $\epsilon=\sin(\pi/8)$ and $a_{\rm block}=\sin^2(\pi/8)$, failing that screen. Its observation space is nevertheless the normalized one-dimensional image of $u$, so selection error is zero; the sharper $a$-based gap is positive. At width two it loses $c$ entirely. Refining the source to all three bits and retaining values above $.2$ keeps $(u,c)$. Against the old target $a$, loss rises from zero to $2-2\cos(\pi/8)$, although the floor is zero. This is reference error of a lossy target, not failure of every modality to select its own projected block.

\paragraph{Full-rank threshold reversal.}
For the same world, old target and source reliabilities are $(.9,.1,.1)$; the new source has $(.9,.9,.9)$. With $c=\cos(\pi/8)$ and $s=\sin(\pi/8)$, the old leading-block quantities are
\begin{equation}
 \epsilon=\sqrt{.19^2c^2+.99^2s^2},\qquad a_{\rm block}=.19c^2+.99s^2,
\end{equation}
both exceeding the preceding screen. The new source has $\epsilon=.19$ and passes at widths one and two; the old width-two value is $.99$ because of $c$'s coordinate. At threshold $.18$, put $\phi=\tfrac12\arctan(9/121)$. The old selected direction is $\cos\phi\,a+\sin\phi\,b$ and the new source keeps $(u,c)$. Exact old and new losses are
\begin{align}
 L_{\rm old}&=2-2(.81\cos^2\phi+.01\sin^2\phi),\notag\\
 L_{\rm new}&=2-2(.81\cos\phi\,c+.09\sin\phi\,s).
\end{align}
Since $0<\phi<.038$, old correlation exceeds $.8088$ and new correlation is below $.75$, proving strict increase. The floor is $.38$ both times. Positive full-rank channels do not prevent threshold failure.

\paragraph{Nullspace caveat.}
With singleton block $\bigl(\begin{smallmatrix}.2&.2&0\\.2&.2&0\\0&0&.1\end{smallmatrix}\bigr)$, the same transition construction is positive since its absolute-entry sum is less than one. The positive world space is $\operatorname{span}((a+b)/\sqrt2,c)$. Observing $a$, then refining to all bits, raises threshold-zero source width from one to two and loss from zero to $2-\sqrt2$. The old observation contains the discarded zero-mode component $(a-b)/\sqrt2$. Its width-one $\epsilon=1/\sqrt2$, $a_{\rm block}=.5$, and width-two $\epsilon=1$ explicitly expose the missing hypotheses.

\renewcommand{\thetable}{S\arabic{table}}
\renewcommand{\thefigure}{S\arabic{figure}}
\section{Replication protocol and accounting}\label{app:protocol}
\subsection{Evaluation fixed before scoring}
The image-identity split contains $29{,}000$ training, $1{,}014$ validation and $1{,}000$ final-test images. The prespecified split enumerates every identity. Final calibration uses all validation identities; development diagnostics use disjoint $507$-image fit and score halves, with complete caption groups retained on one side. Final test rows never enter these diagnostics. Exact-byte duplicate checking found one duplicate group wholly within training and none across splits; perceptual duplicates and pretrained-reference overlap were not audited.

The final checkpoint rule is completed epoch $199$ after $22{,}600$ updates. No intermediate test score selects checkpoints. Each initial-cohort completed run has two planned final scoring executions, one for backbone features and one for the true checkpoint projector. Next-token has no projector and its second label is an exact backbone alias. This refines the initial protocol's shorthand of one planned final evaluation: it does not mean only two physical reads of test-containing feature files. Export and identity checks also process those files. Every completed result and both failed training attempts are retained.

The frozen reference is DINOv2 ViT-B/14, $768$-dimensional classification-token ([CLS]) features with resize $256$ and center crop $224$. Its model revision and weight identity, the tokenizer files, source snapshot, annotation manifest and environment inventory are fixed by hashes. Image-to-text retrieval uses the first caption (index $0$), a $1{,}000$-caption gallery and cosine similarity after validation-only mean centering and rectangular polar calibration. With row data $X$ (image) and $Y$ (text), thin SVD $X^\top Y=U\Sigma V^\top$ gives $R=UV^\top$. This trace-maximizing rectangular map is not unrestricted least-squares regression for anisotropic features.

For each query, pessimistic rank is $\sum_j\mathbf1\{s_{ij}\geq s_{ii}\}$; R@$k$ is the fraction of ranks at most $k$. Mutual $10$-NN excludes the diagonal and averages shared-neighbor fractions at known matched indices, without fitting an alignment map. Raw R@1, R@5, mutual $10$-NN and paired cosine accompany shrinkage-whitened wR@1 and wR@5. Whitening uses validation sample covariance with divisor $n-1$ and
\begin{equation}
 C_{\rm shrunk}=.9C+.1\tr(C)I/d,
\end{equation}
its symmetric inverse square root, and a separately fitted polar map. Means remain validation means on test rows. The initial-cohort final arrays have no zero centered rows, exact true-match ties, or ties at the neighbor boundary; later collapsed arrays require explicit scale and tie checks. Collapsed arrays can score one on deterministic shared-neighbor overlap, so rank and collapse controls are necessary. These measurements use known image-caption pairs for calibration or scoring and do not establish unpaired map identification.

\paragraph{Historical reference sensitivity and subsequent unification.}
The two Blackwell replication cohorts originally shared one frozen reference whose feature values differed numerically from the initial H100 reference despite identical paired IDs and split masks. In an independent saved-artifact diagnostic, the later cohort's frozen text exports, splits and scoring conventions were held fixed while substituting the initial reference. Across all $30$ score-key rows, including five redundant next-token aliases, the maximum absolute change was $.002$ in R@1 and $.001$ in wR@1. This is a measured reference sensitivity, not exact score invariance or a causal hardware effect. The original prespecified scores and this sensitivity analysis remain archived as historical evidence. The default-recipe replication tables and plots in this version instead adopt the dated reference-unification amendment described next. Construction remains nominal-only, and matched updates do not match JEPA/next-token prediction (NTP) token exposure or compute.

\paragraph{Additional reference-unification scoring.}
A dated amendment after the original scoring puts all default-recipe replication rows on the original DINOv2 image reference. Nine seed-$0$--$2$ encoders retain their original scores; the $21$ seed-$3$--$9$ encoders were rescored in $36$ score-key calls. The combined table contains $54$ rows: $30$ backbones, sixteen true JEPA projectors and eight next-token aliases. The aliases are not extra encoders, and no missing final true-projector score is invented.

These $36$ calls are additional to the historical scoring executions above and distinct from the observation-averaging second planned access. They use the frozen evaluator, unchanged split and validation calibration, and the existing final checkpoints, without new training or embeddings. Original rows and reference identities remain available alongside the unified rows. This correction does not repair nominal initialization, hardware differences or unequal exposure. The reproducibility manifest records the amendment and sources of the adopted scores.

\subsection{Recipes, environment and exposure}
Table~\ref{tab:recipe-full} records the text recipes and the source image arm; SIGReg denotes sliced Gaussianity regularization~\cite{lejepa2025}. Only the text arms were trained in this replication; the image encoder used for these results is frozen DINOv2. Good-view caption draws are independent with replacement, so different views can use the same caption. The next-token recipe changes attention, pooling, exposure and parameterization together with the objective.

\begin{table}[!t]
\centering\footnotesize
\caption{Frozen Flickr recipes. Image JEPA and the caption-pair next-token control are source recipes in this initial-cohort table; the separately trained image-JEPA extension is reported below. Every source recipe uses $200$ epochs, batch $256$, AdamW learning rate $5\times10^{-4}$ and final epoch $199$.}
\label{tab:recipe-full}
\begin{tabularx}{\textwidth}{l>{\raggedright\arraybackslash}X>{\raggedright\arraybackslash}X>{\raggedright\arraybackslash}X}
\toprule
Arm & Training views and supplied grouping & Encoder and trained output & Evaluated representation\\\midrule
Good text JEPA & Two global and six local spans, each from an independently chosen same-image caption & Random BERT-small; bidirectional; $384\to512\to2048\to2048\to512$ projector; SIGReg $.02$ & Backbone CLS and checkpoint projector\\
Bad text JEPA & Same span/mask law, all eight views of one selected caption & Same text encoder, projector and regularization & Backbone CLS and checkpoint projector\\
Next-token & One whole caption; causal prediction; no crop/mask views & Causal BERT-small; tied token head; no projector or SIGReg & Mean of non-pad hidden states, including special tokens\\
Image JEPA (source) & Two $224\times224$ global and six $96\times96$ local crops of one image & ViT-S/16; drop path $.1$; same projector and SIGReg & Backbone CLS, width $384$\\
Caption-pair next-token (source) & Two distinct captions known to share image identity; separators; buffer length $128$ & Causal BERT-small; tied token head & Mean of non-pad hidden states\\
\bottomrule
\end{tabularx}
\end{table}

BERT-small has width $384$, $12$ layers, $6$ heads and multilayer perceptron (MLP) width $1536$, with the uncased BERT tokenizer and no pooler. Text inputs truncate to $62$ content tokens before cropping, add framing tokens and pad to $64$. Global span fractions are $[.5,1]$ and local fractions $[.15,.5]$; content tokens are masked independently at rate $.15$. The image source recipe uses crop scales $[.3,1]$ and $[.05,.3]$, horizontal flip $.5$, color jitter $(.4,.4,.2,.1)$ applied with probability $.8$, grayscale $.2$, blur kernel $23$ and standard deviation $[.1,2]$ applied with probability $.5$, solarization $.2$, and ImageNet normalization.

AdamW uses weight decay $.05$, betas $(.9,.999)$ and no gradient clipping. The $200$-epoch schedule warms up for $10$ epochs from $.01$ times the base learning rate, then decays by cosine to one thousandth of that rate. Validation occurs every $10$ epochs, plus the initial sanity pass. Mixed precision is bf16. SIGReg uses $1{,}024$ slices, integration maximum $3$ and $17$ quadrature points; it acts on all views and local batch rows. The projector uses batch normalization and ReLU, with no dropout. Its evaluation-mode weights are applied to exported float32 backbone features; this is not claimed bitwise equivalent to bf16 in-network projection.

The training environment pins Python $3.12.3$, PyTorch $2.11.0$ with CUDA $12.8$, torchvision $0.26.0$, NumPy $2.5.4$, SciPy $1.18.1$, transformers $5.22.2$, timm $1.0.31$ and Lightning $2.6.6$. The frozen stable-pretraining revision begins \texttt{ab836bf699a2}; the upstream source revision begins \texttt{a2b9949}. The independent inventory contains $147$ package lines and has SHA-256 prefix \texttt{60c0ea9564f8406f}. Full revisions and file hashes are retained with the source records. The DINOv2 and tokenizer revisions begin \texttt{4685c99dabff} and \texttt{86b5e0934494}, respectively. This inventory replaces the failed built-in callback; versions do not establish deterministic replay.

Each epoch has $113$ complete batches, hence $28{,}928$ source presentations and $72$ dropped items. A completed run has $5{,}785{,}600$ source presentations. JEPA uses $46{,}284{,}800$ view presentations and $2{,}962{,}227{,}200$ padded token slots; next-token uses $5{,}785{,}600$ views and $370{,}278{,}400$ slots. Actual non-pad tokens were not logged. Trainable and total parameter counts coincide at $39{,}713{,}536$ for JEPA and $33{,}212{,}160$ for next-token. These are recipe comparisons, not equal-token or equal-compute estimates of a loss-only effect.

\subsection{Attempts and compute}
The retained accounting totals $10.358619$ GPU-hours, rounded to $10.36$: $7.967395$ for nine completed training runs, $2.164598$ for two failed attempts, $.150919$ for final feature exports and $.075707$ for five-caption validation exports. All costs are same-clock lease wall time, not utilization-weighted time. Training totals $10.131993$ against its revised $20$-hour cap; combined exports use $.226626$ against a shared one-hour cap, with a $.2$-hour caption-export subcap. Table~\ref{tab:run-costs} retains every attempt.

A log-decoding monitor failure stopped the initial good- and bad-view seed-$0$ attempts outside the scientific stop rules. Each was restarted from scratch with unchanged training arguments apart from output directories. Failed checkpoints are at epochs $186,193$, steps $21{,}131,21{,}922$; later logged progress is $21{,}150,21{,}990$. These refer to different timestamps. Original logs, checkpoints and costs remain. Network construction preceded nominal seeding in the frozen entrypoint, so the same integer did not reproduce initial parameters. The run spread is descriptive; it is not a controlled-initialization experiment. No score-driven or collapsed-run exclusion is evidenced by the retained trail.

\begin{table}[!tbp]
\centering\footnotesize
\setlength{\tabcolsep}{10pt}
\caption{Every retained training attempt. Progress for stopped attempts is the later logged step, not the earlier saved-checkpoint step. Peak memory is sampled, not an exact maximum.}
\label{tab:run-costs}
\begin{tabular}{llrr}
\toprule
Arm / run & Updates or logged progress & Lease hours & Peak MiB\\
\midrule
good 0 (retry) & 22600 & 1.129 & 27421.0\\
bad 0 (retry) & 22600 & 1.112 & 27421.0\\
ntp 0 & 22600 & 0.418 & 12065.0\\
good 1 & 22600 & 1.129 & 27421.0\\
bad 1 & 22600 & 1.104 & 27421.0\\
ntp 1 & 22600 & 0.401 & 12065.0\\
good 2 & 22600 & 1.137 & 27421.0\\
bad 2 & 22600 & 1.120 & 27421.0\\
ntp 2 & 22600 & 0.418 & 12065.0\\
good 0 (stopped) & 21150 logged; incomplete & 1.042 & 27421.0\\
bad 0 (stopped) & 21990 logged; incomplete & 1.122 & 27421.0\\
\bottomrule
\end{tabular}
\end{table}

\FloatBarrier
\section{What each diagnostic measures}\label{app:diagnostic-definitions}
All diagnostics below use the prespecified development split: $507$ fit images and $507$ disjoint score images. Fit-only transformations remain fixed on scoring rows. Paired identities and caption-to-image groups are ground-truth-assisted inputs. They are supplied to the diagnostic, not inferred from unpaired observations.

\paragraph{Fixed-feature residual.}
For each prespecified width pair, fitting estimates means, nested principal component analysis (PCA) coordinates, exact whitening, SVD directions and signs, and a row-orthonormal map $Q$ compressing the larger representation into the smaller. With smaller width $r$, held-out raw second moments satisfy
\begin{equation}
 \E\norm{x-Qy}^2=\tr(S_x)+\tr(QS_yQ^\top)-2\tr(CQ^\top).
\end{equation}
The reported residual is this mean squared error (MSE), with its component moments, signed cross-moments and Pearson correlations along fit-selected directions. Replacing traces with $2r$ requires population whitening on the scoring law. A scoring SVD reselects the map and cannot report generalization of the fitted map. Even at equal widths its corrected optimum is descriptive; at unequal anisotropic widths a trace-only optimum need not exist. This residual measures selected fixed features, not the observation-channel information floor.

\paragraph{Width asymmetry and uncertainty.}
The archived width table evaluates the separately fitted map at every declared pair of nested PCA widths. The population monotonicity claim holds for a fixed target of width $r$ and nested selected source spaces of widths $s'\geq s\geq r$; it concerns attainable whitened error, not arbitrary sample fits. Centered fit rank is at most $506$, excluding exact image whitening at width $768$. Near-rank-limit whitening magnifies covariance-estimation error; across-arm conclusions use only widths at most $128$. The archived tables retain widths $256$ and $384$ with both held-out trace deviations. Bootstrap intervals use $200$ common whole-image resamples, conditional on fitted geometry and map. They omit fitting uncertainty and simultaneous width coverage.

\paragraph{Caption averaging.}
Pooled fit-caption PCA defines a common base transform. Ordered distinct-caption cross-products estimate $H$, whose raw eigenvalues and number clipped to $[0,1]$ are retained. For each prespecified subset of size $n$, the model $\Sigma_n=H+(I-H)/n$ supplies a whitener; paired fit images supply a condition-specific map. Held-out reports include residual, R@1/R@5, Frobenius discrepancy between observed average covariance and $\Sigma_n$, and position moments. Caption indices are zero-based; subsets include first-$n$ captions as well as $[4]$ and $[1,3]$. The first-caption row here uses pooled-caption fitting and need not equal the separate single-caption residual table. Whole-image bootstrap keeps captions together; retrieval uncertainty conditions on the existing gallery. Conditionally independent and identically distributed (iid) captions are an assumption, not an established property of human annotations. Population optimal MSE monotonicity does not imply retrieval monotonicity or fitted-map monotonicity.

\paragraph{Raw and shrinkage-whitened maps.}
The raw map and both shrinkage transforms, followed by a new polar map, are fitted only on fit rows. R@1/R@5 and wR@1/wR@5 use the same held-out gallery and pessimistic ties. Whitening changes both map and cosine geometry. Only equal-width invertible maps admit an invertible-coordinate-change reading, and identity-directed shrinkage does not commute with arbitrary linear changes of basis. The native-width text/image maps reported here are rectangular. A drop in wR@1 therefore refutes the stated whitening-improvement prediction, without refuting arbitrary linear-gauge equivalence.

\paragraph{Scene-explained covariance.}
An independently fitted transform is applied to complete scored caption groups. For iid image states and $m$ captions per image, the Bessel-corrected covariance of group means minus average within-image covariance divided by $m$ estimates $H$ without bias under conditional iid sampling. The technical report gives the covariance proof and the different fixed-world correction. Raw eigenvalues, their negative and above-one counts and trace divided by width are primary. The clipped square-root statistic $\widehat\rho=\tr\sqrt{\operatorname{clip}(\widehat H,0,I)}/k$ is secondary and biased. For a fair-sign scalar null, the product has mean zero while the clipped square root has expectation $1/2$. Bootstrap intervals are conditional approximations and need not contain a nonlinear plug-in estimate. In fixed-world mode, resampling images measures group-composition sensitivity rather than coverage conditional on that fixed state set.

\paragraph{Spectral blocks.}
Fixed PCA covariance blocks and their global or block maps are fitted on calibration pairs. Held-out pooled block correlation, mean direction correlation and MSE are compared to a seeded rotated-copy-plus-noise control. Noise amplitude is chosen to match calibration raw MSE per coordinate, not scoring error. These PCA blocks are not the world operator's eigenspaces. One noise realization does not form a confidence envelope, and low-variance signal can disappear into noise without a changed latent geometry.

\paragraph{Procedure-matched permutation.}
The full fitting and selection procedure is rerun after permuting fit partners, then scored with an independently specified null pairing. Groups stay intact and remain within their original splits. The same widths and rules are used for real and null analyses; signs are not chosen on scoring data. A single draw is a procedure check, not a significance test. High correlation, a small fixed-feature residual, or high scene fraction does not verify the world gap or channel observability assumptions of the main selection-stability theorem.

\section{Headline cohorts and seed-level results}\label{app:full-results}
These tables retain the headline cohorts; the technical report and accompanying CSV inventory retain the remaining saved tables.
Flickr test, Flickr development, COCO development and sealed COCO test galleries remain distinct.
No measurement is recomputed from features or test rows here.
\subsection{Thirty default-recipe Flickr runs}
The two tables contain every good-view, bad-view and next-token backbone at nominal seeds $0$--$9$, including the available true projectors.
Backbone means are $.250/ .133/ .118$ for R@1 and $.107/ .061/ .029$ for wR@1.
All use the unified image reference, paired calibration and $1{,}000$-caption final gallery in Section~\ref{app:protocol}.
Projectors at seeds $3,4$ were evaluated only on development data; next-token has no projector.
Network construction preceded nominal seeding, hardware differs by cohort, and matching updates does not equalize token exposure or compute.
The run spread is descriptive; the original three-run screen was a $.03$ investigation threshold against the attributed v1 backbone mean, not a significance test.
The original independent check matched all $108$ metric values and exact recall hit counts, with maximum reporting discrepancy $2.81334\times10^{-8}$, and reconstructed six true projectors.
That verification scope does not repair initialization, exposure, possible perceptual duplicates or reference-pretraining overlap.
\begin{table}[!t]
\centering\footnotesize
\setlength{\tabcolsep}{8pt}
\caption{Admitted replication runs, part 1 of 2: bad-view seeds $0$--$9$ and good-view seeds $0$--$7$. Unified final scores on the fixed image reference; H: H100, U: Blackwell Max-Q, S: Blackwell Server. Projectors for seeds $3,4$ were scored only on development data; no final value is substituted.}
\label{tab:expanded-rep-0}
\begin{tabular}{lllllllll}
\toprule
Arm & Seed & HW & R@1 & R@5 & 10-NN & wR@1 & Proj. R@1 & Proj. wR@1 \\
\midrule
Bad & 0 & H & .140 & .360 & .136 & .060 & .140 & .069 \\
Bad & 1 & H & .134 & .362 & .137 & .063 & .129 & .065 \\
Bad & 2 & H & .136 & .362 & .136 & .068 & .127 & .071 \\
Bad & 3 & U & .129 & .360 & .135 & .060 & not scored & not scored \\
Bad & 4 & U & .132 & .364 & .135 & .054 & not scored & not scored \\
Bad & 5 & U & .131 & .363 & .138 & .056 & .123 & .068 \\
Bad & 6 & U & .132 & .366 & .135 & .057 & .144 & .077 \\
Bad & 7 & U & .141 & .367 & .135 & .063 & .139 & .076 \\
Bad & 8 & U & .128 & .352 & .136 & .066 & .137 & .075 \\
Bad & 9 & U & .128 & .355 & .133 & .061 & .145 & .084 \\
Good & 0 & H & .257 & .567 & .237 & .110 & .251 & .181 \\
Good & 1 & H & .248 & .551 & .238 & .106 & .255 & .171 \\
Good & 2 & H & .250 & .555 & .233 & .102 & .245 & .165 \\
Good & 3 & U & .245 & .562 & .231 & .109 & not scored & not scored \\
Good & 4 & U & .246 & .556 & .235 & .104 & not scored & not scored \\
Good & 5 & U & .263 & .571 & .231 & .109 & .259 & .160 \\
Good & 6 & U & .235 & .530 & .232 & .096 & .253 & .162 \\
Good & 7 & U & .258 & .547 & .231 & .113 & .247 & .187 \\
\bottomrule
\end{tabular}
\end{table}

\begin{table}[!t]
\centering\footnotesize
\setlength{\tabcolsep}{8pt}
\caption{Admitted replication runs, part 2 of 2: good-view seeds $8$--$9$ and next-token seeds $0$--$9$. Unified final scores on the fixed image reference; H: H100, U: Blackwell Max-Q, S: Blackwell Server. Projectors for seeds $3,4$ were scored only on development data; no final value is substituted.}
\label{tab:expanded-rep-18}
\begin{tabular}{lllllllll}
\toprule
Arm & Seed & HW & R@1 & R@5 & 10-NN & wR@1 & Proj. R@1 & Proj. wR@1 \\
\midrule
Good & 8 & U & .249 & .555 & .231 & .113 & .262 & .166 \\
Good & 9 & U & .244 & .553 & .230 & .110 & .246 & .169 \\
NTP & 0 & H & .114 & .315 & .124 & .037 & n/a & n/a \\
NTP & 1 & H & .129 & .322 & .121 & .031 & n/a & n/a \\
NTP & 2 & H & .113 & .309 & .122 & .029 & n/a & n/a \\
NTP & 3 & U & .122 & .311 & .123 & .033 & n/a & n/a \\
NTP & 4 & U & .123 & .306 & .123 & .022 & n/a & n/a \\
NTP & 5 & U & .124 & .322 & .115 & .027 & n/a & n/a \\
NTP & 6 & U & .110 & .315 & .120 & .029 & n/a & n/a \\
NTP & 7 & U & .119 & .326 & .120 & .026 & n/a & n/a \\
NTP & 8 & U & .111 & .306 & .122 & .026 & n/a & n/a \\
NTP & 9 & U & .115 & .304 & .125 & .030 & n/a & n/a \\
\bottomrule
\end{tabular}
\end{table}

\paragraph{Sequence-exposure control.}
The three nominal-seed contrasts below compare standard with eight-caption next-token prediction; R@1 uses the final $1{,}000$-caption Flickr gallery and paired validation calibration.
\begin{center}
\centering
\footnotesize\setlength{\tabcolsep}{8pt}
\begin{tabular}{@{}crrc@{}}\toprule
\shortstack{Nominal\\seed} & \shortstack{Standard\\R@1} & \shortstack{Eight-caption\\R@1} & \shortstack{Initial parameters\\matched?}\\\midrule
0 & .114 & .111 & Not established\\
1 & .129 & .101 & Not established\\
2 & .113 & .097 & Not established\\\bottomrule
\end{tabular}
\end{center}
Both use $22{,}600$ updates and $5{,}785{,}600$ source-item presentations, with $256$ versus $2{,}048$ sequences per step. Eight-caption training cycles through five captions, retaining causal attention and mean pooling.
The standard runs use H100 hardware and construction before nominal seeding; the eight-caption runs use Blackwell Server hardware. These are nominal-seed contrasts, without established full initial-parameter matching.
Historical standard non-pad token counts were not logged; eight-caption counts are $32{,}707.7$--$32{,}708.8$ per step. Training wall times are $.4013$--$.4180$ versus $2.1356$--$2.1380$ hours on those different accelerators.
Sequence count matches the default JEPA recipe, while token exposure and compute remain unmatched. Reducing good-view JEPA to two views collapses two of three runs; only the surviving good/bad seed-$2$ pair has matching full initial parameters, with R@1 $.238/.106$ after a construction-policy change. Reducing views also changes regularization statistics; these controls do not isolate the objective.
\subsection{COCO-trained matched seeds: development and sealed test}\label{app:s1-coco-matched}
The fixed $22{,}600$-update endpoint and $1{,}130$-update warmup use the $113{,}262$-image training pool, batch $256$, peak learning rate $5\times10^{-4}$ and sequence length $64$.
A $52$-epoch limit permits the cap; it does not define the scheduler horizon.
Good/bad full named initial tensors match within seed, and the recipe and scoring code agree byte-for-byte across the initial and replication COCO cohorts.
JEPA has $39{,}713{,}536$ trainable parameters, eight views, bidirectional attention and classification-token pooling; next-token has $33{,}212{,}160$, one sequence, causal attention and mean non-pad pooling.
Seeds $13,16$ compare H100 JEPAs with Max-Q next-token models.
Matched updates and seeds therefore do not match exposure, compute or accelerator class.

Development and test blocks contain the same fully surviving seeds $13,16,17$ in every arm.
Development strict R@1 ordering holds in $2/3$, failing at seed $13$; sealed-test strict R@1 ordering also holds in $2/3$, failing at seed $16$.
For the initial-cohort seed-$13$ backbone triple at this endpoint, the separate sealed-test evaluation orders good views ($.107$), bad views ($.050$), then next-token prediction ($.048$) on R@1 (Table~\ref{tab:s1-coco-test}); its COCO-fitted maps use only the $2{,}500$ calibration pairs.
Sealed-test bad-minus-next-token differences are $+7,-16,+10$ hits of $5{,}000$.
Good leads both competitors in each matched seed, but the bad/next-token totals differ by only one hit across $15{,}000$ queries; no equivalence or significance claim follows.
The test means condition on development survival.
Seeds $14,15,18$ have no test score in \emph{any} arm: an all-six-seed test mean is undefined, and missing scores are not zero.
The six-seed development record, failed endpoints and all-run denominators remain in Section~\ref{app:negative-results}; audit and display qualifications are in Section~\ref{app:cfinal-a4}.
\begin{table}[!t]
\centering\footnotesize
\caption{COCO-trained matched survivors, DEVELOPMENT only: $2{,}500$ fit and $2{,}500$ scoring pairs for COCO; $507/507$ for Flickr. Backbone image-to-caption-$0$ retrieval. These are the same three seeds in every arm; the all-run reliability denominator remains six per arm. The separate sealed-test retrieval counterparts are in Table~\ref{tab:s1-coco-test}; mutual $10$-NN counterparts are in main-paper Table~3. Development values remain unchanged. Mutual $10$-NN denotes the shared $10$-nearest-neighbor fraction.}
\label{tab:s1-coco-development}
\begin{tabular}{llrrrrrr}
\toprule
Cohort & Arm & Seed & COCO R@1 & COCO R@5 & COCO $10$-NN & COCO wR@1 & Flickr R@1 \\
\midrule
Initial & Good & $13$ & $0.159$ & $0.423$ & $0.249$ & $0.117$ & $0.243$ \\
Replication & Good & $16$ & $0.153$ & $0.419$ & $0.250$ & $0.120$ & $0.235$ \\
Replication & Good & $17$ & $0.158$ & $0.409$ & $0.251$ & $0.124$ & $0.221$ \\
Initial & Bad & $13$ & $0.084$ & $0.259$ & $0.147$ & $0.068$ & $0.134$ \\
Replication & Bad & $16$ & $0.087$ & $0.254$ & $0.148$ & $0.069$ & $0.132$ \\
Replication & Bad & $17$ & $0.091$ & $0.255$ & $0.148$ & $0.078$ & $0.124$ \\
Initial & Next-token & $13$ & $0.089$ & $0.250$ & $0.149$ & $0.058$ & $0.118$ \\
Replication & Next-token & $16$ & $0.081$ & $0.252$ & $0.147$ & $0.056$ & $0.122$ \\
Replication & Next-token & $17$ & $0.083$ & $0.250$ & $0.146$ & $0.057$ & $0.112$ \\
\bottomrule
\end{tabular}
\end{table}

\begin{table}[!t]
\centering\footnotesize
\caption{COCO-trained matched survivors, SEALED TEST: $2{,}500$ paired validation calibration images and a distinct $5{,}000$-caption gallery. Exact R@1 hit counts avoid rounding away the bad/next-token differences. This table transcribes the single authorized final scoring package; it introduces no new test access.}
\label{tab:s1-coco-test}
\begin{tabular}{llrrrrrr}
\toprule
Cohort & Arm & Seed & R@1 hits & R@1 & R@5 & wR@1 & wR@5 \\
\midrule
Initial & Good & 13 & 534 & 0.1068 & 0.2864 & 0.0776 & 0.2420 \\
Replication & Good & 16 & 537 & 0.1074 & 0.2966 & 0.0758 & 0.2458 \\
Replication & Good & 17 & 515 & 0.1030 & 0.2886 & 0.0804 & 0.2392 \\
Initial & Bad & 13 & 249 & 0.0498 & 0.1650 & 0.0410 & 0.1460 \\
Replication & Bad & 16 & 254 & 0.0508 & 0.1646 & 0.0402 & 0.1494 \\
Replication & Bad & 17 & 247 & 0.0494 & 0.1614 & 0.0438 & 0.1448 \\
Initial & Next-token & 13 & 242 & 0.0484 & 0.1694 & 0.0368 & 0.1286 \\
Replication & Next-token & 16 & 270 & 0.0540 & 0.1632 & 0.0392 & 0.1266 \\
Replication & Next-token & 17 & 237 & 0.0474 & 0.1698 & 0.0350 & 0.1322 \\
\bottomrule
\end{tabular}
\end{table}

\paragraph{Fixed Flickr-trained transfer.}
On the sealed $5{,}000$-image COCO test set, accessed once under the pre-registered protocol, the nine fixed Flickr-trained encoders retain good $>$ bad $>$ next-token: mean image-to-caption R@1 is $.059/ .037/ .034$ with paired calibration, and every good encoder exceeds every bad encoder, which exceeds every next-token encoder (main-paper Table~3).
These are backbone features from seeds $0,1,2$ in each arm at the fixed $22{,}600$-update endpoint, with COCO-fitted maps.
For the same fixed encoders, sealed-test wR@1 means are $.045/ .034/ .024$ for good views, bad views and next-token prediction; the maps and whitening use only the $2{,}500$ COCO calibration pairs.
The historical development transfer, including the separate Flickr-fitted maps and residual diagnostics, remains in sections 27 and 31 of the technical report accompanying the code release. Its $2{,}500$-image development scoring gallery differs from the test gallery; compare ordering, not score levels across the two galleries.
\subsection{Observation averaging: protocol and qualifications}
\label{app:c1-averaging}
Known-group averaging improves retrieval under paired calibration, but secondary estimation and width-sequence criteria fail. This \emph{second planned access (extension)} reuses previously evaluated Flickr images and ten fixed encoders per arm (good views, bad views, next-token), informed by historical and development evidence. Evaluation adds observations and embeddings, known same-image groups and paired calibration, without retraining. Inference cost and automatic grouping were not measured.

\paragraph{Two tasks and two geometries.}
Raw image-to-caption retrieval averages the first $n\in\{1,2,3,5\}$ captions in source order before centering, yielding one gallery prototype per image. All $n$ reuse caption-0 means and the orthogonal map fitted on $1{,}014$ paired validation images; the scoring gallery has $1{,}000$ items. The displayed $n=1$ endpoint uses caption~0. The prespecified raw prototype-gallery criterion instead compares with the mean of five singleton-gallery recalls (positions $0$--$4$), not the best singleton. The $30/30$ improvements and Table~\ref{tab:c1-averaging-retrieval} gains use this comparator, not differences of displayed endpoints.

Whitened caption-to-image retrieval uses averaged-caption queries against $1{,}000$ image features. Pooled-caption/image PCA, covariances, $n$-specific whitening and paired maps are validation-fitted. Primary width is $k=32$; $k=128$ tests estimation sensitivity. Raw and whitened recalls have different directions and geometries. Their reported mean points retain the arm ordering, without establishing universal ordering or theorem-guaranteed retrieval improvement.

\paragraph{Controls and uncertainty.}
The prespecified shuffle replaces extra captions with position-matched captions from distinct other images within each split, retaining genuine fitted maps; arm hit-sums are negative in both primary geometries. Repeating caption~0 reproduces single-observation scores with single-observation geometry. Neither control establishes conditional iid captions or a unique mechanism. Error bars are across-encoder standard deviations, not confidence intervals; bootstrap intervals condition on fitted geometry and gallery. Seeds reuse one dataset, and historical construction seeding was uncontrolled.

\paragraph{Qualifications and reference reconciliation.}
These qualifications apply to every row. Analyses were specified before their outcomes using historical/development evidence. Finite-sample results establish neither conditional iid captions, an information floor nor unassisted deployment. Raw retrieval was checked from saved ranks; whitened retrieval and unavailable per-query MSE errors from saved statistics, without reconstructing checkpoints or historical fitted maps. Descriptive position, fit-direction and collapse checks were absent from the seven prespecified output labels and did not determine the criteria; exhaustive output-only compliance is unestablished. Original reports/protocols were recovered after later appends; original analysis-result/resource-deviation records and frozen wording review were unavailable.

The five historical reference-dependent hit discrepancies were good seed $5$ raw R@1 $263/1000$ versus $261/1000$, next-token seed $4$ R@1 $123/1000$ versus $124/1000$, bad seed $3$ R@5 $360/1000$ versus $361/1000$, bad seed $9$ R@5 $355/1000$ versus $354/1000$, and next-token seed $8$ R@5 $306/1000$ versus $305/1000$.
Reconciliation dated 2026-11-09 reproduced $60/60$ historical R@1/R@5 scalars and traced these discrepancies to the earlier image reference. The extension uses the prespecified original DINOv2 image reference and matches unified caption-0 R@1/R@5 for $30/30$ encoders at float32 precision. Three near-tie rank differences among $21{,}000$ rescored queries change no hits; seeds $0$--$2$ previously had identical ranks. Scalar agreement does not imply bitwise-identical fitted maps or embeddings. Original extension margins are unavailable, the cause of the image-export difference remains unexplained, and the full reconciliation remained incomplete despite resolving hit drift. No criterion outcome changes.
Section~\ref{app:cfinal-a4} states the later clipping check and decimal display convention; Section~\ref{app:negative-results} preserves the failed averaging endpoints.

\begin{table}[!t]
\centering
\caption{Averaging improves both retrieval tasks under their respective prespecified comparisons.
Second planned access (extension), ten frozen encoders per arm, known same-image groups and paired validation calibration.
Raw gains compare $n=5$ with the mean of five singleton galleries, whereas the displayed $n=1$ column uses caption~0; whitened gains compare $n=5$ with $n=1$.
Gains use unrounded values, not subtraction of displayed cells.
Every row has the qualifications and dated reference reconciliation in Section~\ref{app:c1-averaging}.
Raw $n=1$ uses the common image reference. Displays use decimal half-up; counts and criterion outcomes are unchanged.}
\label{tab:c1-averaging-retrieval}
\begin{tabular}{llrrr}
\toprule
Retrieval geometry & Arm & $n=1$ R@1 & $n=5$ R@1 & \shortstack{Gain vs prespecified\\comparator} \\
\midrule
Raw image-to-caption & Good views & .250 & .389 & +.145 \\
Prototype gallery & Bad views & .133 & .264 & +.131 \\
 & Next-token & .118 & .206 & +.107 \\
\midrule
Whitened caption-to-image & Good views & .119 & .182 & +.063 \\
$k=32$, $n$-specific geometry & Bad views & .058 & .116 & +.057 \\
 & Next-token & .048 & .102 & +.054 \\
\bottomrule
\end{tabular}
\end{table}

\subsection{Image-side intervention headlines}\label{app:c2-image-full}
Image-side probe quality covaries with cross-modal recall, but strict text-arm ordering and the joint development criterion fail. Longer training improves the prespecified mean test endpoint in every construction seed; sixteen views lower both development statistics.

\paragraph{Design and measurements.}
With text features fixed, good-view image training uses $400$ epochs ($45{,}200$ updates), twice the baseline, or $16$ views, at construction seeds $3,4,5$. The $200$-epoch baselines reuse seeds $3,4$; seed $5$ is new. Seven new encoders and two archived baselines form nine primary finals. New runs use RTX PRO 6000 Blackwell accelerators, recorded as Max-Q for longer training. Full initialization dictionaries match within seed across arms and retries.

Development uses $507$ fit and $507$ score images. Image-only $Q$ is centered DINOv2 $10$-neighbour agreement (shared-neighbour count/$5{,}070$). Alignment $A$ is mean image-to-caption R@1 against thirty fixed Flickr text encoders (hits/$15{,}210$); each text-arm denominator is $5{,}070$. Centering and unwhitened Procrustes calibration use paired fit identities; ties are pessimistic.
Test means use the nine original fixed Flickr text encoders, $1{,}000$ queries each ($9{,}000$ per image seed). The $1{,}014$ non-test calibration pairs alone fit means, rotations and shrinkage whitening. $Q$ does not measure the information floor.

\begin{table}[!t]
\centering
\caption{Longer image training raises both development statistics, while sixteen views lower them and produce an exact good/bad tie.
Counts are copied from the nine primary finals; $Q$ has denominator $5{,}070$, $A$ has denominator $15{,}210$, and each text-arm hit count has denominator $5{,}070$.
Baseline seeds $3,4$ are previously evaluated runs. The qualifications in Section~\ref{app:c2-image-full} apply to every row.}
\label{tab:c2-p1-development}
\begin{tabular}{lrrrrrr}
\toprule
Image condition & Seed & $Q$ count & $A$ hits & Good hits & Bad hits & Next-token hits \\
\midrule
Baseline & 3 & 616 & 633 & 246 & 227 & 160 \\
Baseline & 4 & 625 & 625 & 245 & 227 & 153 \\
Baseline & 5 & 653 & 628 & 241 & 226 & 161 \\
400 epochs & 3 & 683 & 662 & 283 & 222 & 157 \\
400 epochs & 4 & 673 & 683 & 289 & 228 & 166 \\
400 epochs & 5 & 687 & 734 & 312 & 252 & 170 \\
Sixteen views & 3 & 570 & 559 & 219 & 195 & 145 \\
Sixteen views & 4 & 564 & 568 & 218 & 215 & 135 \\
Sixteen views & 5 & 582 & 594 & 225 & 225 & 144 \\
\bottomrule
\end{tabular}
\end{table}

\paragraph{Prespecified criteria and outcomes.}
The nine final checkpoints (Table~\ref{tab:c2-p1-development}) determine the primary criteria:
\begin{enumerate}
\item \textbf{Probe/recall association: criterion met.}
Requires average-rank Spearman$(Q,A)\geq0.800$ and strictly concordant $A$ for every unordered pair with $|\Delta Q|>R$, where $R$ is the largest within-condition $Q$ seed range; ties fail. Matched probe improvement must also pass, otherwise the result is inconclusive; no qualifying pairs is uninformative. Observed Spearman is $0.917$, $R=37/5{,}070$, and all $23$ qualifying pairs among $36$ are concordant.
\item \textbf{Matched probe improvement: criterion met.}
Requires an intervention to strictly improve $Q$ over its baseline in every seed. For seeds $3,4,5$, 400-epoch changes are $(+67,+48,+34)/5{,}070$ ($3/3$ improve); sixteen-view changes are $(-46,-61,-71)/5{,}070$ ($0/3$). Sixteen views also lower $A$ in every seed.
\item \textbf{Strict text-arm ordering: criterion not met.}
Requires good $>$ bad $>$ next-token in arm-mean development $A$ for every primary final. Only $8/9$ pass: sixteen-view seed $5$ ties good $=$ bad $=225/5{,}070$, with next-token $144/5{,}070$. Integer hits decide; ties fail. No partial-success tier was specified, and $9/9$ secondary snapshot orderings cannot repair this failure.
\item \textbf{Development-selected test gain: criterion met.}
Before new final scores, select the largest three-seed mean development $Q$ (ties select longer training); require higher mean test R@1 than the matched baseline in every seed across the nine original fixed Flickr text encoders. Longer training was selected: $Q=0.134$ ($2{,}043/15{,}210$), versus $0.113$ ($1{,}716/15{,}210$) for sixteen views. All three winner seeds remain, with no best-seed selection. Gains are about $0.003$ in $3/3$ seeds (Table~\ref{tab:c2-p1-test}); mean gains do not imply gains for every image/text pair.
\end{enumerate}
The joint development criterion requires all three development criteria and is \textbf{not met}; the separate test gain cannot change it. All newly scored pairs remain regardless of selection.

\begin{table}[!t]
\centering
\setlength{\tabcolsep}{10pt}
\caption{The development-selected 400-epoch condition improves mean test recall in every matched image seed.
Hits and differences have denominator $9{,}000$; each mean averages the nine original fixed Flickr text encoders.
The displayed gains are rounded to three decimals; the integer differences retain their distinct magnitudes.
Historical baseline rows and the qualifications in Section~\ref{app:c2-image-full} remain part of this comparison.}
\label{tab:c2-p1-test}
\begin{tabular}{rrrrr}
\toprule
Seed & \shortstack{400-epoch\\hits} & \shortstack{Baseline\\hits} & Hit gain & \shortstack{Mean\\gain} \\
\midrule
3 & 297 & 270 & +27 & 0.003 \\
4 & 282 & 254 & +28 & 0.003 \\
5 & 299 & 269 & +30 & 0.003 \\
\bottomrule
\end{tabular}
\end{table}

\paragraph{Qualifications and access history.}
Three construction seeds share one dataset, texts, images and snapshots; $540$ development scores and $81$ test rows are dependent. Nine longer-schedule snapshots are secondary: from epoch $300$ to $400$, seed $3$ raises $Q$ but lowers $A$, while seed $4$ lowers both. No saved development point triggers all-arm R@1 $\leq.010$ or near-constant flags; $0/63$ new test pairs are flagged, without excluding transient collapse.
Paired calibration, the probe and reused data do not identify population operators. Longer training changes updates and learning-rate horizon; sixteen views change crop exposure and loss scale. The fixed image pool implies neither information equivalence across augmentations/trajectories, trajectory monotonicity, population significance, nor hardware-matched comparison with longer text training.

Selection preceded $63=7\times9$ new pair-scoring accesses, but eighteen baseline rows were already known: $81$ rows total, correcting the earlier $54+27$ description. Metrics, four hit-count outputs, neighbour count, row count and collapse flag were prespecified.
Preparation read and discarded $60{,}000$ archived test-feature rows across two hosts before selecting validation, deriving no test statistic, fit or selection. Source/record reconstruction verifies this deviation and reload/pruning, without an exhaustive read trace; saved statistics were reaggregated without test embeddings. Perceptual duplicates and pretraining overlap remain unassessed; cross-host clocks are incomparable.
Six budget-cap retries cost $0.708$ GPU-hours without extra scientific trials. The $54.933$ GPU-hour total includes $0.094$ for seven final exports whose prospective per-launch budget checks were unrecorded; retrospective accounting cannot establish them. Correcting an access-record reference typo changed no authorized rows.

\subsection{Data-coverage headlines}\label{app:c2-p5}\label{app:c2-p5-complete}
The five seed-mean good-minus-bad gaps increase, meeting the mean-gap criterion; the all-seed strict-ordering criterion and the conjunction of both criteria fail.
The new $10/75/100\%$ cohorts use construction seeds $0,1,2$ in every arm; the $25/50\%$ points are previously evaluated baselines.
All compare a fixed DINOv2 reference with known paired validation calibration and the reused $1{,}000$-image Flickr gallery.
Saved records support matched initialization, host class, reference, $22{,}600$ updates and $1{,}130$ warmup updates.
Epochs and presentations per distinct image vary, while token exposure differs across arms; the comparison does not isolate distinct-image count from exposure.
The added fraction uses $21{,}750$ images and epoch argument $270$.
Earlier full-data cohorts remain descriptive and do not replace the new matched endpoint.

The all-seed ordering criterion requires strict good $>$ bad $>$ next-token for every registered new-cohort fraction/seed triple.
Only $3/6$ base triples and $6/9$ completed triples pass; the previously evaluated baselines do not enter that denominator.
The joint rule requires both ordering and mean-gap criteria.
The mean-gap criterion requires strictly increasing seed-mean good-minus-bad gaps across fractions: $32<57<166<275<347$, each over $3{,}000$, meets that rule.
The base seed-$0$ gap decreases from $10\%$ to $25\%$, so mean growth is not every-seed growth.
No scored base or added run triggers the collapse flag, and no scientific outcome is excluded or retried for low score.
The three exact counterexamples remain in Table~\ref{tab:c2-p5-triples}; successful added triples cannot repair a universal rule.

\begin{table}[!t]
\centering
\caption{The new cohort contains three strict-order counterexamples, including a good-view loss to both alternatives.
All six fraction-seed triples are retained as exact hits among $1{,}000$ queries per run; the base ordering passes only $3/6$.
The base cohort contains the $10/100\%$ fractions.}
\label{tab:c2-p5-triples}
\begin{tabularx}{\textwidth}{ccrrrX}
\toprule
Fraction & Seed & Good & Bad & Next-token & Strict good $>$ bad $>$ next-token \\
\midrule
$10\%$ & $0$ & $76$ & $51$ & $49$ & Pass \\
$10\%$ & $1$ & $48$ & $56$ & $50$ & Fail: good below both other arms \\
$10\%$ & $2$ & $63$ & $48$ & $53$ & Fail: bad below next-token \\
$100\%$ & $0$ & $245$ & $120$ & $115$ & Pass \\
$100\%$ & $1$ & $241$ & $131$ & $128$ & Pass \\
$100\%$ & $2$ & $236$ & $124$ & $129$ & Fail: bad below next-token \\
\bottomrule
\end{tabularx}
\par\smallskip\begin{minipage}{\textwidth}
No scored base run is excluded for collapse.
The failed unscored export and its single scored retry are disclosed separately.
The base cohort fails the joint rule, which requires both ordering and mean-gap criteria; the qualifications in Section~\ref{app:c2-p5} apply.
\end{minipage}
\end{table}

\begin{table}[!t]
\centering
\caption{All three added triples pass strict ordering, while the all-seed criterion and the joint rule still fail.
Backbone R@1 is an exact hit count out of $1{,}000$ per run on the reused Flickr gallery, with fixed DINOv2 features and paired validation calibration.
All added fraction/seed triples are shown.}
\label{tab:c2-p5-75-triples}
\setlength{\tabcolsep}{14pt}
\begin{tabular}{crrrc}
\toprule
Seed & Good & Bad & Next-token & Strict order \\
\midrule
$0$ & $224$ & $126$ & $109$ & Pass \\
$1$ & $217$ & $129$ & $95$ & Pass \\
$2$ & $221$ & $132$ & $98$ & Pass \\
\bottomrule
\end{tabular}
\par\smallskip
All nine added runs are complete, with no collapse flags or outcome exclusion.
The base and added-cohort qualifications in Section~\ref{app:c2-p5} apply.
\end{table}
\begin{table}[!t]
\centering
\caption{The five seed-mean gaps increase, but this does not establish every-seed growth or joint success.
Arm totals and gap numerators use denominator $3{,}000$: three seeds on the same reused $1{,}000$-image Flickr gallery, not independent galleries.
Fixed DINOv2 features and known paired validation calibration are retained.
The four base fractions retain their original values.}
\label{tab:c2-p5-five-gaps}
\begin{tabular}{clrrrr}
\toprule
Fraction & Cohort & Good total & Bad total & Next-token total & Gap numerator \\
\midrule
$10\%$ & Base cohort & $187$ & $155$ & $152$ & $32$ \\
$25\%$ & Earlier baseline & $347$ & $290$ & $198$ & $57$ \\
$50\%$ & Earlier baseline & $531$ & $365$ & $299$ & $166$ \\
$75\%$ & Added cohort & $662$ & $387$ & $302$ & $275$ \\
$100\%$ & Base cohort & $722$ & $375$ & $372$ & $347$ \\
\bottomrule
\end{tabular}
\par\smallskip\begin{minipage}{\textwidth}
Each gap numerator is copied from the audit, not recomputed from arm totals or rounded recalls.
The strict ordering rule is evaluated on the nine new-cohort fraction/seed triples at $10/75/100\%$; the previously evaluated baselines contribute to the gap sequence.
Earlier full-data cohorts remain separate.
The qualifications in Section~\ref{app:c2-p5} include the dated reference reconciliation.
\end{minipage}
\end{table}

The $10\%$ totals meet the original forecast thresholds $348/291/198$ (registered mean recalls $.116/.097/.066$). Against the displayed $25\%$ baseline totals $347/290/198$ (Table~\ref{tab:c2-p5-five-gaps}), the good/bad declines are $160/3000$ and $135/3000$.
At $75\%$, good/bad/next-token totals $662/387/302$ meet their original inclusive bands $[600,735]/[360,426]/[294,375]$ over $3{,}000$.
The bands were informed by historical outcomes and were not refitted to the final full-data endpoint; these secondary forecasts cannot satisfy the failed joint ordering-and-gap rule.

\paragraph{Qualifications and retained failures.}
The checks verify saved aggregate outputs, sources and hashes; they do not reconstruct query ranks, fitted maps, model states or neighbour graphs.
Hash-only checkpoints, $91$ omitted auxiliary members, three absent non-runtime files and unavailable historical global-budget records limit protocol verification.
New encoders have their first final accesses on previously used images; earlier baseline outcomes informed the forecasts, and the shared gallery and three seeds do not establish population significance or a universal law.
Known pairs assist calibration; whitened retrieval is a fitted finite-sample measurement. Exposure and historical-cohort differences apply to every row.
The separately frozen 2026-11-09 addition completes the $75\%$ family, preserving the base $3/6$ ordering result and its evidence limits. Secondary projector, whitened, cosine and neighbour statistics do not satisfy the failed all-seed ordering criterion.

The failed preliminary run and unscored export attempt with its single scored retry remain in the accounting.
One scoring execution completed; a duplicate attempt was blocked before scoring. A delayed export was scored once. Recovery added no extra scoring.
The extended time allowance changed no scientific rule or per-run cap; all nine added runs are retained, with no failed added GPU allocations.
Checks verify the optional and study cost caps, while historical global-budget documentation remains incomplete and a harmless accounting-serialization discrepancy remains archived.
These are empirical recipe forecasts, not consequences of the population theorem.

\section{Negative results and failed interventions}\label{app:negative-results}
None of the tested cross-image target settings meets its prespecified replicated-gain rule. Averaging improves the prespecified retrieval endpoints but fails the secondary sequence criteria, and several training recipes collapse. These outcomes delimit the measured effects; they establish neither a population null nor a collapse mechanism.

\subsection{Caption coincidences do not identify the neural operator}\label{app:coincidence-details}
The finite calculation uses a fixed training subset of $5{,}000$ images and $25{,}000$ captions, sampled with seed $62026$, with known image groups. It uses no test caption, image pixel or trained feature. Images and their captions are sampled uniformly; caption halves $\{0,1,2\}$ and $\{3,4\}$ share images and define different empirical channels. The tokenizer truncates to $62$ WordPieces, and the exact float32 crop grid and independent nominal $.15$ masking define the view law. Raw coincidence and the homogeneous iid-view posterior are
\begin{equation}
 M_{ij}=\sum_vq_i(v)q_j(v),\qquad
 R_{ij}=\sum_v\frac{q_i(v)q_j(v)}{\sum_\ell q_\ell(v)}.
\end{equation}
Their different weighting produces different geometries. Neither operator identifies the heterogeneous two-global/six-local neural objective or the geometry a finite encoder learns. The posterior $R$ is distinct from the normalized channel-image frame $R_m$ in the theory.

Exact output integration includes collisions beyond Hamming distance two; truncating there alone misses material mass. Tree pruning below posterior coefficient $10^{-14}$ has explicit real-arithmetic omission bounds. Maximum omitted posterior row masses are $5.30\times10^{-14}$, $1.20\times10^{-12}$ and $8.21\times10^{-13}$ for local, global and whole views. Completing missing posterior mass on the diagonal changes the operator by at most twice its maximum omitted row mass. Float64 checks are separate: toy enumeration agrees to $2.3\times10^{-16}$ and production pre-completion row-sum discrepancies reach about $4.6\times10^{-12}$. Using the effective float32 mask rate $2516583/16777216$ instead of $.15$ changes collision probabilities by less than $3.0\times10^{-7}$ relatively.

Raw $M$ loses its diagonal, uses its largest component and degree normalization, and its nonstationary functions are centered and orthonormalized under uniform image measure; $R$ keeps its diagonal and uniform stationary law. The lexical Jaccard comparison uses the same IDs. A boundary is interpreted only when its gap exceeds ten times the sum of omission bound, solver residual and $10^{-10}$ allowance. Unresolved global-unmasked and whole-caption-posterior boundaries remain uninterpreted; the whole unmasked component is too small. Single permutation draws are controls, not significance tests.

Short generic strings dominate local collision mass. Masked-local raw lexical top-ten agreement is $.216$, versus $.001$ for one permutation and $.145$ between caption halves. Posterior lexical and permutation agreements both round to $.002$; ten images carry $99.5391\%$ of posterior top-ten leverage, versus $2.7344\%$ for the raw operator. Leverage is normalized to sum to one. These measurements establish neither rare-string causation nor semantic recovery. The detailed finite-law proof and metric review remained outstanding in the source calculation; toy agreement does not replace that review. Full finite sums, exact strings and certified-error tables are retained in the technical report and CSV inventory.

\subsection{Cross-image text-similarity targets}\label{app:intervention-protocol}
For $B$ images, $V$ projected views of width $D$, projected view $z_{iv}$ and the live mean $t_j$ of image $j$'s first two global views, the tested loss is
\begin{align}
 L_{\rm inv}(\varepsilon)={}&(1-\varepsilon)L_{\rm inv}(0)\notag\\
 &+\frac{\varepsilon}{BVD}\sum_{i,v}\sum_{j\ne i}K_B(i,j)\norm{z_{iv}-t_j}^2.
\end{align}
Targets and their squared norms have live gradients; replacing the expectation by squared error to the mean target omits variance and changes gradients. SIGReg and its weight remain fixed. The expansion needs no extra encoder forward. At zero mixture weight, saved CPU checks and $20$ full-model steps gave bitwise equality of losses, gradients and parameters, without a general numerical guarantee.

The kernels are uniform off-diagonal, content-word Jaccard plus $10^{-3}$, and frozen unsupervised SimCSE with affinity $\exp(5\cos)$. The latter uses evaluation-mode pre-MLP CLS, normalized caption descriptors averaged over five captions, then renormalized; it supplies externally pretrained text structure, not semantic ground truth or a decontamination guarantee. Its tokenizer and the alphabetic-run Jaccard tokenizer differ from the coincidence tokenizer. Positive affinities are symmetrically scaled to zero-diagonal doubly stochastic weights in float64, with nonnegativity, symmetry and marginals checked after transport to float32 and row residual at most $10^{-7}$; no row-only fallback is used. The treatment batch has $256$ images, avoiding the forced-uniform three-image case.

The original $21$ runs comprise a shared baseline and each of three kernels at $\varepsilon\in\{.1,.3\}$ for seeds $0,1,2$, with $200$ epochs, $22{,}600$ updates, batch $256$, learning rate $5\times10^{-4}$ and SIGReg weight $.02$. Initialization is seeded before construction; domain-separated randomness preserves matched ordered batches, views and dropout streams within each seed, verified by stream and token-count records. Constructor hashes were not captured in the original grid; cross-seed hardware and reference identities differ, and geometry is post hoc. The final checkpoint rule and one planned final backbone score per run are fixed. A single exposed epoch is a union of disjoint batch blocks, not a full-dataset neighbour graph.

The prespecified baseline screen requires at least $.01$ R@1 gain with nonnegative wR@1 change in every original seed; semantic-minus-uniform contrasts at matched weight are also retained. Falsifiers include random targets matching a semantic gain, raw-only gains with degraded whitening/rank, and proxy agreement without image-alignment improvement. No semantic setting passes the all-three-seed baseline rule. Individual Jaccard gains at $.1$ seed $1$ and $.3$ seed $2$ have negative whitened changes against uniform. Winning against a collapsed control does not establish a baseline gain or random equivalence.

The seed-$3,4$ extensions omit uniform $.3$ after earlier collapse evidence and never decide the original rule. Eight extension runs lack captured initialization hashes. Across the $33$ runs, the $28$ non-baselines contain $6/13$ collapses at $.3$ and $3/15$ at $.1$; those adaptive denominators are descriptive. The original grid cost is $29.627465$ acquisition-to-exit GPU-hours, plus $.0598887$ earlier preparation after a timing probe stopped before full training; it remains distinct from extension costs. All stopped attempts, failed outcomes and signed contrasts are archived.

\subsection{Image-descriptor target study}\label{app:c2-p3}
The DINOv2 image-descriptor target uses training-image descriptors supplied with known image identities; it is a ground-truth-assisted intervention, not an upper bound. Baseline, uniform and descriptor targets have matching initial-parameter hashes and per-epoch streams for three seeds. Mixture weights are $.050,.100$, with a permuted-descriptor control only at $.050$. The completed comparison contains $18$ runs, each with its first planned final backbone access on the reused $1{,}000$-query Flickr gallery and paired validation calibration; this does not mean the images were previously unseen.

The replicated-retrieval-gain criterion requires at least ten extra raw hits and nonnegative whitened change against the same-seed baseline, plus strictly positive raw and nonnegative whitened change against uniform, in every seed. The criterion is not met: $0/3$ seeds pass at $.050$ and $1/3$ at $.100$. Geometry specificity requires the corresponding gain over permuted descriptors; the criterion is not met ($2/3$). The two large gains coincide with collapsed controls; the third comparison gains four raw hits but loses two whitened hits. The complete signed primary contrasts are retained below.
\begin{table}[!t]
\centering
\caption{DINOv2-derived target mixing fails the replicated-gain and geometry-specificity criteria.
Signed raw/whitened hit changes among $1{,}000$ queries; all six image-descriptor target runs are retained.
The two large permuted-control contrasts coincide with collapsed controls.
Targets receive image descriptors and known identities; this ground-truth assistance does not define an upper bound.}
\label{tab:c2-p3-contrasts}
\begin{tabular}{ccccc}
\toprule
$\varepsilon$ & Seed & Descriptor $-$ baseline & Descriptor $-$ uniform & Descriptor $-$ permuted \\
\midrule
$0.050$ & $0$ & $-11/-1$ & $+237/+95$ & $+233/+95$ \\
$0.050$ & $1$ & $-14/-3$ & $+8/+11$ & $+241/+113$ \\
$0.050$ & $2$ & $-1/+8$ & $+1/+12$ & $+4/-2$ \\
$0.100$ & $0$ & $-7/+7$ & $+4/-6$ & Not run \\
$0.100$ & $1$ & $+7/-17$ & $+15/+1$ & Not run \\
$0.100$ & $2$ & $+11/+3$ & $+262/+110$ & Not run \\
\bottomrule
\end{tabular}
\end{table}

No scored descriptor-target run collapses at either weight, versus one uniform collapse at each weight; the baseline has $0/3$ collapses and permuted $.050$ has $2/3$. These collapse counts are descriptive, not a stability guarantee. A training attempt and development export interrupted by another job were preserved and replaced under the recorded rules; these unscored failures are distinct from scored collapse and no other job was displaced. The self-neighbour second stage was not launched: before final scoring, its development gate failed with descriptor-minus-baseline raw changes $+4,-15,-1$ among $507$ queries, below the required $.010$ gain in every seed. The leading-block diagnostic had no binary threshold and shows no replicated improvement; fitted PCA blocks and one noise draw do not identify world eigenspaces or a confidence envelope.

An independent check recounted saved ranks and contrasts without reloading models/features, extracting descriptors, refitting maps or recomputing every spectrum. Early descriptor reproduction read $2{,}014$ images, including $1{,}000$ test images, before validation-only restriction; its unserialized in-memory tensor was forbidden for fitting, scoring or selection. Later $1{,}014$-row reproduction records zero test reads. Reproduction tolerance was adopted after measurement, retaining the fixed evaluation reference. Retry records verify failure preservation before replacement, without establishing clearance of every early launch. The exact early access-request version is absent; frozen development rows and later authorization records establish the pre-score gate. Mixed-precision snapshots and FP32 exports differ in collapse-threshold behavior for unresolved reasons. Cross-objective loss departures do not timestamp collapse; finite records cannot exclude unrecorded activity. This finite negative permits smaller effects or other kernels.

\subsection{Failed averaging and fitted-width endpoints}
The original $507/507$ development analysis found no nonincreasing $k=128$ MSE sequence among $25$ encoders over $n=1,2,3,5$. The later $k=32$ development choice was exploratory; its success does not replace that failure. The extension specified $k=32$ before its additional outcomes. At $k=128$, expanding calibration from $507$ to $1{,}014$ images reduces clipping in $30/30$ encoders (requires $25$), but only $14/30$ MSE sequences are nonincreasing (requires $15$): the calibration-expansion/sequence criterion is not met. At text width $32$, all $30/30$ image-width endpoints improve from $32$ to $128$, but only $18/30$ sequences over $32,64,128$ are nonincreasing (requires $25$): the width-sequence criterion is not met, leaving endpoint improvement with a failed sequence criterion. Prespecified tolerances govern these sequence comparisons. They concern fitted-map errors, not the information floor or recovery from training collapse.
\begin{table}[!t]
\centering
\caption{Endpoint improvements coexist with failed sequence criteria.
Second planned access (extension), frozen features and paired validation calibration; the qualifications in Section K.3 apply to all rows.
Sequence comparisons use the prespecified numerical tolerance, not a population guarantee.
The outcomes were independently checked against the prespecified rules.}
\label{tab:c1-averaging-grades}
\begin{tabularx}{\textwidth}{@{}>{\raggedright\arraybackslash}p{3.2cm}>{\raggedright\arraybackslash}p{3.4cm}>{\raggedright\arraybackslash}X@{}}
\toprule
Criterion & Outcome & Deciding evidence and rule \\
\midrule
Whitened residual endpoint & Criterion met & $k=32$ whitened MSE: $n=5$ improves over $n=1$ in $30/30$ encoders. \\
Caption-to-image retrieval gain & Criterion met & $k=32$ R@1 improves in $30/30$; arm gains \mbox{$+.063/+.057/+.054$}. \\
Raw prototype-gallery gain & Criterion met & Beats the mean of five singleton galleries in $30/30$; arm gains \mbox{$+.145/+.131/+.107$}. \\
Shuffled-caption control & Criterion met & Arm hit-sums are strictly negative in both primary geometries. \\
Calibration expansion and sequences & Criterion not met & Fewer $k=128$ clipped eigenvalues in $30/30$ (requires $25$), but nonincreasing MSE sequences in only $14/30$ (requires $15$). \\
Width endpoint improvement & Criterion met & At text width $32$, image width $128$ improves MSE over width $32$ in $30/30$. \\
Width-sequence monotonicity & Criterion not met & Only $18/30$ MSE sequences are nonincreasing over image widths $32,64,128$ (requires $25$). \\
Combined width criteria & Endpoint improvement; failed sequence criterion & Both width criteria are required for success; endpoint improvement alone requires at least $27/30$ improving endpoints. \\
\bottomrule
\end{tabularx}
\end{table}

\subsection{Collapse counts and all-run reliability}\label{app:c1-collapse}
The fresh COCO cohort uses a frozen flag: centered calibration RMS divided by total RMS below $10^{-5}$ in each available feature space, on FP32 evaluation-mode caption-$0$ outputs analyzed in float64. Relative rank can remain high at rounding-scale variation; collapse is a feature-scale observation. Every endpoint remains in the all-run development record. No collapse caused stopping, retry, replacement or checkpoint selection.

Fresh COCO seeds $13$--$18$ give good/bad/next-token collapse counts $3/6,0/6,0/6$; next-token has no projector. Good collapses at $14,15,18$, in both backbone and projector. The initial COCO cohort contributes $2/3$ and the replication cohort $1/3$ good-view failures; the pooled count is within the report's descriptive two-to-four expectation, not a calibrated test. The all-run development COCO R@1 means are $.079/.086/.083$. Good survivors have mean $.157$ COCO and $.233$ Flickr with $n=3$; competitors have $n=6$, means $.086/.083$ COCO and $.130/.117$ Flickr. These unequal survivor populations are not matched-seed means and do not establish unconditional good-view superiority. The matched survivors are listed separately in Section~\ref{app:s1-coco-matched}. Means and half-ranges are descriptive; a single survivor has zero half-range by definition.

Historical controls stay separate. The original stretched-schedule grid has $9/9$ failures across COCO subset, full COCO and original Flickr; the full-COCO cell reuses earlier runs and the cells reuse three initial states. A selected cross-host repeat makes the total $10/10$, with repeated snapshots counted once. The original short-schedule COCO grid has $2/6$ failures; full COCO alone has $1/3$, then $2/5$ after two repeats selected from known survivors, with $1/2$ repeat failures. The broader selected/reused short-schedule record is $4/8$, distinct from the fresh cohort. These proportions are not population failure probabilities or evidence of general hardware invariance. Horizons and scored endpoints differ, hardware and execution vary, and no unique schedule or hardware cause is identified.

The two-view good-text control has $2/3$ collapses; only its surviving seed-$2$ good/bad pair has matched full initialization. All eight tested width-$1{,}024$ models collapse: three original good, three bad, and two later construction-seeded good runs. Those cohorts differ in initialization, hardware and numerical inference paths and must not be pooled as controlled replications. Default-recipe Flickr has $0/10$ historical good-view failures but nominal-only construction. The image-side and data-coverage studies' saved-point absence of collapse does not establish transient stability or contradict the different longer text-training conditions.

A training-loss departure is a different event: ten consecutive logged samples after update $2{,}000$ exceeding a declared same-arm historical Flickr comparator by more than $.35$. Every fresh next-token run has such a departure and a noncollapsed final backbone. Different corpora, construction policies and hardware prevent interpreting these departures as collapse onset. All failures and their individual scores remain in the technical report and CSVs.

\section{COCO reliability and display conventions}\label{app:cfinal-coco}\label{app:cfinal-a4}
The single sealed COCO evaluation uses $2{,}500$ paired validation fits and $5{,}000$ test queries. Its nine COCO-trained encoders are development survivors $13,16,17$ in each arm; the other three seeds have no test result in any arm. The separate nine-encoder Flickr transfer cohort (seeds $0$--$2$, distinct from the thirty text encoders in the image-side study) has sealed-test backbone R@1 means $.0594/.0374/.0338$ (good/bad/next-token). Every test comparison conditions on this roster; six-seed all-run and unequal-survivor results are development-only.

Independent sealed-test reconstruction reproduces all raw/whitened ranks and $120$ recall hit counts across $30$ feature-space rows. Valid alternative $10$-NN choices change $24/30$ rows by at most $6/50{,}000=.00012$; the prespecified saved sets and intersections reproduce exactly, with no post-test policy change. Evaluation follows a dated amendment advancing access from November 12. Prior development/Flickr reuse, known pairing, unassessed pretraining/perceptual overlap and hardware/exposure differences preclude treating the corpus as wholly unseen.

COCO-trained backbones retain strict good $>$ bad $>$ next-token in $2/3$ test seeds for R@1, $1/3$ for R@5, and $3/3$ for mutual $10$-NN, wR@1, wR@5 and cosine. Good leads both competitors in every seed on all six metrics. The failing R@1 seed changes from $13$ (development) to $16$ (test). All three test values fall below development's $.130$ good-survivor threshold, which is not reassessed on this different gallery. Lower test recall is observed, not implied by gallery size with different queries.

Separate development reconstruction reproduces $60$ replication geometry rows, $30$ saved score rows, nine endpoints, $27$ loss comparisons and six-per-arm arithmetic. Independent of the original NumPy reconstruction, its manuscript comparison used an earlier snapshot; neither is a proof or causal analysis.

Four secondary Flickr-projector recalls change under refitting (Table~\ref{tab:cfinal-a4-refits}); primary COCO backbone ranks and all backbone recall/neighbour values reproduce. Centering $507$ pairs gives rank at most $506$ for a $512$-wide projector, leaving map completion unidentified; fitted maps are unavailable. The CPU refit used Torch $2.15.0$ versus saved \texttt{2.11.0+cu128}. Cosine/rank changes suggest numerical sensitivity, without identifying its cause; saved scores remain the evidence.
\begin{table}[!t]
\centering
\setlength{\tabcolsep}{12pt}
\caption{Four secondary Flickr-projector recall cells change under independent development reconstruction; the original saved scores remain the evidence.
Entries are exact hit counts out of $507$, and changes are refit minus saved.
Primary COCO backbone ranks and all backbone recall/shared-neighbor fractions reproduce; the refit does not isolate a unique numerical cause.
}
\label{tab:cfinal-a4-refits}
\begin{tabular}{llrrr}
\toprule
Arm / seed & Metric & Saved & Refit & Change \\
\midrule
Good / $16$ & wR@1 & $44$ & $41$ & $-3$ \\
Good / $16$ & wR@5 & $130$ & $131$ & $+1$ \\
Bad / $16$ & R@5 & $169$ & $170$ & $+1$ \\
Bad / $16$ & wR@5 & $77$ & $76$ & $-1$ \\
\bottomrule
\end{tabular}
\end{table}

The same reconstruction verifies $120$ clipping-spectrum/count rows and $30/30$ decreases when width-$128$ calibration expands from $507$ to $1{,}014$ images. The calibration-expansion/sequence criterion fails: clipping alone succeeds, while $14/30$ nonincreasing MSE sequences fall below $15$. Data-coverage all-seed ordering and its joint criterion fail, while the increasing-mean-gap criterion is met; Section K.5 retains three ordering counterexamples.

Displays use decimal half-up to three decimals unless another precision is stated (sealed-test supplement recalls use four decimals, the synthetic endpoint table uses four, the observability-proxy table keeps the precision shown; exact counts are unchanged): raw good-view $n=1$, $0.2495\to.250$; whitened width-$32$ next-token $n=5$, $0.1015\to.102$. Gains use unrounded prespecified comparators; coordinates, hits, denominators and criterion outcomes are unchanged. The initial COCO cohort's all-run Flickr mean $0.08349770$ rounds to $.083$, not $.084$ via $0.08350$. Source versions remain archived; the later $H$-spectrum correction leaves original averaging metadata unchanged.

\section{Antecedent comparison}\label{app:related-context}
Table~\ref{tab:classical} records the saved primary-source comparisons. The information floor, conditional-expectation operators, variational principles and perturbation tools are classical. Scope differences do not establish novelty; this table is a bounded comparison, not an exhaustive priority certificate.
\begin{table}[!t]
\centering\footnotesize
\caption{What is classical. Locators refer to the versions inspected in the saved source review. Scope differences do not establish novelty.}
\label{tab:classical}
\begin{tabularx}{\textwidth}{>{\raggedright\arraybackslash}p{.20\textwidth}>{\raggedright\arraybackslash}p{.32\textwidth}>{\raggedright\arraybackslash}X}
\toprule
Ingredient & Antecedent and locator & Use and remaining scope here\\\midrule
Spectral squared-loss solution & Graph Dirichlet energy~\cite{belkin2003}; spectral contrastive factorization~\cite[Sec.~3.2, Lemma~3.2]{haochen2021}; spectral SSL~\cite{balestriero2022} & Hard whitening yields a trace problem; finite quadratic penalties rescale eigenfunctions. SIGReg uniqueness does not follow.\\
Conditional-expectation channels & Maximal correlation~\cite{renyi1959}; principal inertia components~\cite[Secs.~2.2--2.3]{calmon2017}; augmentation operators~\cite{johnson2023} & $ATA^*$ is conditional-expectation composition. Observability and information attenuation are established tools.\\
Whitened information floor & Huang et al., arXiv version from 2019, Proposition 5~\cite{huang2019}; Procrustes and canonical-correlation geometry & Dominant dependence singular functions minimize whitened paired MSE. Independent within-modality training imposes an additional selection constraint.\\
Compression and subspace error & Rayleigh--Ritz and Ky Fan equality; Davis--Kahan~\cite{davis1970}; Yu et al., Theorem 2~\cite{yu2015} & The application here uses a normalized channel image and a channel-specific gap/residual bound, rather than a new perturbation principle.\\
Nearly observable modes & Projected-generator approximation, N\"uske et al., Proposition 2 and Section 6.4~\cite{nueske2021}; v1, Appendix A.4~\cite{v1} & The finite stochastic-channel condition also propagates error relative to a reference and to the channel floor. Exact priority for this combined statement remains open.\\
Common deterministic functions & G\'acs--K\"orner common-variable support components~\cite{gacs1973} & Centered common dimension is the component count minus one; it is not an entropy.\\
Repeated observations & Total covariance, variance components and inverse covariance order & Fixed-feature averaging monotonicity is a short population consequence; conditional iid, fixed transforms and the scoring estimand matter.\\
Unpaired rotation ambiguity & Stabilizer/coset characterization; v1 population-moment limitation~\cite{v1}; paired-anchor translation~\cite{maiorca2023,moschella2023} & Whitening alone does not identify a map. Known pairing in diagnostics remains additional information.\\
Independent learned predictors & Wu--No\'e, Section 2.2 (VAMP variational principle) and Appendix I~\cite{wu2020}; VAMPnets~\cite{mardt2018}; Koopman regression~\cite{kostic2022,kostic2023} & Regression elimination and leading singular functions are prior work. Tied compression needs invariance, and moving targets require a dynamics analysis.\\
Action and nonlinear identification & Controlled-world models~\cite{zhang2026}; Gaussian-world identification~\cite{klindt2026}; invariant/variant blocks~\cite{splitjepa2026} & Stronger distributional, excitation or paired-structure assumptions can identify representations. The finite changing-code nonattainment example has no established priority.\\
Same-state degeneracy and model bias & Disjoint augmentations~\cite[Sec.~4.1]{saunshi2022}; augmentation/model operator~\cite[Secs.~3.1--3.3]{cabannes2023} & Identity shifts preserve eigenvectors. The finite permutation obstruction and caption-specific calculations are local consequences, not new general spectral principles.\\
Metric and null controls & Representation-shape metrics~\cite{williams2021}; similarity limitations~\cite{kornblith2019}; permutation calibration~\cite{groger2026}; expanded-gallery evaluation~\cite{koepke2026} & Frozen fits, procedure-matched nulls, rank checks and explicit gallery roles constrain interpretation. They do not certify a common world operator.\\
\bottomrule
\end{tabularx}
\end{table}

\FloatBarrier
\section{Novelty falsifiers and antecedent audit}
\label{sec:novelty-falsifiers}
The attribution is based on a bounded audit of 28 primary works inspected on 2026-11-08 and a statement-level comparison of 47 works on 2026-11-10 (26 newly inspected), using the versions and statement locators recorded in those audits.
The unrestricted whitened-feature optimum is classical~\cite[Prop.~5]{huang2019}, with the principal-inertia interpretation of Calmon et al.~\cite[Thm.~1]{calmon2017}; projected dynamics, Rayleigh--Ritz compression and spectral perturbation supply the stability tools~\cite{nueske2021,knyazev2010,yu2015}.
The following falsifiers specify what would change attribution of the current claims; v1 denotes Balestriero and LeCun's inspected preprint~\cite{v1}.
\begin{enumerate}
\item Attribution of the residual implication would change if an earlier result, including an equivalent compressed-operator formulation, showed that a one-channel Blackwell refinement revealing a nonzero training residual forces every independently optimized fixed-width spectral representation away from an exactly agreeing fixed target, with world law and objective fixed and both information floors zero. The qualitative implication, the coverage of cutoff ties and the explicit residual/diameter bound are compared separately; an earlier example changes attribution of that example even without the general theorem.
\item Earlier fixed-world refinement examples would establish priority for the corresponding examples even without proving that theorem, including any claimed width-repair variant.
\item Novelty of the combined selection-and-alignment bound would fail if an earlier result already supplies the normalized channel image, the stated observability/residual separation and the floor-relative two-channel conclusion; the PSD gap scale and perturbation principle themselves are already consequences of prior theory.
\item A broad novelty claim is already defeated by v1's state/nuisance gap criterion and established identity-shift spectral algebra; only priority of the particular corrective examples remains to be checked.
\end{enumerate}
The statement-level comparison found partial overlap: the spectral-spread commutator inequality~\cite[Thm.~3.1]{massey2021spread} supplies the matrix estimate $s^2\geq h^2/D^2$ without an eigengap, and comparison-of-experiments results show that a Blackwell refinement can raise a fixed rule's risk while the Bayes risk does not~\cite[Prop.~2]{iqbal2026designing}; an empirical study reports lower linear-CKA similarity to a fixed reference as unlabeled training data grow~\cite{chung2021similarity}. No inspected source states the combined channel implication; priority remains open. A verified antecedent changes the attribution rather than the result.

\section{Synthetic refinement study}\label{app:n1-design}
\paragraph{Registered design.}
The protocol, registered on 2026-11-10, tests the population mechanism under optimization and finite samples.
In $W_a$ (Supplement E), the two-bit world eigenvalues are $.55,.35$, target reliabilities are $(.1,.9)$ and source reliabilities are $(t,.9)$ for $t\in\{.1,.3,.5,.6,.65,.7,.75,.8,.9\}$.
The width-one population loss switches from $.38$ to $2$ at $t_c=.9\sqrt{.35/.55}\simeq.718$, with floor $.38$ throughout.
In $W_b$, the residual-revelation witness, the world matrix is $M=\left(\begin{smallmatrix}.3&.1\\.1&.1\end{smallmatrix}\right)$; target and source observe $a$ exactly, while source reliability for $b$ is $\rho\in\{0,.25,.5,.75,1\}$.
The floor stays zero; the endpoint population loss is $2-2\cos(\pi/8)\simeq.15224$.
Both channels add six independent nuisance bits per observation.
The multilayer perceptron (MLP: $8$--$64$--$64$--$k$, GELU) and small transformer (two layers, width $32$, two heads, classification-token pooling) train separately per modality, without eigenfunction targets or cross-modal alignment loss.
Adam uses learning rate $10^{-3}$, batch $1{,}024$, $3{,}000$ steps and seeds $0$--$4$.
The fresh-sample regime draws new pairs each step; the fixed-data regime reuses $8{,}192$ pairs.
Each world/seed has one independent target reused along its separately trained source path.
Final checkpoints are scored on $20{,}000$ fresh paired observations; evaluation whitening and the orthogonal minimum use these same pairs, so this is not held-out retrieval.

\paragraph{Prospective objective correction.}
The registered pooled zero-phase component analysis (ZCA) whitening objective used fixed ridge $10^{-4}$.
For outputs scaled by $s$, it gives $J(s)=\sum_j s^2d_j/(s^2\lambda_j+10^{-4})$, where $d_j\geq0$: it is nondecreasing in $s$, and the constant encoder attains its global minimum zero.
This is a specification failure, retained in Table~\ref{tab:n1-cells}, not a test of the exact covariance constraint.
A dated amendment on 2026-11-10, before any corrected run, replaced it with the corrected batch-whitened objective.
Its ideal zero-jitter form is $\tr(D\Sigma^{-1})$, with pooled covariance $\Sigma$ and mean paired-difference covariance $D$; the float64 Cholesky implementation adds relative jitter $10^{-10}\tr(\Sigma)/k$, preserving scale invariance and scalar optima but not general affine invariance.
For positive-definite $\Sigma$, the ideal form is invariant under invertible linear feature maps; the finite-jitter objective can reward nearly singular wider frames.
The corrected-primary repair covariances are well conditioned (condition number at most $1.558$); evaluation is ridge-free.
No prediction or tolerance changed.
The soft objectives use paired mean squared error (MSE) plus either variance/covariance penalties (VICReg-style~\cite{vicreg2021}; weights $1,.04$) or a sliced Gaussianity penalty (SIGReg-style~\cite{lejepa2025}; weight $.02$, $64$ slices).

\paragraph{Criteria and complete outcomes.}
The six criteria are switching endpoints, switching rank/jump, analytic floor, width repair, residual endpoints/path and optimum agreement.
\emph{Switching endpoints} requires a $W_a$ mean increase $\geq1$, positive increases and endpoint losses within $.38\pm.15$ and $2\pm.30$ in at least four seeds.
\emph{Switching rank/jump} requires Spearman $\geq.8$ over the nine reliabilities and the largest jump at $.70\to.75$.
\emph{Analytic floor} checks the exact $.38$ floor; it is not a training outcome.
\emph{Width repair} requires width-two source repair within $.38\pm.20$ in at least four seeds.
\emph{Residual endpoints/path} requires $W_b$ increases $\geq.08$, low loss $<.05$ and high loss within $.152\pm.06$ in at least four seeds, Spearman $\geq.8$ and zero floors.
\emph{Optimum agreement} requires population-optimum squared correlation $\geq.9$ jointly for both modalities in at least four seeds per eligible condition; parameters within $.05$ of a tie are excluded.
Table~\ref{tab:n1-cells} retains all cells.

\begin{table}[!t]
\centering\footnotesize
\setlength{\tabcolsep}{3pt}
\caption{Complete synthetic-refinement outcomes. M: met; N: not met; I: inconclusive. Rows count scalar condition--seed pairs. Column headings follow the six criteria defined in the text; the analytic floor is a construction check. The two repeated penalty cells use 3,000 steps after the objective correction, retaining their earlier 1,500-step outcomes.}
\label{tab:n1-cells}
\begin{tabular}{@{}p{5.0cm}rrcccccc@{}}\hline
Encoder / objective / samples & Steps & Rows & \shortstack{Switching\\endpoints} & \shortstack{Rank/\\jump} & \shortstack{Analytic\\floor} & \shortstack{Width\\repair} & \shortstack{Residual\\endpoints/path} & \shortstack{Optimum\\agreement}\\\hline
MLP / fixed-ridge whitening / fresh & 3000 & 70/70 & N & N & M & N & N & N\\
Small transformer / fixed-ridge whitening / fresh & 3000 & 14/70 & I & I & M & I & I & I\\
MLP / variance--covariance penalty / fresh & 1500 & 70/70 & M & N & M & N & M & M\\
MLP / MSE plus Gaussianity penalty / fresh & 1500 & 14/70 & I & I & M & I & I & I\\
MLP / corrected batch whitening / fresh & 3000 & 70/70 & M & N & M & M & M & M\\
MLP / variance--covariance penalty / fresh & 3000 & 70/70 & M & N & M & N & M & M\\
Small transformer / corrected batch whitening / fresh & 3000 & 70/70 & M & N & M & M & M & M\\
MLP / corrected batch whitening / fixed 8,192 pairs & 3000 & 70/70 & N & M & M & N & N & N\\
MLP / MSE plus Gaussianity penalty / fresh & 3000 & 70/70 & N & M & M & N & N & N\\\hline
\end{tabular}
\end{table}

\begin{table}[!t]
\centering\footnotesize\setlength{\tabcolsep}{5pt}
\caption{Cells completed after the objective correction: five-seed endpoint means and repair mean [seed range], displayed to four decimals; the released CSV retains full precision. $W_a$: $t=.1\to.9$; $W_b$: $\rho=0\to1$. Ranges are not confidence intervals. All cells below use 3,000 steps.}
\label{tab:n1-endpoints}
\begin{tabular}{@{}p{5.3cm}rrr@{}}\hline
Encoder / objective / samples & $W_a$ low / high & $W_b$ low / high & Repair mean [range]\\\hline
MLP / corrected batch whitening / fresh & .3841 / 1.9821 & .0030 / .1675 & .3782 [.3632,.3889]\\
MLP / variance--covariance penalty / fresh & .3852 / 1.9793 & .0042 / .1716 & 1.7869 [1.4678,1.9823]\\
Small transformer / corrected batch whitening / fresh & .3813 / 1.9866 & .0000 / .1673 & .3754 [.3585,.3864]\\
MLP / corrected batch whitening / fixed 8,192 pairs & .5986 / 1.9476 & .2465 / .3528 & .5824 [.5634,.6074]\\
MLP / MSE plus Gaussianity penalty / fresh & .7555 / 1.1753 & .4579 / .5884 & .7335 [.7080,.7461]\\\hline
\end{tabular}
\end{table}

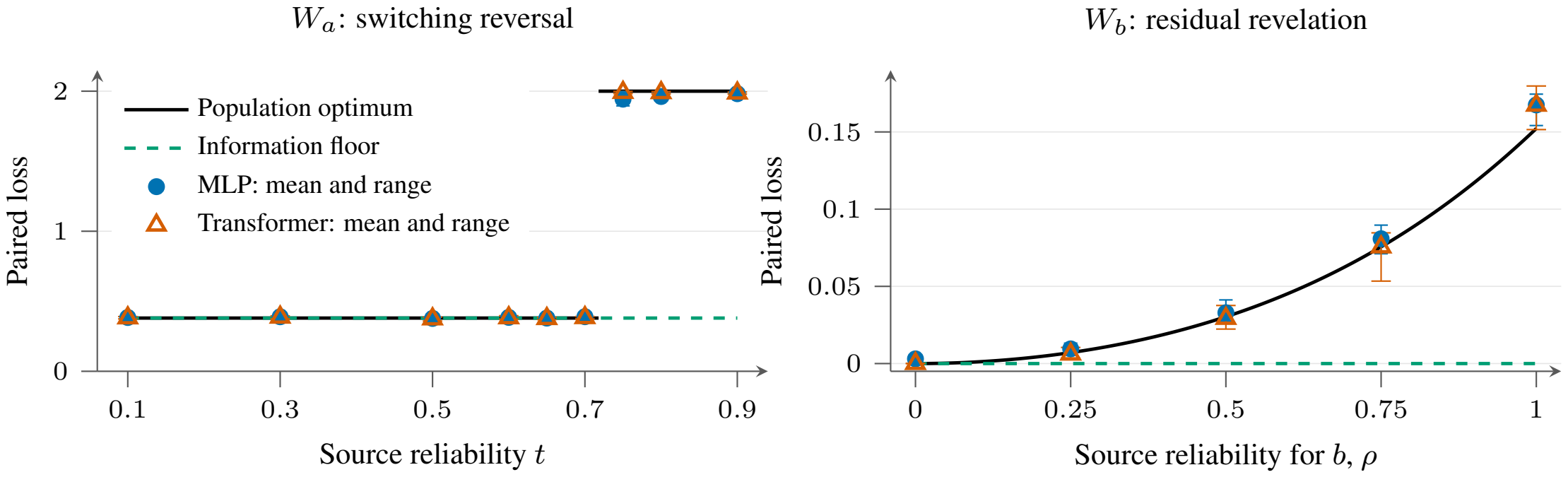
\begin{figure}[!t]
\centering
\begin{tikzpicture}
\begin{groupplot}[frontier,group style={group size=2 by 1,horizontal sep=1.15cm},
 width=.45\textwidth,height=4.4cm,clip=false,
 legend style={font=\scriptsize,draw=none,fill=white,at={(.02,.96)},anchor=north west},
 legend cell align=left]
\nextgroupplot[title={$W_a$: switching reversal},xmin=.06,xmax=.94,ymin=0,ymax=2.15,
 xlabel={Source reliability $t$},ylabel={Paired loss},xtick={.1,.3,.5,.7,.9},ytick={0,1,2}]
\addplot[black,no marks] table[col sep=comma,x=t,y=population_loss]{figures/data/n1-wa-population-low.csv};
\addlegendentry{Population optimum}
\addplot[black,no marks,forget plot] table[col sep=comma,x=t,y=population_loss]{figures/data/n1-wa-population-high.csv};
\addplot[armgreen,dashed,no marks] table[col sep=comma,x=t,y=floor]{figures/data/n1-trained-alignment.csv};
\addlegendentry{Information floor}
\addplot[armblue,only marks,mark=*,error bars/.cd,y dir=both,y explicit]
 table[col sep=comma,x=t,y=mean_loss,y error plus expr=\thisrow{max_loss}-\thisrow{mean_loss},y error minus expr=\thisrow{mean_loss}-\thisrow{min_loss}]{figures/data/n1-trained-alignment.csv};
\addlegendentry{MLP: mean and range}
\addplot[armorange,only marks,mark=triangle,mark size=2.6pt,error bars/.cd,y dir=both,y explicit]
 table[col sep=comma,x=t,y=mean_loss,y error plus expr=\thisrow{max_loss}-\thisrow{mean_loss},y error minus expr=\thisrow{mean_loss}-\thisrow{min_loss}]{figures/data/n1-transformer-wa.csv};
\addlegendentry{Transformer: mean and range}
\nextgroupplot[title={$W_b$: residual revelation},xmin=-.04,xmax=1.04,ymin=-.005,ymax=.19,
 xlabel={Source reliability for $b$, $\rho$},ylabel={Paired loss},xtick={0,.25,.5,.75,1},ytick={0,.05,.1,.15},yticklabel style={/pgf/number format/fixed}]
\addplot[black,no marks] table[col sep=comma,x=rho,y=population_loss]{figures/data/n1-wb-population.csv};
\addplot[armgreen,dashed,no marks] table[col sep=comma,x=rho,y=floor]{figures/data/n1-wb-population.csv};
\addplot[armblue,only marks,mark=*,error bars/.cd,y dir=both,y explicit]
 table[col sep=comma,x=rho,y=mean_loss,y error plus expr=\thisrow{max_loss}-\thisrow{mean_loss},y error minus expr=\thisrow{mean_loss}-\thisrow{min_loss}]{figures/data/n1-primary-wb.csv};
\addplot[armorange,only marks,mark=triangle,mark size=2.6pt,error bars/.cd,y dir=both,y explicit]
 table[col sep=comma,x=rho,y=mean_loss,y error plus expr=\thisrow{max_loss}-\thisrow{mean_loss},y error minus expr=\thisrow{mean_loss}-\thisrow{min_loss}]{figures/data/n1-transformer-wb.csv};
\end{groupplot}
\end{tikzpicture}
\caption{Corrected batch-whitened objective, five seeds per point. Bars give seed ranges, not confidence intervals. Population branches in $W_a$ stop at one-sided limits of the nonunique optimum at $t_c\simeq.718$; no line interpolates trained points across the switch. Floors stay $.38$ in $W_a$ and $0$ in $W_b$. Both architectures reproduce endpoint reversals and fail the registered $W_a$ rank criterion. Whitening and the paired orthogonal minimum use the same fresh evaluation pairs; population curves use the known channels.}
\label{fig:n1-dose}
\end{figure}

\paragraph{Measured counterpart and failed rank test.}
The corrected MLP passes both endpoint tests and repair in all five seeds (Table~\ref{tab:n1-endpoints}); minimum eligible optimum agreement is $.996544$.
The transformer repeats these verdicts, with minimum eligible agreement $.995711$.
The switching rank/jump criterion fails for both: Spearman $.783333$ and $.65$, respectively, despite the predicted largest-jump pair.
A post-run diagnostic evaluates exact population features on the same finite draws: Spearman is $.666667$ for $W_a$, also with the correct jump, and $1$ for $W_b$.
Finite evaluation fluctuations reorder losses within the population plateau, including for exact population features on the same draws ($.667$ rounded); this does not establish a gradual neural transition or change the failed rank criterion.
Figure~\ref{fig:n1-dose} shows the measured points without interpolating a trained transition.

\paragraph{Robustness and limits.}
The variance/covariance penalty reproduces scalar reversals but fails repair: its width-two outputs are nearly collinear (squared correlation $>.99996$).
Fixed-data training and the Gaussianity penalty show positive mean endpoint increases but fail the switching endpoints, width repair, residual endpoints/path and optimum-agreement criteria; neither matches the registered endpoint bands or population-optimum agreement.
The timing rule retained earlier $1{,}500$-step cells; the superseded transformer with fixed-ridge whitening and early Gaussianity-penalty cells retain one completed scalar seed each after interruption for the objective correction, with missing values unimputed.
These synthetic results concern the tested fresh-sample networks with the corrected batch-whitened objective and five seeds, not real data or scaled regularizers.
Repeated input patterns remain possible on the finite support; fresh draws are not unseen sign patterns.
Known channels, bits and population optima supply ground-truth-assisted diagnostics and curves.
Empirical loss may lie below the population floor, and near zero cross-correlation its fitted absolute correlation lowers the loss below $2$.
Ranges are not confidence intervals.
The accompanying machine-readable summary and per-seed table retain every verdict and trained value; the post-run rank diagnostic is separate.

\section{Text-channel identity codes on Flickr: a pre-registered intervention}\label{app:n2-design}
\paragraph{Question and design.}
Does adding a stable image-identity code to every caption view make independently trained text encoders encode the code and align less well with a fixed image reference?
The study was pre-registered: arms, seeds, recipe, insertion rule, caps, evaluation and five decision rules were fixed before the full experiment, and only preliminary checks preceded that freeze.
The recipe is the default good-view Flickr30k text JEPA of Section~K.1: $29{,}000$ training images, $22{,}600$ updates, batch $256$, eight caption views per image, construction-seeded initialization shared by all six arms of a seed.
Arms: no code (base); $k\in\{4,8,16\}$ identity bits, taken from a SHA-256 hash of the image identity and inserted as one ($k\le8$) or two ($k=16$) tokens directly after the classification token, displacing at most two caption-tail tokens; a fresh-random $16$-bit control redrawn for every view (RAND-16) and a constant $16$-bit control (CONST-16), both with the same insertion law.
Seeds $10$--$12$ give $18$ runs; seed $10$ ran on two H100 GPUs, seeds $11$--$12$ on four Blackwell Max-Q GPUs, every arm of a seed on one hardware type.
All measurements are development-only: the $1{,}014$ Flickr validation pairs with the frozen $507$ calibration / $507$ scoring partition; no test row was read.
Known image--caption pairs fit the centered Procrustes maps and whiteners, and known identity bits train the probes; these are ground-truth-assisted diagnostics, not deployable measurements.
The primary retrieval endpoint is coded-backbone R@1 against the fixed DINOv2 reference with the code present at evaluation (fresh validation-image codes under the same law); the registered supporting predictions concern mutual $10$-NN, whitened fixed-feature residuals at widths $8$ and $32$, a ridge linear probe for the true identity bits ($\lambda=1$, fit on calibration rows, scored on the held-out rows) and the mean loss over the last $100$ steps; evaluation with the code removed and projector features are secondary; a collapse flag marks centered feature RMS below $10^{-5}$ of the total.
Collapsed runs stay in every mean; no surviving-seed mean is formed.

\paragraph{Registered predictions and verdicts.}
All comparisons use unrounded seed means over the three seeds.
\begin{enumerate}
\item[(a)] Strict dose-response $\text{base}>k4>k8>k16$ in coded R@1, and $k16<\text{base}$ in every seed: \textbf{not met}. Means are $.301$, $.001$, $.001$ and $.003$: every coded arm has near-chance retrieval ($1/507\approx.002$), so $k4>k8$ and $k8>k16$ fail while $k16<\text{base}$ holds in $3/3$ seeds.
\item[(b)] Both controls within $\tfrac12(\text{base}-k16)$ of base: \textbf{met}. RAND-16 differs from base by $.009$ and CONST-16 by $.004$, against the allowance $.149$.
\item[(c)] Mutual $10$-NN strictly decreasing and both whitened residuals strictly increasing over base, $k4$, $k8$, $k16$: \textbf{not met}. Mutual $10$-NN decreases ($.272$, $.023$, $.022$, $.020$), but the width-$8$ residual is $12.66$ at $k4$ and $12.22$ at $k8$ (base $6.55$, $k16$ $14.05$).
\item[(d)] Probe accuracy strictly increasing $k4<k8<k16$ with $k16>.90$: \textbf{not met}. The three-seed means are $.498$, $.782$ and $.624$; the two non-collapsed $k8$ runs score $.925$ and $.926$, and $k16$ spans $.607$--$.638$.
\item[(e)] Final loss strictly decreasing over the dose: \textbf{not met}. Mean last-$100$ losses are $.79$ (base), $1.24$ ($k4$), $.51$ ($k8$) and $.17$ ($k16$); the runs flagged as collapsed have final-$100$ losses of $1.20$--$1.27$.
\end{enumerate}
The primary falsifier (a) fails and the control rule (b) holds, so the pre-registered mechanism prediction is not supported as stated, while the controls support a specific role for cross-view-stable, image-varying codes under this recipe.

\paragraph{What the controls show.}
The controls retain substantial retrieval: coded means $.293$ and $.297$ versus base $.301$, and no-code means $.268$ and $.267$. Identity-coded arm means are $.001$--$.003$ with codes and $.002$--$.006$ without (individual no-code scores reach $.010$): very low values near the random-ranking scale ($1/507\approx.002$), without an equivalence-to-chance test.
The two-token random and constant controls retain substantial retrieval whereas the matched stable identity-coded arm does not; this implicates image-varying information stable across text views rather than generic two-token insertion in this recipe, and the one-token arms lack length-matched controls.
Retrieval is already very low at four bits, the smallest nonzero dose tested in N2; the separately registered follow-up of Section~\ref{app:n2b-followup} finds the same at one and two bits and tests a garbled identity channel.

\paragraph{Collapse, loss and probes.}
All three $k4$ runs and one of three $k8$ runs meet the registered near-collapse criterion (centered/total RMS below $10^{-5}$; final losses $1.20$--$1.27$; retrieval and probe near chance).
The non-collapsed $k8$ and $k16$ runs reach losses of $.16$--$.17$, far below the base recipe's $.79$, while their retrieval stays very low and their features predict the identity bits well above chance ($.925$ and $.926$ for $k8$; $.607$--$.638$ for $k16$); the arm-mean probes for base and both controls remain about $.50$.
These runs combine low final training loss, above-chance identity-bit decoding and very low image-reference retrieval; under the frozen $507$-row ridge probe, $k16$ gives lower bit accuracy than the two non-collapsed $k8$ runs, which establishes neither optimality nor the absence of other decoders.
Near-collapse and non-collapsed code-predictive features are different outcomes; both come with low retrieval under the registered alignment map, which does not establish the absence of caption semantics from the features.

\paragraph{Limits.}
Three seeds per arm on one recipe and one dataset establish no significance and no training recommendation.
The hash codes are deterministic functions of the image identity and are not shown to be statistically independent of caption content; the finite-length insertion, which displaces caption-tail tokens, is not a strict Blackwell refinement of the caption channel, so the intervention does not instantiate the hypotheses of Theorem~3.1 and does not estimate an information floor.
Paired calibration and identity-bit probes use ground truth.
Cost: $24.8$ GPU-hours including preliminary checks, within the $60$ GPU-hour cap; every run completed its $22{,}600$ updates; no retry.
Table~\ref{tab:n2-runs} lists every run.

\begin{table}[!t]
\centering
\caption{Every run of the caption-code intervention (development rows; coded backbone features unless stated). Collapse: centered feature RMS below $10^{-5}$ of the total; loss: mean of the last $100$ training steps; R@1, R@5, mutual $10$-NN and whitened R@1 (wR@1) with the code present; no-code R@1 with the code removed at evaluation; residual: whitened fixed-feature residual at width $8$; probe: held-out linear accuracy on the true identity bits (chance $.5$). Seed $10$ ran on H100 hardware, seeds $11$--$12$ on Blackwell Max-Q.}
\label{tab:n2-runs}
\small
\setlength{\tabcolsep}{4pt}
\begin{tabular}{@{}llcccccccccc@{}}
\toprule
Arm & Seed & Collapsed & Loss & R@1 & R@5 & 10-NN & wR@1 & No-code R@1 & Residual & Probe \\
\midrule
Base (no code) & 10 & no & $.808$ & $.290$ & $.659$ & $.275$ & $.134$ & $.290$ & $6.56$ & $.499$ \\
Base (no code) & 11 & no & $.787$ & $.302$ & $.621$ & $.273$ & $.108$ & $.302$ & $6.65$ & $.500$ \\
Base (no code) & 12 & no & $.788$ & $.312$ & $.623$ & $.268$ & $.103$ & $.312$ & $6.43$ & $.498$ \\
4 identity bits & 10 & yes & $1.233$ & $.000$ & $.012$ & $.026$ & $.000$ & $.004$ & $12.46$ & $.494$ \\
4 identity bits & 11 & yes & $1.266$ & $.000$ & $.014$ & $.021$ & $.000$ & $.002$ & $12.76$ & $.504$ \\
4 identity bits & 12 & yes & $1.233$ & $.002$ & $.016$ & $.023$ & $.000$ & $.006$ & $12.75$ & $.496$ \\
8 identity bits & 10 & yes & $1.201$ & $.002$ & $.010$ & $.024$ & $.002$ & $.000$ & $14.41$ & $.496$ \\
8 identity bits & 11 & no & $.163$ & $.000$ & $.006$ & $.021$ & $.002$ & $.002$ & $11.08$ & $.925$ \\
8 identity bits & 12 & no & $.165$ & $.000$ & $.006$ & $.021$ & $.000$ & $.004$ & $11.18$ & $.926$ \\
16 identity bits & 10 & no & $.171$ & $.002$ & $.010$ & $.020$ & $.004$ & $.004$ & $14.00$ & $.607$ \\
16 identity bits & 11 & no & $.171$ & $.002$ & $.008$ & $.019$ & $.002$ & $.010$ & $14.04$ & $.638$ \\
16 identity bits & 12 & no & $.160$ & $.004$ & $.012$ & $.020$ & $.000$ & $.004$ & $14.13$ & $.626$ \\
Random 16 bits & 10 & no & $.789$ & $.302$ & $.615$ & $.274$ & $.126$ & $.274$ & $6.78$ & $.492$ \\
Random 16 bits & 11 & no & $.788$ & $.280$ & $.615$ & $.269$ & $.120$ & $.264$ & $6.40$ & $.500$ \\
Random 16 bits & 12 & no & $.788$ & $.296$ & $.621$ & $.276$ & $.097$ & $.266$ & $6.35$ & $.505$ \\
Constant 16 bits & 10 & no & $.789$ & $.298$ & $.615$ & $.275$ & $.112$ & $.270$ & $6.67$ & $.497$ \\
Constant 16 bits & 11 & no & $.790$ & $.316$ & $.596$ & $.267$ & $.112$ & $.272$ & $6.28$ & $.508$ \\
Constant 16 bits & 12 & no & $.796$ & $.278$ & $.647$ & $.276$ & $.095$ & $.258$ & $6.81$ & $.505$ \\
\bottomrule
\end{tabular}
\end{table}

\subsection{Follow-up: one- and two-bit codes and a garbled identity channel}\label{app:n2b-followup}
A second pre-registered study, with predictions fixed before its preliminary checks, adds twelve new runs: one- and two-bit identity codes at full reliability ($k1$, $k2$; one token) and two garbled sixteen-bit arms in which each identity bit is flipped independently with probability $q=.25$ or $q=.40$ before insertion, fresh for every view, so that $k16$ ($q=0$) and RAND-16 ($q=.5$) are the endpoints of a reliability axis $1-q$.
The eighteen N2 runs are reused as shared cells (same recipe, seeds, initialization law and scoring); the follow-up was designed knowing the N2 endpoints, so the shared cells are not a fresh confirmatory replication.
Seed $10$ ran on the two H100 GPUs, seeds $11$--$12$ on the four Blackwell Max-Q GPUs; all measurements use the same $507/507$ development partition; no test row was read.

\paragraph{Registered rules and verdicts.}
All comparisons use unrounded three-seed means; collapsed runs stay in every mean.
\begin{enumerate}
\item[(1)] Low-bit cliff in coded R@1 ($\text{base}-k1\geq.05$, $k1-k2\geq.05$, $k1\in[.05,.25]$, every $k2$ run at or below $.01$, and the $k2$, $k4$, $k8$, $k16$ means all at or below $.01$ with maximum pairwise gap at most $.01$): \textbf{not met}. Means are $.301$ (base), $.001$ ($k1$) and $.007$ ($k2$); $\text{base}-k1=.300$ passes, $k1-k2=-.005$ and the $k1$ range fail, every $k2$ run is at or below $.01$, and the tied group meets both limits (maximum mean $.007$, maximum gap $.005917$).
\item[(2)] Companion mutual $10$-NN ordering ($\text{base}-k1\geq.02$, $k1-k2\geq.02$, and the $k2$, $k4$, $k8$, $k16$ means within a maximum pairwise gap of $.02$): \textbf{not met} ($.251$ and $.002$; the tied-group gap $.003879$ passes).
\item[(3)] Garbling order $\text{RAND-16}>q.40>q.25>k16$ with R@1 gaps of at least $.02$, $.05$ and $.02$ (mutual $10$-NN gaps of at least $.01$), $q.25\in[.02,.20]$ and $q.40\in[.10,.28]$: \textbf{not met}. Means are $.293$, $.292$, $.197$ and $.003$: the RAND-16 versus $q.40$ gap is $.001$ in R@1 and $.002$ in mutual $10$-NN, and $q.40$ exceeds $.28$; the other gaps and the $q.25$ range pass.
\item[(4)] Per-arm probe and near-collapse predictions ($k1$ probe in $[.85,1]$ without collapse; $k2$ in $[.45,.70]$ with two or three collapses; $q.25$ in $[.50,.65]$ without collapse; $q.40$ in $[.45,.57]$ without collapse): \textbf{met for $k2$ and $q.40$, not met for $k1$ and $q.25$}. Probe means are $.506$, $.493$, $.499507$ (unrounded mean below $.50$) and $.500$; near-collapse counts are $3$, $3$, $1$ and $0$.
\item[(5)] Loss ($k2$ mean last-$100$ loss in $[1.10,1.30]$; $k1$, $q.25$ and $q.40$ means below $1.10$): \textbf{not met}. Means are $1.24$ ($k1$), $1.24$ ($k2$), $.94$ ($q.25$: two runs at $.78$--$.79$ and one at $1.24$) and $.79$ ($q.40$); $k1$ fails.
\item[(6)] Shared controls within $.05$ of base in R@1 and mutual $10$-NN, probes in $[.45,.55]$, no collapse: \textbf{met} (R@1 deviations $.009$ and $.004$; probes $.499$ and $.503$).
\end{enumerate}

\paragraph{What the follow-up shows.}
Every one- and two-bit run has coded R@1 at or below $.01$ and meets the near-collapse criterion, so the first sampled crossing of the registered $\text{R@1}\leq.01$ criterion lies in $(0,1]$ bits in all three seeds under this recipe; the predicted intermediate one-bit response did not occur.
The one-token arms have no length-matched random or constant control, so the one-bit result extends the observed failure to a one-bit deterministic code without separating identity content from one-token insertion effects.
At flip probability $.40$ the garbled code keeps RAND-16-like retrieval (per-seed R@1 $.284$--$.302$; no-code mean $.276$; no near-collapse), so the registered separation from RAND-16 fails.
At $.25$ the three-seed mean $.197$ lies between the endpoints only as an aggregate: seeds $10$ and $11$ retain retrieval ($.296$ and $.294$, the latter above its own RAND-16 value of $.280$) and seed $12$ is near-collapsed (R@1 $.000$; loss $1.24$), so these runs establish neither a smooth seedwise recovery nor an optimizer phase boundary, and the full garbling ordering fails.
Together with the two-token controls, the garbled arms support a role for the cross-view-stable, image-varying identity code under this recipe: a code garbled anew for every view keeps the two-token insertion burden while disrupting exact cross-view agreement of the code, and retrieval survives in five of the six garbled runs.
Mean R@1 with the code removed is $.002$ ($k1$) and $.003$ ($k2$) versus $.171$ ($q.25$) and $.276$ ($q.40$).
No run certifies a global optimum, an attractor or the absence of caption semantics; low retrieval against the fixed reference under one paired calibration map is a measured failure of that diagnostic.

\paragraph{Limits and cost.}
Three seeds per arm on one recipe; paired calibration and probes use ground truth; the identity labels come from a hash and are not shown independent of caption content; seed $10$ and seeds $11$--$12$ ran on different hardware classes, with every within-seed comparison on one class.
Cost: $16.3$ GPU-hours including preliminary checks, within the $30$ GPU-hour cap; every run completed its $22{,}600$ updates once; no retry.
Table~\ref{tab:n2b-runs} lists every new run; main-paper Table~1 pools both studies.

\begin{table}[!t]
\centering
\caption{Every new run of the follow-up study (development rows; columns as in Table~\ref{tab:n2-runs}; probe: held-out linear accuracy on the true identity bits, the one or two inserted bits for $k1$ and $k2$ and the sixteen unflipped bits for the garbled arms; chance $.5$). Seed $10$ ran on H100 hardware, seeds $11$--$12$ on Blackwell Max-Q.}
\label{tab:n2b-runs}
\small
\setlength{\tabcolsep}{4pt}
\begin{tabular}{@{}llcccccccccc@{}}
\toprule
Arm & Seed & Collapsed & Loss & R@1 & R@5 & 10-NN & wR@1 & No-code R@1 & Residual & Probe \\
\midrule
1 identity bit & 10 & yes & $1.231$ & $.004$ & $.010$ & $.023$ & $.006$ & $.002$ & $14.22$ & $.467$ \\
1 identity bit & 11 & yes & $1.238$ & $.000$ & $.010$ & $.023$ & $.002$ & $.002$ & $13.22$ & $.491$ \\
1 identity bit & 12 & yes & $1.245$ & $.000$ & $.012$ & $.018$ & $.004$ & $.002$ & $13.32$ & $.560$ \\
2 identity bits & 10 & yes & $1.228$ & $.006$ & $.018$ & $.017$ & $.006$ & $.002$ & $13.05$ & $.496$ \\
2 identity bits & 11 & yes & $1.240$ & $.006$ & $.022$ & $.021$ & $.002$ & $.002$ & $13.36$ & $.498$ \\
2 identity bits & 12 & yes & $1.240$ & $.008$ & $.012$ & $.020$ & $.002$ & $.004$ & $12.74$ & $.485$ \\
16 bits, flip $.25$ & 10 & no & $.789$ & $.296$ & $.621$ & $.278$ & $.126$ & $.270$ & $6.36$ & $.494$ \\
16 bits, flip $.25$ & 11 & no & $.785$ & $.294$ & $.594$ & $.267$ & $.099$ & $.243$ & $6.68$ & $.503$ \\
16 bits, flip $.25$ & 12 & yes & $1.238$ & $.000$ & $.010$ & $.019$ & $.004$ & $.000$ & $13.79$ & $.501$ \\
16 bits, flip $.40$ & 10 & no & $.786$ & $.284$ & $.635$ & $.274$ & $.105$ & $.272$ & $6.49$ & $.502$ \\
16 bits, flip $.40$ & 11 & no & $.788$ & $.302$ & $.631$ & $.269$ & $.114$ & $.288$ & $6.45$ & $.501$ \\
16 bits, flip $.40$ & 12 & no & $.787$ & $.290$ & $.619$ & $.268$ & $.110$ & $.268$ & $6.66$ & $.497$ \\
\bottomrule
\end{tabular}
\end{table}

\FloatBarrier
\suppressfloats[t]
\section{Operational observability-proxy study}\label{app:n3-design}
\paragraph{Registered design and estimands.}
The protocol, registered on 2026-11-10, uses saved development features only: thirty fixed Flickr encoders, ten each for good views, bad views and next-token prediction.
The $1{,}014$ validation images have a frozen $507/507$ calibration/scoring split; no test rows enter this analysis.
A whitened top-$k$ image-reference principal component analysis (PCA) block is the world proxy ($k=8,32$ registered; $128$ exploratory).
Text-to-image ridge regression selects its penalty by five-fold calibration cross-validation from $\{10^{-3},10^{-2},10^{-1},1\}$.
Scoring-image directional $R^2$ gives $\hat\varepsilon=\sqrt{1-\min_j R_j^2}$; the mean-$R^2$ variant is secondary.
The empirical gap $\hat\gamma$ is the difference between adjacent eigenvalues of symmetrized cross-caption covariance, averaging all $20$ ordered distinct pairs of five captions per calibration image.
For analyses using full-width features, covariance shrinkage is $.1$; PCA coordinates use exact whitening.
The registered observability/gap proxy is
\[
 Q_{\rm obs}=\frac{\hat\varepsilon}{\hat\gamma\sqrt{1-\hat\varepsilon}},
 \qquad \hat\tau=2\sqrt{2k}\,Q_{\rm obs} \quad(t=1).
\]
Cross-seed PCA displacement $D$ is the scoring-set orthogonal minimum of squared frame error divided by $k$, averaged over same-arm seed partners; it is not displacement from an identified world spectral block.
It is descriptive; a separate calibration-fitted rotation gives the same primary good/bad correlations.
Calibration fits the residual and retrieval maps; image-to-caption-zero retrieval uses $507$ scoring captions.
All predictive fits exclude scoring images. The $500$ whole-image bootstrap draws jointly resample scoring images, fixing calibration, seeds and retrieval galleries; $95\%$ intervals quantify this conditional variation only.

The four criteria are displacement-correlation, arm-order, joint residual/retrieval and $90\%$-pair proxy.

\begin{table}[tp]
\centering\small
\caption{Observability-proxy criteria at $k=8$. Undefined components remain undefined; finite-only results do not substitute for the full cohort.}
\label{tab:n3-verdicts}
\begin{tabularx}{\linewidth}{@{}p{.26\linewidth}X@{}}\hline
Criterion & Result and verdict\\\hline
Displacement correlation & Good-view $\rho(Q_{\rm obs},D)=.224<.5$; bad $-.576$; next-token undefined. \textbf{Not met}.\\
Arm order & Mean $Q_{\rm obs}$: good $189.580>$ bad $107.445$, despite better alignment; next-token undefined. \textbf{Not met}.\\
Joint residual/ retrieval & Full-cohort $\rho(Q_{\rm obs},\text{residual})$ undefined; $\rho(\hat\varepsilon,1-\mathrm{R@1})=.763$ $[.435,.857]$. Joint verdict: \textbf{undefined}.\\
$90\%$-pair proxy & $93/93$ defined bounds pass; $42/135$ undefined. Demonstrated passes: $68.9\%$, below $90\%$. Full-cohort verdict: \textbf{undefined}.\\\hline
\end{tabularx}
\end{table}

\paragraph{Failed predictions and undefined domain.}
The displacement-correlation and arm-order criteria fail; the full-cohort joint residual/retrieval and $90\%$-pair proxy criteria remain undefined.
The $95\%$ interval for the $Q_{\rm obs}$--displacement correlation is $[-.097,.491]$ for good views and $[-.697,-.133]$ for bad views.
The bad-minus-good $Q_{\rm obs}$ contrast is $-82.135$ $[-117.787,-64.752]$, contrary to the predicted order.
At width $8$, seven next-token encoders have negative held-out worst-direction $R^2$, so $\hat\varepsilon>1$ and $Q_{\rm obs}$ is not real; only three next-token encoders have finite $Q_{\rm obs}$.
No clipping or deletion repairs this domain failure.
At width $32$, $Q_{\rm obs}$ is undefined for all thirty encoders.
Only $3/500$ bootstrap draws yield finite $Q_{\rm obs}$ for the full width-eight cohort; they do not define a cohort interval.
The non-observability component's retrieval association meets its point threshold, but does not establish the joint residual/retrieval criterion.
The stronger registered primary falsifier, a good-arm displacement or full-cohort residual correlation below $.2$, is not established: $.224$ exceeds it and the full-cohort residual correlation is undefined.
The trace variant gives $\rho(Q_{\rm obs,trace},\text{residual})=-.205$ $[-.413,.106]$, without rescuing the prediction.

\begin{table}[tbp]
\centering\footnotesize\setlength{\tabcolsep}{18pt}
\caption{Flickr observability-proxy arm means, $k=8$, all ten encoders per arm. Residual is summed squared coordinate error averaged over scoring images. Undefined means are not finite-subset means.}
\label{tab:n3-means}
\begin{tabular}{@{}lrrr@{}}\hline
Quantity & Good & Bad & Next-token\\\hline
$Q_{\rm obs}$ & 189.580 & 107.445 & undefined\\
$\hat\varepsilon$ & .8760 & .8852 & 1.0037\\
$\hat\gamma$ & .01415 & .02497 & .01289\\
$D$ & .3271 & .1948 & .2855\\
Residual & 6.4359 & 8.4507 & 8.2420\\
R@1 & .2951 & .1560 & .1245\\\hline
\end{tabular}
\end{table}

\FloatBarrier
\paragraph{Loose bounds and interpretation.}
For finite pairs, the literal proxy inequality $D/2\leq\hat\tau_a+\hat\tau_b$ holds in $93/93$, but its right side is $10{,}687$--$134{,}722$ times the left side.
Thus all $93$ defined pair bounds pass out of $135$ total ($42$ undefined), but are loose by over four orders of magnitude.
The remaining pairs have undefined bounds, not finite violations.
Pair-minimum and pair-maximum conventions give the same pass counts; the registered squared, width-normalized $D$ is not the theorem's unsquared frame norm.
Known image-caption pairs, caption groups and the image reference make these ground-truth-assisted feature proxies.
Image PCA does not identify the theorem's world block; regression error is not its channel-operator norm, and the empirical feature gap is not its world separation.
With image identity as the world state, population same-image positives have no proper world cutoff gap.
The diagnostics therefore do not estimate Theorem 3.2's objects, regardless of correlation sign, and are not deployable measurements.

\paragraph{Input and scope caveats.}
Six encoders from the affected earlier replication cohort retain documented inference-path differences between grouped and single-caption exports (maximum absolute differences $.00534$--$.02070$).
The two permitted image references also differ (maximum $.0762296$); the first named reference was fixed before scoring and used throughout, without selection by performance.
All primary ridge fits select the grid maximum $1$; the grid was not expanded.
The saved secondary cohort comprises nine specified COCO-trained encoders with $2{,}500/2{,}500$ development fit/score images; it does not replace the primary cohort or include failed-run encoders.
At width $8$, its $Q_{\rm obs}$--residual correlation is $-.150$ $[-.350,-.083]$, and $\hat\varepsilon$--retrieval-error correlation is $.800$ $[.433,.933]$; these do not reverse the primary conclusion.
The accompanying correlation and arm-mean records supply all verdicts, corrected intervals and means; integer recall counts preserve exact bootstrap ties.
No training, new test access or theorem validation follows from these estimates.

\FloatBarrier
\end{document}